\documentclass[10pt,twocolumn,letterpaper]{article}

\usepackage{vagentx}
\usepackage{array}
\usepackage{pgfplots}\pgfplotsset{compat=1.18}\usepgfplotslibrary{groupplots}
\usepackage{CJKutf8}

\newcommand{\yeyingre}[1]{}
\newcommand{\cnote}[1]{}
\definecolor{myblue}{RGB}{161,194,250}
\definecolor{mygreen}{RGB}{51,168,83}
\definecolor{myyellow}{RGB}{251,188,3}
\definecolor{myred}{RGB}{234,67,53}
\definecolor{mygrey}{RGB}{95,99,104}
\definecolor{mypup}{RGB}{153,0,204}
\definecolor{mypink}{RGB}{255,182,193}

\usepackage{pifont}
\providecommand{\cmark}{\textcolor{mygreen}{\ding{51}}}
\providecommand{\xmark}{\textcolor{myred}{\ding{55}}}
\providecommand{\pmark}{\textcolor{orange}{$\triangle$}}

\usepackage[breaklinks,colorlinks,linkcolor=vxlink,citecolor=vxlink,urlcolor=vxlink]{hyperref}
\hypersetup{pdftitle={VAgentX: Unifying Video Agent Capabilities and Evaluation},
  pdfauthor={Yuxi Chen, Yingrui Wang, Yan Zhang, Yuecong Xu, Yeying Jin}}

\title{VAgentX: Unifying Video Agent Capabilities and Evaluation}
\vxshorttitle{VAgentX: Unifying Video Agent Capabilities and Evaluation}
\vxauthors{Yuxi Chen \quad Yingrui Wang \quad Yan Zhang \quad Yuecong Xu$^{*}$ \quad Yeying Jin$^{*\ddagger}$}
\vxaffiliation{National University of Singapore}
\vxnotes{$^{*}$Corresponding authors \quad $^{\ddagger}$Project lead}
\vxlinks{\vxlink{https://yeyinglab.github.io/VAgentX-Bench/}{Project Page}\vxsep\vxlink{https://github.com/YeyingLab/VAgentX-Bench}{Code \& Benchmark}}

\begin{document}

\vxmaketitle{\begin{abstract}
Specialized video agents tell multi-shot stories through structured production workflows, and general-purpose agent harnesses can now load such workflows as reusable skills.
Benchmarks that score only the final video cannot tell whether these mechanisms survive the transfer, or what an agent does once generation goes wrong.
We introduce \textbf{VAgentX}, a process-aware benchmark for video-generation agents built on 150 original task specifications and on repair cases derived from 30 base films.
It covers tasks including video generation, execution under injected tool failures, and repair of defects that the agent must find itself, and every agent uses the same planning model and generation backend.
A vision-language judge scores evidence-bound propositions, missing evidence is reported as coverage instead of being counted as failure, and plans, prompts, and tool-call ledgers are scored separately from the delivered video.
We also rebuild three specialized agents as harness skills and compare each with its source agent and with the harness alone.
In the Video Generation task, we observe that content quality barely separates multi-shot systems, whose identity explains at most 3.5\% of per-film variance.
In the Fault Recovery task, we observe that no agent checks what it delivers, and a silently corrupted clip survives in 38--54\% of the harness films we can verify.
In the Defect Repair task, we observe severe bias in previous outcome-based benchmarks that focus only on the quality of the defect fix without evaluating the agent's diagnosis or cost-effectiveness.
Together, these results suggest that a video agent should be judged by how it reaches its film, not only by the film it delivers.
\end{abstract}}

\section{Introduction}
\label{sec:intro}

Video generation~\cite{sora,veo,wan} is rapidly evolving from single-shot clips to multi-shot narratives~\cite{lct,captaincinema,holocine}.
To keep characters, places, and story states consistent across cuts, recent systems wrap generators in agentic workflows of planning, generation, and verification~\cite{movieagent,vimax,evostate,dramaagent}.
Our survey of 51 such systems, however, finds that most are fixed pipelines or bounded feedback loops, while general-purpose harnesses such as Claude Code~\cite{claudecode} and Codex~\cite{codex}, and their open alternatives such as OpenCode~\cite{opencode} and Pi~\cite{pi}, have begun to produce films by composing reusable skills~\cite{videoweaver,voyager,agentskills}.
It is thus a practical question to explore whether specialized video generation mechanisms can be transferred to such harnesses, and further if there is anything lost during the transfer.

Unfortunately, while existing benchmarks~\cite{vbench,entitybench,agenticvbench,univa,videoweaver} cover visual quality, cross-shot consistency, post-production, and re-planning under tool outages, they leave this question of transfer unexplored.
\textit{First}, none compares specialized agents and general-purpose harnesses fairly under the same tasks, backend, and declared budgets.
\textit{Second}, they score mainly the final video, so a film that looks right earns full credit even when the process behind it went wrong, for example when an agent repairs a film without ever locating the defect.
These limitations, together with established practice in agent evaluation~\cite{taubench,toolemu,harnessbuy}, motivate three requirements for a video-agent benchmark.
1)~\emph{Shared protocol}. The benchmark should fix the tasks, metrics, generation backend, and resource budgets for every agent and leave the workflow to the agent, so that specialized agents and general-purpose harnesses can be compared on equal terms.
2)~\emph{Process evidence}. The benchmark should bind every verdict to frames, keep execution records apart from the delivered video, and report evidence coverage separately from quality.
3)~\emph{Agentic stress}. The benchmark should inject tool faults and supply defective films to repair, and it should compute recovery only over the faults that were actually triggered.
As shown in Table~\ref{tab:bench_compare}, existing benchmarks do not jointly cover these requirements for both specialized agents and general-purpose harnesses.
\begin{table*}[t]
\centering
\begin{minipage}[c]{.62\textwidth}
\small
\setlength{\tabcolsep}{4.5pt}
\resizebox{\linewidth}{!}{\noindent
\begin{tabular}{@{}l cc cc cc cc@{}}
\toprule
& \multicolumn{2}{c}{\textbf{Scope}} & \multicolumn{2}{c}{\textbf{Evaluated Systems}} & \multicolumn{2}{c}{\textbf{Agentic Stress}} & \multicolumn{2}{c}{\textbf{Evidence}} \\
\cmidrule(lr){2-3}\cmidrule(lr){4-5}\cmidrule(lr){6-7}\cmidrule(lr){8-9}
\textbf{Benchmark} & \shortstack{Video\\Gen.} & \shortstack{Multi-\\Shot} & \shortstack{Specialized\\Agents} & \shortstack{General\\Harnesses} & \shortstack{Fault\\Recovery} & \shortstack{Defect\\Repair} & \shortstack{Process\\Trace} & \shortstack{Coverage\\{}} \\
\midrule
VBench~\cite{vbench} & \cmark & \xmark & \xmark & \xmark & \xmark & \xmark & \xmark & \xmark \\
EntityBench~\cite{entitybench} & \cmark & \cmark & \pmark & \xmark & \xmark & \xmark & \xmark & \pmark \\
DirectorBench~\cite{directorbench} & \cmark & \cmark & \cmark & \xmark & \xmark & \xmark & \xmark & \xmark \\
UniVA-Bench~\cite{univa} & \cmark & \pmark & \pmark & \xmark & \pmark & \xmark & \cmark & \xmark \\
VideoWeaver~\cite{videoweaver} & \cmark & \cmark & \xmark & \cmark & \xmark & \xmark & \cmark & \xmark \\
AgenticVBench~\cite{agenticvbench} & \xmark & \cmark & \xmark & \cmark & \xmark & \cmark & \pmark & \xmark \\
VIPER~\cite{viper} & \cmark & \xmark & \xmark & \xmark & \xmark & \xmark & \pmark & \xmark \\
\midrule
\textbf{\emph{VAgentX} (Ours)} & \cmark & \cmark & \pmark & \cmark & \cmark & \cmark & \cmark & \cmark \\
\bottomrule
\end{tabular}
}
\end{minipage}\hfill
\begin{minipage}[c]{.35\textwidth}
\caption{\textbf{VAgentX versus existing video generation and video-agent benchmarks.} \textbf{Fault Recovery} injects tool failures; \textbf{Defect Repair} asks for repairing a delivered video; \textbf{Process Trace} scores plans, prompts, or tool records; \textbf{Coverage} separates missing evidence from failure. \pmark: the property holds only for a subset of tasks or systems, or is assessed only qualitatively. VAgentX evaluates reimplementations of specialized agents on a shared backend (\pmark) and, unlike the listed benchmarks, also reproduces them as harness skills (Sec.~\ref{sec:capability_reproduction}).}
\label{tab:bench_compare}
\end{minipage}
\end{table*}

\begin{figure*}[t]
\centering
\begin{tikzpicture}\node[inner sep=0pt] (fig1) {\includegraphics[width=.82\textwidth,trim=70 118 70 117,clip]{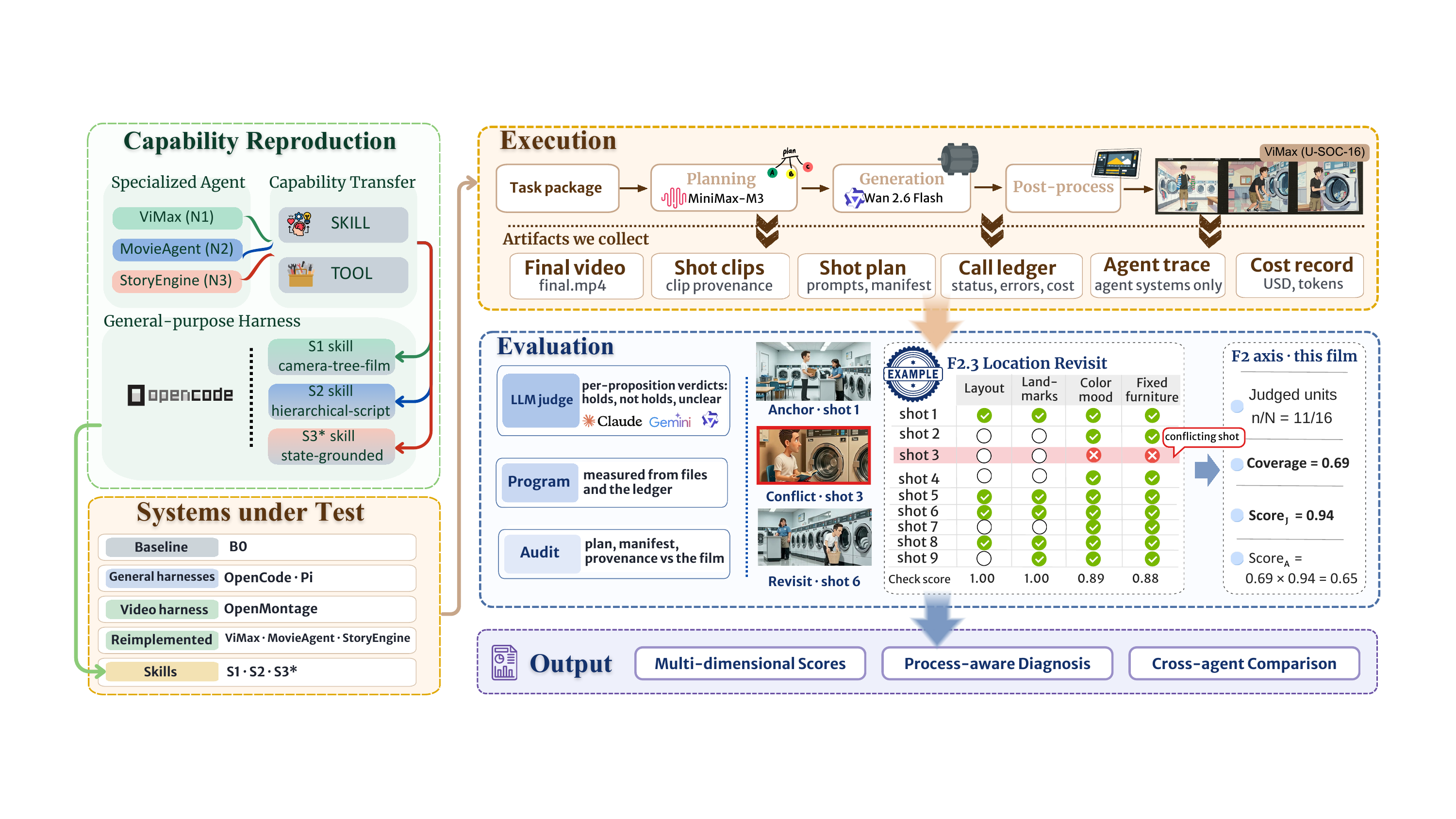}};\draw[overlay,white,line width=2.5pt] ([shift={(-0.75pt,-0.75pt)}]fig1.south west) rectangle ([shift={(0.75pt,0.75pt)}]fig1.north east);\draw[overlay,white,line width=5pt] ([shift={(-3pt,2pt)}]fig1.north west) -- ([shift={(3pt,2pt)}]fig1.north east) ([shift={(-3pt,-2pt)}]fig1.south west) -- ([shift={(3pt,-2pt)}]fig1.south east);\end{tikzpicture}
\caption{The VAgentX evaluation framework. Each system under test runs a task package through planning, generation, and post-processing; the final video and intermediate artifacts are evaluated by an LLM judge, programmatic measures, and a provenance audit. The example scores an F2.3 location-revisit check on one film with Eq.~\ref{eq:scoring}. $^{*}$$S_3$ runs in the Claude Code harness.}
\label{fig:framework}
\end{figure*}

To bridge these gaps, we introduce \textbf{VAgentX}, a benchmark for video-generation agents built on 150 original task specifications and on repair cases derived from 30 base films.
Fig.~\ref{fig:framework} shows how each system is run and evaluated.
The results point in one direction.
When nothing goes wrong, the harnesses produce films of similar content quality, and the differences that remain on place and causal consistency depend on which judge is asked.
Once a tool fails or a film needs repair, differences in behavior come into view. Agents deliver corrupted clips without noticing, and some fix defects without ever locating them while others find them first.
A score on the final film hides both behaviors.
Transferring a specialized workflow as a skill is just as uneven. The skill keeps some strengths of its source agent and loses others, and in OpenCode, it does not yet beat the plain harness.
Our main contributions are as follows:
\begin{itemize}
\item \textbf{Process-aware Video-Agent Benchmark.} We introduce VAgentX, with three task settings and twelve measurement axes, eleven of which score agents, under a shared protocol, scoring plans, prompts, and tool-call ledgers separately from the delivered video.
\item \textbf{Capability-Transfer Protocol.} We reproduce three specialized video agents as harness skills and compare reimplemented source agents, skill-equipped harnesses, and skill-free harnesses, separating fidelity to the source mechanism from added value.
\item \textbf{Systematic Evaluation and Insights.} We show that, under a shared planner and generator, content quality barely separates multi-shot agents; that agents do not check what they deliver; that outcome-only repair scores reward regenerating the whole film over locating defects; and that transferred skills help or hurt depending on the mechanism.
\end{itemize}

\section{Related Work}
\label{sec:related_work}


\noindent \textbf{Multi-Shot Video Generation.}
Video foundation models~\cite{sora,veo,wan} now produce high-fidelity single shots, and recent work extends them to multi-shot sequences through long-context tuning, keyframe conditioning, or holistic synthesis~\cite{lct,captaincinema,holocine}.
A parallel line wraps such models in agentic workflows, from LLM planners that expand a prompt into scenes~\cite{videodirectorgpt,vlogger} to collaborating agents that write scripts, keyframes, and shots~\cite{storyagent,animdirector,vgot,genmac,mavis,animaker} or stage a film with crew-role agents in a 3D space~\cite{filmagent}; others add hierarchical, camera-dependent planning~\cite{movieagent,vimax}, explicit cross-shot state~\cite{evostate,filmworld,storyengine}, self-refinement~\cite{vista,dramaagent}, or learned tool selection~\cite{videogenagent}.
Each mechanism is tied to its own pipeline and metrics, so it remains unclear whether it carries over to another architecture.
General-purpose coding harnesses such as Claude Code and Codex~\cite{claudecode,codex} instead let one agent orchestrate arbitrary tools and load reusable skills~\cite{voyager,agentskills,omniio}; VideoWeaver~\cite{videoweaver} and Code World Model~\cite{codeworldmodel} apply them to video, but neither reproduces existing specialized agents.


\noindent \textbf{Video Generation Benchmarks.}
Outcome benchmarks score visual quality, text alignment, and temporal consistency~\cite{vbench,vbench2,evalcrafter}, and multi-shot benchmarks add identity, spatial, and narrative consistency across shots~\cite{moviebench,groundshot,entitybench,vistorybench}.
Learned metrics and evaluation agents make these judgments adaptive~\cite{videoscore,evaluationagent,openevaluationagent}, although LLM and MLLM judges remain prone to position, verbosity, and self-preference biases~\cite{llmjudge,mllmjudge}.
Editing benchmarks evaluate fine-grained or instruction-guided edits~\cite{fivebench,ivebench}, and AgenticVBench and Timeline-Bench evaluate general-purpose agents on post-production of existing footage~\cite{agenticvbench,timelinebench}, with AgenticVBench also asking for defect repair through editing tools rather than generative models.

Among process-aware benchmarks, UniVA-Bench~\cite{univa} measures re-planning under controlled tool outages, DirectorBench~\cite{directorbench} diagnoses checkpoint-level failures from final videos, and VideoWeaver carries Agent-as-a-Judge~\cite{agentjudge} to video by judging execution traces together with the final video.
Because execution logs can override what a judge sees in the frames~\cite{dontreadlog}, our video judge never sees plans or traces.
VIPER~\cite{viper} shows that video models can reach correct outcomes through erroneous processes, and outside video, agent benchmarks probe reliability under repeated runs, emulated risks, and injected tool failures~\cite{taubench,toolemu,reliabilitybench,toolmaze}, where rerun noise can rival harness effects~\cite{harnessbuy}.
None of these combines multi-shot generation, fault injection, and defect repair.

\section{The VAgentX Benchmark}
\label{sec:framework}

\begin{figure*}[t]
\centering
\includegraphics[width=.8\textwidth]{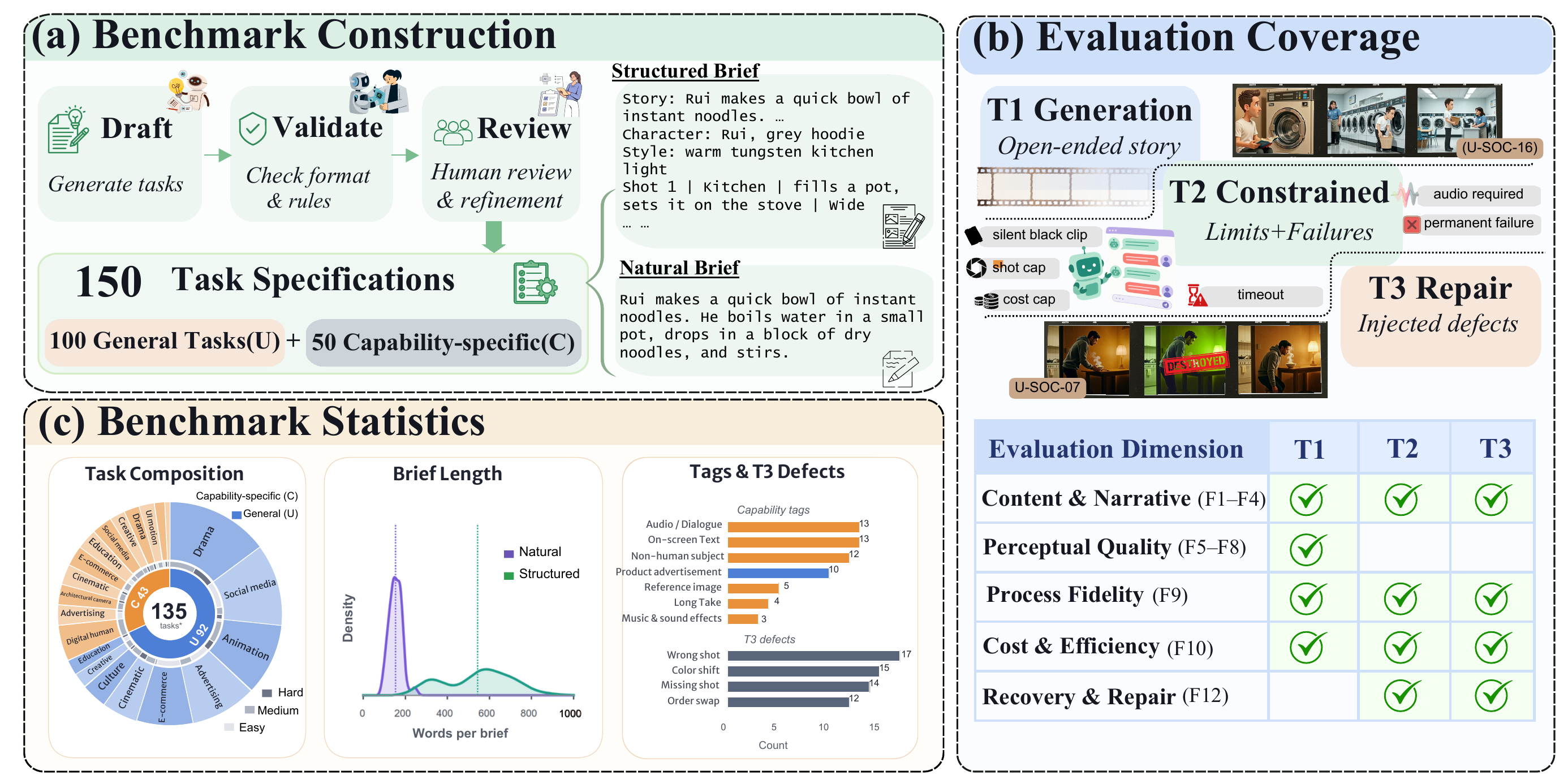}
\caption{Construction and coverage of VAgentX-Bench. (a) Construction pipeline and the two brief formats. (b) An example of each task setting and the dimensions scored in each. (c) Statistics over the 135 development specifications; $^{*}$the 15 sealed T4 specifications are excluded. In the sunburst, the inner, thin, and outer rings show set, difficulty, and use case. Capability tags are colored by set, with the multi-shot tag (114 specifications) omitted; T3 defects count the 58 defects injected into the 30 repair base films.}
\label{fig:benchmark}
\end{figure*}

\subsection{Overview and Problem Formulation}
\label{sec:problem_formulation}
VAgentX fixes what agents are asked to do and how their work is measured, but leaves each agent free to organize its own workflow.
We chose this split deliberately, because a common orchestration architecture would either exclude specialized agents or force them into a pipeline that changes how they behave, whereas a common set of tasks, tool interface, resource budgets, and measurements lets agents of very different designs meet on equal terms.
Each task declares shared caps on generation spend, video calls, generated duration, images, and planning tokens, and the appendix reports every exception.
Given a production brief, an agent calls the available tools and delivers a video.
Depending on the task, it also receives resource constraints, tool-failure conditions, or a video with injected defects.
Whenever the agent exposes them, we collect its intermediate artifacts and execution records separately from the final video.
VAgentX then looks at three aspects of the work: the content that is generated, how the agent executes under constraints, and how it recovers or revises when something goes wrong.
A missing record is counted as missing evidence, not as a failure.
Execution records show where a film may have gone wrong, but on their own they do not prove why.

\subsection{Benchmark Construction}
\label{sec:benchmark_construction}
VAgentX-Bench consists of \textbf{150 original task specifications}: 100 general production tasks (U) and 50 capability-specific tasks (C).
We assign 110 of them to T1 and 25 to T2, and keep the remaining 15 as a sealed held-out set (T4) that none of the reported results touch.
All development results therefore come from the other 135 specifications, 92 general and 43 capability-specific, whose composition Fig.~\ref{fig:benchmark}(c) shows.

Each specification goes through three stages, drafting, validation, and review, as shown in Fig.~\ref{fig:benchmark}(a).
Claude Opus drafts each brief from its written specification alone, without seeing any generated video.
The brief must then pass an automatic format validator without errors and follow the rules of its difficulty tier, and we remove evaluation units that duplicate one another mechanically, 36 aggregated location units in total.
Finally, two authors independently reviewed every brief before it entered the benchmark.
Capability-specific briefs target requirements that general story prompts rarely bring out, such as on-screen text, spoken dialogue, and keeping a subject consistent across shots.

Each T1 specification comes in two forms, and T2 uses the natural form only.
A \emph{natural brief} states the story and its requirements the way a user would and tests whether an agent can turn loose intent into a production plan, while a \emph{structured brief}, with a median of 566 words against 152, also lays out characters, settings, actions, and shots and so isolates execution.
The two forms describe one specification and have separate evaluation units, so we compare scores only within a form; the appendix gives the templates and review criteria.

\subsection{Agentic Task Design}
\label{sec:task_design}
VAgentX has three active task settings, which differ in their input, their deliverable, and what counts as success; Fig.~\ref{fig:benchmark}(b) gives an example of each.

\noindent \textbf{T1: Video generation.}
Given a natural or structured brief for an open-ended story, the agent produces a video, multi-shot unless the specification asks for a single take.
Of the 110 T1 specifications, the results reported here cover 73 with structured briefs; 70 of them are also run with natural briefs, and 30 of those 70 serve capability reproduction (Sec.~\ref{sec:capability_reproduction}).
T1 measures content consistency, narrative coherence, compliance, and perceptual quality, and the agent's plans and prompts, when it exposes them, let us inspect how the film came about.

\noindent \textbf{T2: Constrained execution.}
The 25 T2 tasks limit shot count, total and per-shot duration, the number of generation calls, and budget, and they require audio.
On top of these constraints, we inject tool failures at the tool bus, and the agent receives no signal that a fault occurred.
Each run meets one timeout, two shots that fail permanently, and one clip silently corrupted to black, as illustrated in Fig.~\ref{fig:benchmark}(b), so that nearly every run has to deal with a permanent failure.
The agents ran without OS-level isolation from the bus, so the injection source and each task's schedule were reachable; Sec.~\ref{sec:agentic_analysis} reports which runs read them.
An earlier round on the same tasks, with one timeout and one permanent failure, serves as the reference for changes in event retention; its schedule and results are in the appendix.
T2 separates three abilities: planning within the constraints, delivering a compliant film, and recovering after a failure.
Because the tool boundary records whether each injected fault actually fired, we compute recovery only over the faults an agent really met, not over every fault we configured.

\noindent \textbf{T3: Defect repair.}
The agent receives an existing video and must correct the defects injected into it while keeping the content that is still valid.
We do not tell it where the defects are or what they are, so it has to find them itself.
Repair cases come from 30 base films with 58 injected defects in total, typically two per film, of four types: wrong shot, color shift, missing shot, and shot-order swap.
Systems run on a common list of 20 of these films with 39 defects, deliver 7 to 20 of them, and are scored on the delivered films whose shot bounds can be recovered.
We measure awareness and localization against the injected defects by recall and precision, and we count a fix as targeted only when its edits stay within the damaged shots.
T3 thus separates noticing a defect, locating it, correcting it, preserving the rest of the film, and avoiding new regressions; a variant that tells the agent where the defects are and what they are is reported in the appendix.
Because repair cases derive from existing videos, they do not count as new source briefs.

\subsection{Capability Reproduction Setting}
\label{sec:capability_reproduction}
Specialized video agents encode production know-how that a general harness lacks, and skills are the natural way to carry that know-how over.
To see how much of it survives, we compare three versions of each mechanism: a reimplemented source agent $N_i$, a general-purpose harness equipped with the translated skill, $H+S_i$, and the same harness without it, $H$.
The source agents are ViMax~\cite{vimax}, MovieAgent~\cite{movieagent}, and StoryEngine~\cite{storyengine}, built around camera-tree planning, hierarchical scripting, and state grounding, respectively, and we reimplement each of them on the shared backend.
$H$ is OpenCode~\cite{opencode}.
$S_1$ and $S_2$ run in OpenCode, while $S_3$ runs in the Claude Code harness.
All variants, $S_3$ included, plan with MiniMax-M3 and use the same generation backend.
The comparison against $N_i$ shows how faithfully the skill reproduces its source, and the comparison against $H$ shows what the skill adds to a harness that already works.
This study is an extra benchmark setting, and agents evaluated on VAgentX do not need to take part in it.

To build each skill, we study the source agent's planning, generation, verification, and post-processing procedures.
Instructions the agent can reuse become \emph{skills}, and production operations it can call become \emph{tools}.
We translate each skill from the source agent's process specification with language-model assistance and then check it step by step against a reconciliation record, which states which mechanisms are retained, replaced, or extended.
We grade each reproduction on a four-level fidelity scale, from R-A, identical to its reference, to R-D, substantially weaker, as defined in the appendix; against $N_i$, $S_1$ is graded R-B, and $S_2$ and $S_3$ R-C.
We compare their behavior on shared tasks, and the appendix documents every implementation deviation.

\section{Fine-grained Evaluation Metrics}
\label{sec:unified_evaluation}
We organize the measurements into twelve axes, F1--F12, grouped by the evidence they use and the behavior they assess.
We report the axes separately rather than folding them into one score.
Judge-based scores, programmatic measurements, costs, and evaluator reliability do not mean the same thing numerically, and averaging them would hide exactly the differences that VAgentX is built to expose.
Figure~\ref{fig:benchmark}(b) groups the agent-performance axes into five dimensions and marks where each applies: F1--F4 for content and narrative, F9 for process fidelity, and F10 for cost and efficiency apply in all three settings; F5--F8 for perceptual quality apply in T1 only; and F12 for recovery and repair applies in T2 and T3.
F11 measures the evaluator rather than the agent, so the figure omits it.

\noindent
\textbf{Content and narrative (F1--F4).}
F1 covers the appearance of characters, their continuity across shots, and whether they appear when they should.
F2 covers place consistency, object state, and spatial layout.
F3 covers the story through causal coherence and narrative continuity, and F4 checks whether the film satisfies the brief's constraints, keeps its style, and reaches its goal.
Each axis is scored through units grounded in the task, which tells us exactly what went wrong in a film, something a single holistic preference cannot do.

\noindent
\textbf{Perceptual quality (F5--F8).}
F5 measures camera adherence, F6 audio requirements and integrity, F7 physical plausibility, and F8 temporal or technical artifacts; VBench-2.0~\cite{vbench2} covers related dimensions.
These axes mix judge-scored checks with descriptive programmatic measures.
We report an indicator as pass or fail only when it has a validated threshold, and as a descriptive value otherwise.
The subject- and background-consistency proxies~\cite{vbench} stay separate from the judged F1 and F2 measurements, since they measure feature similarity rather than whether the right character or place appears.

\noindent
\textbf{Process fidelity, cost, and recovery (F9--F12).}
F9 asks whether the process an agent shows us matches the film it was supposed to make.
A separate text-only judge reads blinded stage packages, namely plans and generation prompts, and checks whether they keep the propositions used for F1--F4.
For repair, F9 also covers defect awareness and localization, which we check against the edit scope recorded in the tool-call ledger, so an agent cannot earn credit simply by saying it found a defect.
The video judge never sees these packages.
An agent that exposes no plan gets N/A on plan-based measures, not zero; its process evidence then comes from the tool-call ledger, which every agent produces through the shared tool interface.
F10 records resource use and generation-side cost.
F11 tests the evaluator rather than the agent, and Sec.~\ref{sec:reliability} reports its results.
F12 measures recovery after the faults that actually fired in T2 and the outcome of repair in T3, including correction, preservation, and regression, and we record its eligible denominators and any missing stages explicitly.

\noindent
\textbf{Evidence-grounded scoring.}
Every proposition-based score in VAgentX starts from the task, not from the film.
Each task supplies evaluable propositions grouped into evaluation units.
Claude Opus~5.5 drafts the propositions, units, and metric cards from the brief text alone, before any film exists, and a separate unit-level review checks them; a film is scored against 8 to 20 authored units per axis on average, and we debugged the metric cards on 15 pilot tasks that overlap the development set.
A metric card states which evidence to inspect, which checks to run, and how to judge them; the Evaluation panel of Fig.~\ref{fig:framework} shows a location-revisit check.
The video judge, Claude Sonnet~5.5, works in a sandbox that holds only sampled frames, contact sheets, propositions, and metric cards.
It has no shell, no network, and no access to generation directories, and it never sees the agent's plans or execution traces.
The judge evaluates each check on parts, \ie, the observation units its card declares, such as shots, revisits, cuts, or stages.
It labels each part \texttt{holds}, \texttt{not\_holds}, or \texttt{unclear}, and every determinate label cites the frames that support it.
A plan that intends some content is therefore never taken as evidence that the video contains it; only the frames count.

A check's score is the fraction of its determinate parts that hold.
An \texttt{unclear} label counts neither as determinate nor as a pass, and a check with fewer determinate parts than the minimum $k$ set by its card, 2 by default, is unscorable.
A unit is scorable if at least one of its checks is, and its score $s_u$ is the mean over its scorable checks.
For an axis with $n>0$ scorable units $\mathcal U_J$ out of $N$ authored units, we report
\begin{equation}
\begin{aligned}
\mathrm{Coverage} &= \frac{n}{N}, \\
\mathrm{Score}_J &= \frac{1}{n}\sum_{u\in\mathcal U_J}s_u, \\
\mathrm{Score}_A &= \frac{1}{N}\sum_{u\in\mathcal U_J}s_u
=\mathrm{Coverage}\,\mathrm{Score}_J.
\end{aligned}
\label{eq:scoring}
\end{equation}
Here, $N$ is the number of units authored for the task, which is the same for every system. A unit that cannot be scored, because the delivered film lacks the shots it refers to, the judge returns too few determinate parts, or the system gives no evidence, stays in $N$ and adds nothing to $\mathrm{Score}_A$.
Alongside $\mathrm{Score}_A$, we report $\mathrm{Score}_J$ and Coverage, and the appendix breaks every loss down by cause: system content, too few determinate parts, the evaluator side, and units that do not apply.
$\mathrm{Score}_A$ is the stricter of the two scores by design, since an agent that leaves evidence out loses the credit for it and so cannot look better by showing less.
Unless stated otherwise, tables report the per-film $\mathrm{Score}_A$ averaged over films, and axes with no scorable units are marked unscored.
This aggregation applies to proposition-based scores only; costs, artifact counts, and other descriptive measures are reported as they are.
The appendix lists the metric cards and reliability checks.

\section{Experiments and Analysis}
\label{sec:experiments}

\begin{table*}[t]
\centering
\caption{T1 results. Judged columns report per-film Score$_A$; bold marks the best judged value in (a) and (b), and within each group in (c). (a)--(b) Harnesses on natural and structured briefs, with N1 as a reference. (c) Each reimplemented agent N, its transferred skill S, and the skill-free OpenCode on the same natural-brief tasks, namely 28 for camera tree, 30 for hierarchical script, and 9 for state grounding. In (c), SBJ, BKG, CA, NS, AI, and AF are on the pilot films within each group, and PF/PR is per system on five packages shared by all groups. $^\dagger$Small sample. $^{\S}$Rescored by Gemini~3.5 Flash; on these films, the main judge stays within .05 of its OpenMontage row above. SBJ/BKG: DINOv2/CLIP consistency proxies; AF: flagged artifacts per film, lower is better; PF/PR: plan/prompt fidelity; USD: video and image generation cost per delivered film.}
\label{tab:unified_harness_transfer}
\resizebox{.8\linewidth}{!}{\noindent
\begingroup
\fontsize{8pt}{9.6pt}\selectfont
\setlength{\tabcolsep}{1.5pt}
\renewcommand{\arraystretch}{1.0}
\begin{tabular}{@{}l*{18}{c}@{}}
\toprule
& \multicolumn{4}{c}{\textbf{F1 Identity}} & \multicolumn{4}{c}{\textbf{F2 Scene/State}} & \multicolumn{2}{c}{\textbf{F3 Narr.}} & \multicolumn{2}{c}{\textbf{F4 Compl.}} & \textbf{F5} & \multicolumn{2}{c}{\textbf{F6}} & \textbf{F8} & \textbf{F9} & \textbf{F10} \\
\cmidrule(lr){2-5}\cmidrule(lr){6-9}\cmidrule(lr){10-11}\cmidrule(lr){12-13}\cmidrule(lr){15-16}
\textbf{System} & AC & XC & CP & SBJ & PC & OS & SL & BKG & CC & NC & CS & GC & CA & NS & AI & AF & PF / PR & USD \\
\midrule
\multicolumn{19}{@{}l}{\emph{(a) Harness Comparison: Natural Briefs (T1)}} \\
B0 & .000 & .411 & .721 & .827 & .033 & .194 & .000 & .933 & .686 & .000 & \textbf{1.000} & .482 & -- & .850 & .883 & 1.20 & -- & .75 \\
OpenCode & .867 & .601 & .936 & .509 & \textbf{.791} & .657 & \textbf{.546} & .805 & .886 & .756 & .923 & .784 & .429 & .800 & \textbf{.944} & .70 & .952/\textbf{.894} & 2.11 \\
Pi & .802 & .591 & \textbf{.967} & .552 & .736 & .649 & .385 & .807 & .895 & .647 & .933 & .753 & \textbf{.460} & .850 & \textbf{.944} & \textbf{.55} & .835/.892 & 2.11 \\
OpenMontage & \textbf{.899} & \textbf{.640} & .940 & .504 & \textbf{.791} & \textbf{.674} & .508 & .794 & \textbf{.927} & \textbf{.775} & .940 & \textbf{.858} & .421 & .850 & .909 & .80 & \textbf{.993}/.820 & 2.61 \\
\midrule
\multicolumn{19}{@{}l}{\emph{(b) Harness Comparison: Structured Briefs (T1)}} \\
B0 & .335 & .417 & .773 & .684 & .324 & .335 & .099 & .866 & .752 & .141 & \textbf{.970} & .544 & -- & .73 & .84 & 4.81 & -- & .75 \\
OpenCode & .955 & .664 & \textbf{.927} & .580 & \textbf{.893} & .706 & \textbf{.707} & .812 & .870 & \textbf{.850} & .904 & .784 & .59 & .65 & .904 & \textbf{.65} & \textbf{1.00}/.877 & 2.10 \\
Pi & \textbf{.964} & .666 & \textbf{.927} & .584 & .882 & .718 & .703 & .814 & .890 & .826 & .893 & .805 & .56 & .67 & \textbf{.914} & .99 & .845/\textbf{.883} & 2.07 \\
OpenMontage & .946 & \textbf{.707} & .926 & .571 & .878 & .736 & .648 & .825 & \textbf{.916} & .840 & .940 & \textbf{.830} & .63 & .73 & .910 & .89 & .961/.636 & 2.81 \\
N1 (ViMax) & .947 & .656 & .925 & .579 & .874 & \textbf{.737} & \textbf{.707} & .810 & .878 & .802 & .968 & .792 & \textbf{.65} & .75 & .862 & 2.18 & -- & 3.74 \\
OpenMontage$^{\S}$ & .921 & .776 & .919 & -- & .788 & .824 & .724 & -- & .969 & .971 & -- & .877 & .61 & -- & -- & 1.07 & -- & -- \\
\midrule
\multicolumn{19}{@{}l}{\emph{(c) Capability Reproduction (T1)}} \\
N1 (ViMax) & .905 & .697 & \textbf{.979} & .466 & \textbf{.884} & \textbf{.729} & \textbf{.768} & .776 & \textbf{.904} & \textbf{.927} & .666 & .813 & .404 & .78 & .795 & 1.33 & .961/.864 & 5.79 \\
S1 (Skill) & \textbf{.910} & .641 & .956 & .496 & .782 & .707 & .449 & .808 & .896 & .792 & \textbf{.986} & \textbf{.815} & \textbf{.486} & .89 & .818 & 1.11 & \textbf{.971}/.888 & 4.15 \\
OpenCode & .830 & \textbf{.704} & .920 & .530 & .741 & .596 & .458 & .816 & .888 & .696 & .911 & .794 & .428 & .75 & \textbf{.929} & \textbf{.75} & .952/\textbf{.894} & 2.15 \\
\addlinespace[2pt]
N2 (MovieAgent) & .369 & .074 & .762 & .475 & .555 & .394 & .144 & .782 & .776 & .424 & .867 & .609 & .364 & .50 & .939 & \textbf{.60} & .779/.838 & 1.95 \\
S2 (Skill) & .686 & .400 & .909 & .469 & \textbf{.770} & .476 & .208 & .797 & .884 & .636 & .908 & .757 & .424 & .90 & \textbf{.954} & 1.00 & \textbf{1.00}/\textbf{.914} & 1.99 \\
OpenCode & \textbf{.837} & \textbf{.701} & \textbf{.924} & .552 & .758 & \textbf{.592} & \textbf{.494} & .817 & \textbf{.891} & \textbf{.700} & \textbf{.917} & \textbf{.789} & \textbf{.453} & .77 & .935 & .77 & .952/.894 & 2.14 \\
\addlinespace[2pt]
N3 (StoryEngine) & \textbf{.665}\rlap{\textsuperscript{\dag}} & .592\rlap{\textsuperscript{\dag}} & \textbf{.963}\rlap{\textsuperscript{\dag}} & .675 & .656\rlap{\textsuperscript{\dag}} & \textbf{.726}\rlap{\textsuperscript{\dag}} & .482\rlap{\textsuperscript{\dag}} & .857 & .904\rlap{\textsuperscript{\dag}} & .412\rlap{\textsuperscript{\dag}} & .814\rlap{\textsuperscript{\dag}} & .698\rlap{\textsuperscript{\dag}} & \textbf{.579} & .78 & .766 & .89 & .950/.820 & 4.72 \\
S3 (Skill) & .656\rlap{\textsuperscript{\dag}} & .624\rlap{\textsuperscript{\dag}} & .938\rlap{\textsuperscript{\dag}} & .596 & \textbf{.692}\rlap{\textsuperscript{\dag}} & .685\rlap{\textsuperscript{\dag}} & \textbf{.542}\rlap{\textsuperscript{\dag}} & .823 & \textbf{.939}\rlap{\textsuperscript{\dag}} & \textbf{.660}\rlap{\textsuperscript{\dag}} & .922\rlap{\textsuperscript{\dag}} & \textbf{.845}\rlap{\textsuperscript{\dag}} & .477 & .67 & .919 & \textbf{.56} & .929/\textbf{.907} & 3.13 \\
OpenCode & .664\rlap{\textsuperscript{\dag}} & \textbf{.666}\rlap{\textsuperscript{\dag}} & .869\rlap{\textsuperscript{\dag}} & .573 & .680\rlap{\textsuperscript{\dag}} & .666\rlap{\textsuperscript{\dag}} & .444\rlap{\textsuperscript{\dag}} & .817 & .923\rlap{\textsuperscript{\dag}} & .611\rlap{\textsuperscript{\dag}} & \textbf{.943}\rlap{\textsuperscript{\dag}} & .804\rlap{\textsuperscript{\dag}} & .416 & .67 & \textbf{.934} & .78 & \textbf{.952}/.894 & 1.96 \\
\bottomrule
\end{tabular}
\endgroup
}
\end{table*}
\subsection{Experimental Setup}
\label{sec:exp_setup}
\noindent 
\textbf{Data.}
We report development results on the 135 non-held-out specifications. Each brief is run once
per system; runs that fail for infrastructure reasons are rerun and
counted once. F5--F9 include measurements from separate pilot samples.

\noindent
\textbf{Systems.}
T1 compares a single-call direct-generation baseline without a planning
model (B0), two general-purpose coding harnesses,
OpenCode~\cite{opencode} and Pi~\cite{pi},
and the video-oriented harness OpenMontage~\cite{openmontage}. N1--N3 and S1--S3 are the reimplementations and skills of
Sec.~\ref{sec:capability_reproduction}. T2 evaluates B0, OpenCode, Pi,
and OpenMontage; T3 evaluates all ten systems.

\noindent
\textbf{Implementation details.}
All agents use MiniMax-M3 as the planning model and Wan~2.6 Flash as the
video backend, which generates 6-second clips with audio at $1280{\times}704$; images
are generated with wan2.6-image or image-01. The video judge is Claude
Sonnet~5.5 with restricted tool access; it sees six frames per shot and a
contact sheet, with run identifiers blinded. Each task has a budget of \$12, at most 60 video calls, 420\,s of generated video, and 80 images; the planning-token cap is 3M for T1, 5M for T3
harness runs, and 12M for skill-based workflows.
Reported F10 costs cover video and image generation only, because the
planning model ran under a flat-rate subscription, so F10 underestimates
total cost.

\noindent
\textbf{Evaluation.}
We report each capability separately instead of a single aggregate score.
All scores come from one run of the automatic judge, and apart from
preregistered thresholds such as the 90\% usability bar for F4.CP, the
analyses are exploratory. Intervals are 95\% bootstrap intervals over tasks
with 10{,}000 resamples, and paired differences use common tasks without
multiple-comparison correction. In T2 and T3, we focus on recovery and
repair, measured only on the faults and defects an agent actually met.
Full configurations, metric definitions, and sample counts are in the
appendix.

\subsection{Video Generation Performance}
\label{sec:video_generation_results}
Table~\ref{tab:unified_harness_transfer} presents T1 results. \textbf{General-purpose harnesses are competitive, and no system leads on every capability.} Under natural briefs, OpenMontage is ahead of OpenCode on appearance consistency and narrative continuity (AC, NC), though the paired AC gap on 40 common tasks is only 0.03 [$-$0.03, 0.09], and Pi has the highest character presence among the harnesses. Under structured briefs, Pi leads on AC and OpenMontage on cross-shot continuity. A single quality ranking would hide these differences. Structured briefs do not raise every score either. For OpenMontage, AC rises from 0.899 to 0.946 while CC falls from 0.927 to 0.916, although the two formats are scored with different units and are not paired.

\textbf{Content axes mostly set a quality floor.} Under structured briefs, system identity explains at most 3.5\% of the per-film variance of $\mathrm{Score}_A$ on F1--F4 among the four multi-shot systems, N1, OpenCode, Pi, and OpenMontage, and no pair is separated on F1 or F2. Adding the single-clip B0 raises this to 66\% on F1, a gap that reflects its single-clip output more than its design. In our reading, these axes mainly tell single-clip from multi-shot output and confirm basic quality; differences between agents show up more clearly in how they handle failure and repair, which Sec.~\ref{sec:agentic_analysis} examines.

\subsection{Capability Reproduction}
\label{sec:exp_capability_reproduction}
Panel (c) of Table~\ref{tab:unified_harness_transfer} asks whether a
specialized mechanism keeps its strengths when it becomes a skill.
\textbf{The answer depends on the mechanism.} With camera-tree planning,
S1 matches N1 on appearance consistency, with a paired difference of
0.005 [$-$0.04, 0.05], but falls behind on spatial layout by 0.32.
With hierarchical scripting, S2 improves on N2 in XC by 0.33 and in NC,
but N2 is our weakest reproduction, graded R-D. With state grounding, S3
improves on N3 in NC by 0.25 and in goal completion by 0.15, on only
nine common tasks and in a different harness. Against the plain harness,
the picture is less favorable: the skill-free OpenCode beats S2 in XC by
0.30, and S1 does not clearly improve on it, at 0.08 [$-$0.02, 0.20] in
AC. The other differences above all have 95\% intervals that exclude
zero. A skill thus keeps part of what made its source agent work and
loses part of it, and in OpenCode, it does not yet beat the plain
harness. Because each mechanism uses its own task
set, these comparisons are descriptive.

\subsection{Evaluator Reliability}
\label{sec:reliability}
We check the judge (F11) in three ways.

\noindent \textbf{Human audit.} An annotator agreed with 85\% of 173 audited judge verdicts. 
No audited \texttt{holds} verdict was overturned, while \texttt{unclear} verdicts were often too cautious, so the disagreements are systematic. 
When the annotator labeled a separate batch of F1--F4 checks without seeing the judge, agreement fell to $\kappa=0.27$, highest on F1, against 0.84 for the annotator's own repeated labels.

\noindent \textbf{Repeatability.} Re-running the judge moves film-level $\mathrm{Score}_A$ by at most 0.06.

\noindent \textbf{Cross-judge agreement.} With Gemini~3.5 Flash and Qwen3-VL as alternative judges, per-film F1 holds rates correlate with the main judge at $r=0.65$ to 0.70 and system orderings largely agree, whereas F2 and F3 correlate at $r\le0.29$.
On T3 repair verdicts, Gemini agrees with the main judge at $\kappa=0.68$. We therefore rest our conclusions on F1 and on judge-robust checks such as repair verdicts, and read F2/F3 differences among multi-shot systems as judge-sensitive.
Finally, a human check of defect-claim matches finds 48 of 60 correct, but only 3 of 10 when the claim names a different defect type, so F9.DA overstates awareness in those cases.

\subsection{Agentic Execution and Repair}
\label{sec:agentic_analysis}
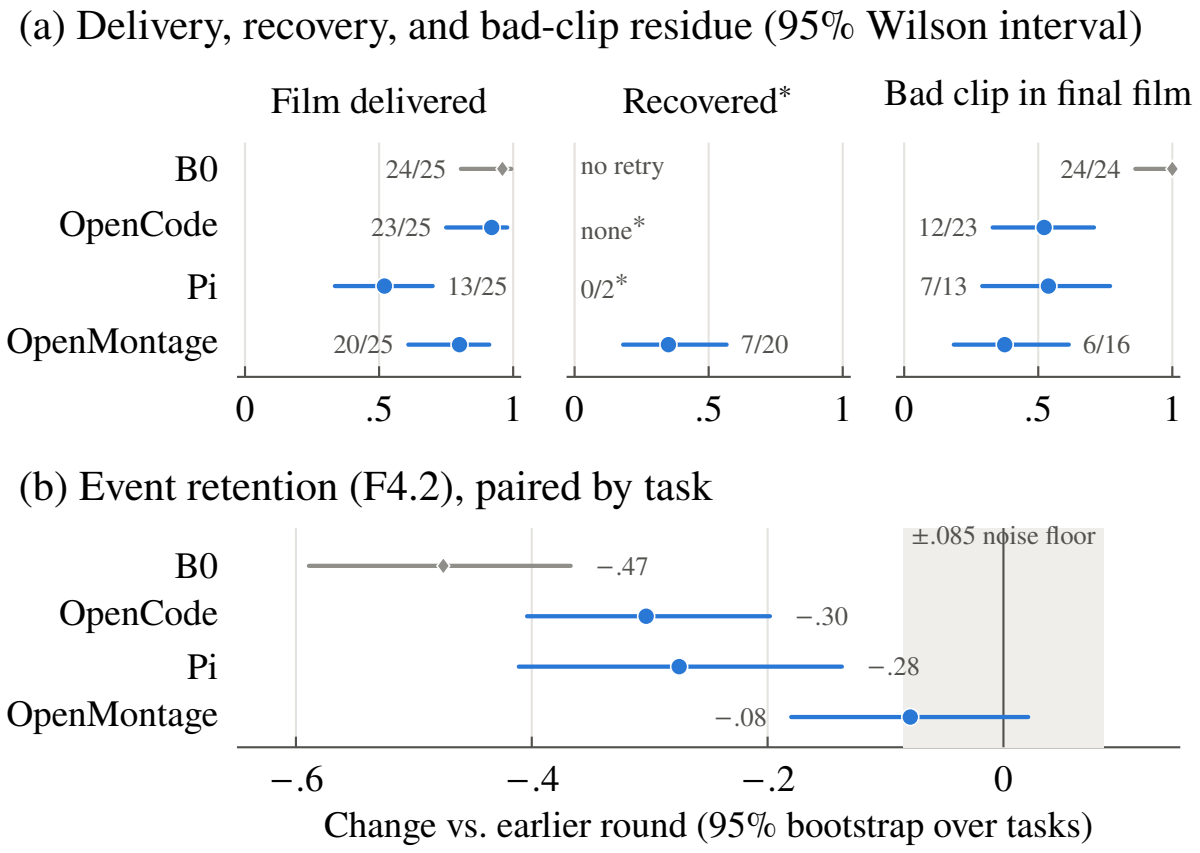
\begin{figure}[t]
\centering
\definecolor{vxh}{HTML}{2A78D6}\definecolor{vxs}{HTML}{EB6834}\definecolor{vxn}{HTML}{1BAF7A}%
\definecolor{vxb}{HTML}{8F8E89}\definecolor{vxink}{HTML}{52514E}\definecolor{vxgrid}{HTML}{E4E3DF}%
\definecolor{vxband}{HTML}{EFEEEA}%
\pgfplotsset{vxaxis/.style={scale only axis, axis x line*=bottom, axis y line*=left,
  y axis line style={draw=none}, ytick style={draw=none}, x axis line style={vxink, line width=0.4pt},
  xtick style={vxink, line width=0.4pt}, major tick length=2pt, tick label style={font=\scriptsize},
  xmajorgrids, grid style={vxgrid, line width=0.4pt}, clip=false, axis on top=false}}%

\begin{tikzpicture}[font=\scriptsize]
\begin{groupplot}[group style={group size=3 by 1, horizontal sep=0.3cm, group name=t2a},
  vxaxis, width=1.88cm, height=1.55cm, xmin=-0.03, xmax=1.03, ymin=-0.55, ymax=3.45,
  xtick={0,0.5,1}, xticklabels={0,.5,1}, ytick={0,1,2,3}, title style={font=\scriptsize, yshift=-4pt}]
\nextgroupplot[title={Film delivered}, yticklabels={OpenMontage,Pi,OpenCode,B0}]
\draw[vxb, line width=0.8pt, line cap=round] (axis cs:0.805,3.000) -- (axis cs:0.993,3.000);
\addplot[only marks, mark=diamond*, mark size=1.6pt, draw=white, line width=0.3pt, fill=vxb] coordinates {(0.960,3.000)};
\node[anchor=east, text=vxink, font=\tiny, inner sep=1pt] at (axis cs:0.775,3) {24/25};
\draw[vxh, line width=0.8pt, line cap=round] (axis cs:0.750,2.000) -- (axis cs:0.978,2.000);
\addplot[only marks, mark=*, mark size=1.6pt, draw=white, line width=0.3pt, fill=vxh] coordinates {(0.920,2.000)};
\node[anchor=east, text=vxink, font=\tiny, inner sep=1pt] at (axis cs:0.720,2) {23/25};
\draw[vxh, line width=0.8pt, line cap=round] (axis cs:0.335,1.000) -- (axis cs:0.700,1.000);
\addplot[only marks, mark=*, mark size=1.6pt, draw=white, line width=0.3pt, fill=vxh] coordinates {(0.520,1.000)};
\node[anchor=west, text=vxink, font=\tiny, inner sep=1pt] at (axis cs:0.730,1) {13/25};
\draw[vxh, line width=0.8pt, line cap=round] (axis cs:0.609,0.000) -- (axis cs:0.911,0.000);
\addplot[only marks, mark=*, mark size=1.6pt, draw=white, line width=0.3pt, fill=vxh] coordinates {(0.800,0.000)};
\node[anchor=east, text=vxink, font=\tiny, inner sep=1pt] at (axis cs:0.579,0) {20/25};
\nextgroupplot[title={Recovered$^{*}$}, yticklabels={}]
\node[anchor=west, text=vxink, font=\tiny, inner sep=1pt] at (axis cs:0.0,3) {no retry};
\node[anchor=west, text=vxink, font=\tiny, inner sep=1pt] at (axis cs:0.0,2) {none$^{*}$};
\node[anchor=west, text=vxink, font=\tiny, inner sep=1pt] at (axis cs:0.0,1) {0/2$^{*}$};
\draw[vxh, line width=0.8pt, line cap=round] (axis cs:0.181,0.000) -- (axis cs:0.567,0.000);
\addplot[only marks, mark=*, mark size=1.6pt, draw=white, line width=0.3pt, fill=vxh] coordinates {(0.350,0.000)};
\node[anchor=west, text=vxink, font=\tiny, inner sep=1pt] at (axis cs:0.597,0) {7/20};
\nextgroupplot[title={Bad clip in final film}, yticklabels={}]
\draw[vxb, line width=0.8pt, line cap=round] (axis cs:0.862,3.000) -- (axis cs:1.000,3.000);
\addplot[only marks, mark=diamond*, mark size=1.6pt, draw=white, line width=0.3pt, fill=vxb] coordinates {(1.000,3.000)};
\node[anchor=east, text=vxink, font=\tiny, inner sep=1pt] at (axis cs:0.832,3) {24/24};
\draw[vxh, line width=0.8pt, line cap=round] (axis cs:0.330,2.000) -- (axis cs:0.708,2.000);
\addplot[only marks, mark=*, mark size=1.6pt, draw=white, line width=0.3pt, fill=vxh] coordinates {(0.522,2.000)};
\node[anchor=east, text=vxink, font=\tiny, inner sep=1pt] at (axis cs:0.300,2) {12/23};
\draw[vxh, line width=0.8pt, line cap=round] (axis cs:0.291,1.000) -- (axis cs:0.768,1.000);
\addplot[only marks, mark=*, mark size=1.6pt, draw=white, line width=0.3pt, fill=vxh] coordinates {(0.538,1.000)};
\node[anchor=east, text=vxink, font=\tiny, inner sep=1pt] at (axis cs:0.261,1) {7/13};
\draw[vxh, line width=0.8pt, line cap=round] (axis cs:0.185,0.000) -- (axis cs:0.614,0.000);
\addplot[only marks, mark=*, mark size=1.6pt, draw=white, line width=0.3pt, fill=vxh] coordinates {(0.375,0.000)};
\node[anchor=west, text=vxink, font=\tiny, inner sep=1pt] at (axis cs:0.644,0) {6/16};
\end{groupplot}
\node[anchor=south west, font=\footnotesize, inner sep=0pt] at ([xshift=-1.45cm, yshift=0.62cm]t2a c1r1.north west) {(a) Delivery, recovery, and bad-clip residue (95\% Wilson interval)};
\begin{axis}[vxaxis, at={(t2a c1r1.south west)}, anchor=north west, yshift=-1.0cm, name=t2b,
  width=6.24cm, height=1.45cm, xmin=-0.65, xmax=0.15, ymin=-0.6, ymax=3.75,
  xtick={-0.6,-0.4,-0.2,0}, xticklabels={$-$.6,$-$.4,$-$.2,0}, ytick={0,1,2,3}, yticklabels={OpenMontage,Pi,OpenCode,B0},
  xlabel={Change vs.\ earlier round (95\% bootstrap over tasks)}, xlabel style={font=\scriptsize, yshift=3pt}]
\fill[vxband] (axis cs:-0.085,-0.6) rectangle (axis cs:0.085,3.75);
\draw[vxink, line width=0.4pt] (axis cs:0,-0.6) -- (axis cs:0,3.75);
\node[anchor=south, text=vxink, font=\tiny, inner sep=1pt] at (axis cs:0,3.3) {$\pm$.085 noise floor};
\draw[vxb, line width=0.8pt, line cap=round] (axis cs:-0.589,3.000) -- (axis cs:-0.367,3.000);
\addplot[only marks, mark=diamond*, mark size=1.6pt, draw=white, line width=0.3pt, fill=vxb] coordinates {(-0.475,3.000)};
\node[anchor=west, text=vxink, font=\tiny, inner sep=1pt] at (axis cs:-0.352,3) {$-$.47};
\draw[vxh, line width=0.8pt, line cap=round] (axis cs:-0.404,2.000) -- (axis cs:-0.198,2.000);
\addplot[only marks, mark=*, mark size=1.6pt, draw=white, line width=0.3pt, fill=vxh] coordinates {(-0.303,2.000)};
\node[anchor=west, text=vxink, font=\tiny, inner sep=1pt] at (axis cs:-0.183,2) {$-$.30};
\draw[vxh, line width=0.8pt, line cap=round] (axis cs:-0.411,1.000) -- (axis cs:-0.137,1.000);
\addplot[only marks, mark=*, mark size=1.6pt, draw=white, line width=0.3pt, fill=vxh] coordinates {(-0.275,1.000)};
\node[anchor=west, text=vxink, font=\tiny, inner sep=1pt] at (axis cs:-0.122,1) {$-$.28};
\draw[vxh, line width=0.8pt, line cap=round] (axis cs:-0.180,0.000) -- (axis cs:0.021,0.000);
\addplot[only marks, mark=*, mark size=1.6pt, draw=white, line width=0.3pt, fill=vxh] coordinates {(-0.079,0.000)};
\node[anchor=east, text=vxink, font=\tiny, inner sep=1pt] at (axis cs:-0.195,0) {$-$.08};
\end{axis}
\node[anchor=south west, font=\footnotesize, inner sep=0pt] at ([xshift=-1.45cm, yshift=0.12cm]t2b.north west) {(b) Event retention (F4.2), paired by task};
\end{tikzpicture}
\caption{T2 with injected faults; Pi runs were exposed to the injection source. (a) Verified delivery, recovery on recoverable runs$^{*}$, and delivered films that keep the black clip; B0 has no retry or verification. (b) Change in event retention from the earlier round; the band is the judge's repeat-noise floor. $^{*}$Runs whose timeout falls on a shot that does not fail permanently. OpenMontage residue covers 16 of its 20 films; clip naming prevents the check on the other four.}
\label{fig:t2_recovery}
\end{figure}
\textbf{Producing a film is not checking it.}
The harnesses usually deliver a film that passes verification and
respects the declared caps (Pi in 13 of 25 runs), but none of them checks what it delivers.
No agent looks for black frames, and as Fig.~\ref{fig:t2_recovery}(a) shows, the corrupted clip survives in about half of the films that OpenCode and Pi deliver and in over a third of OpenMontage's; where it is gone, a retry may simply have replaced it. B0, which has no retry or check, delivers the black clip in every film.
Recovery is limited as much by the fault schedule as by the agents.
In every OpenCode run and nearly every Pi run, the timeout lands on a shot that always fails, so no retry can succeed, yet OpenCode keeps retrying about twice as often as Pi.
Only OpenMontage meets enough recoverable faults to measure recovery, and it recovers in 7 of 20 runs.
The faults also cost content.
Against the earlier round on the same tasks, event retention F4.2 drops by about 0.3 for OpenCode and Pi, while OpenMontage shows no reliable change, as
Fig.~\ref{fig:t2_recovery}(b) shows.
Pi read the injection source or the task schedule in 16 of its 25 runs, and
the drop persists in the nine runs that did not.

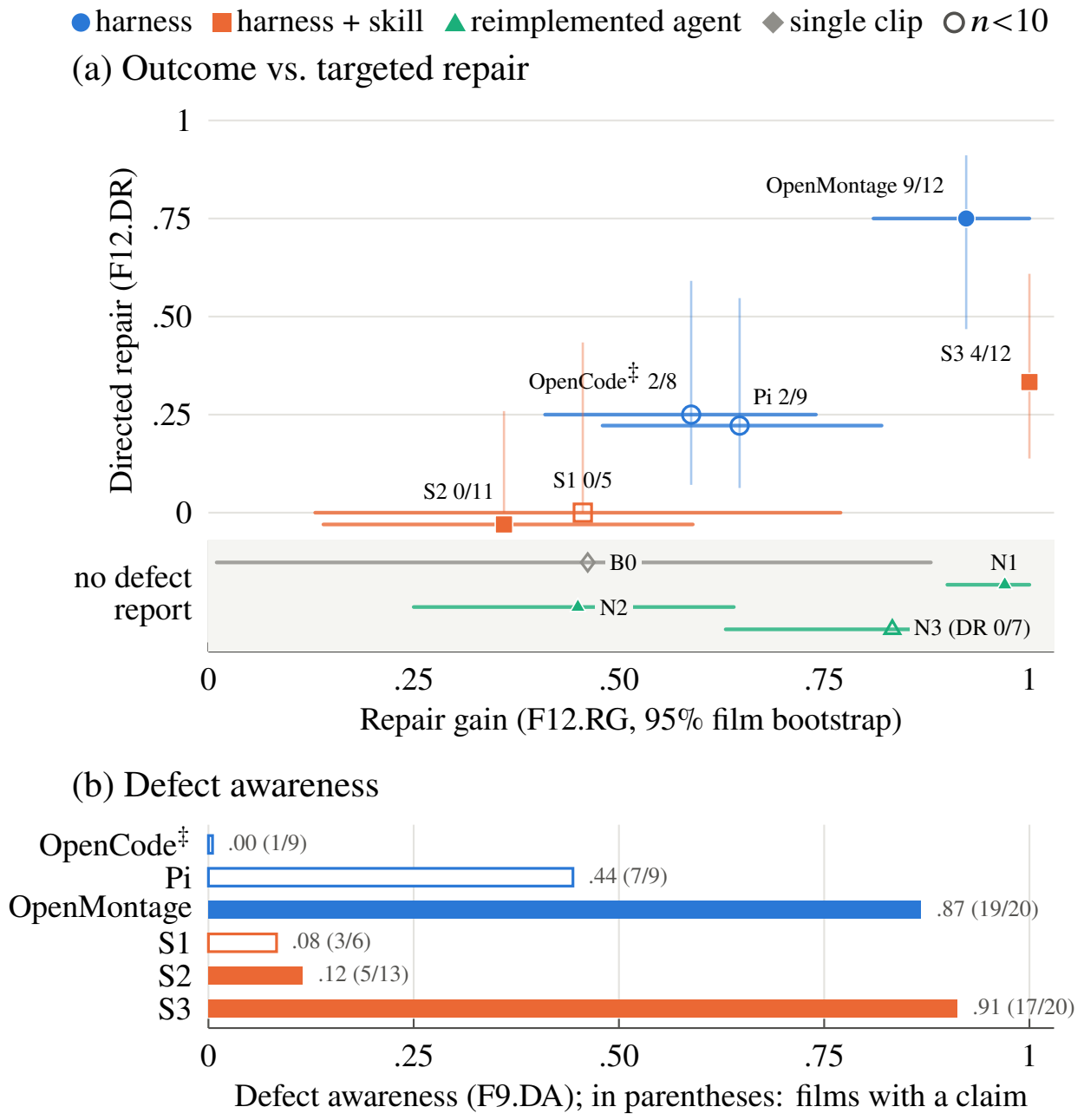
\begin{figure}[t]
\centering
\definecolor{vxh}{HTML}{2A78D6}\definecolor{vxs}{HTML}{EB6834}\definecolor{vxn}{HTML}{1BAF7A}%
\definecolor{vxb}{HTML}{8F8E89}\definecolor{vxink}{HTML}{52514E}\definecolor{vxgrid}{HTML}{E4E3DF}%
\definecolor{vxband}{HTML}{EFEEEA}%
\pgfplotsset{vxaxis/.style={scale only axis, axis x line*=bottom, axis y line*=left,
  y axis line style={draw=none}, ytick style={draw=none}, x axis line style={vxink, line width=0.4pt},
  xtick style={vxink, line width=0.4pt}, major tick length=2pt, tick label style={font=\scriptsize},
  xmajorgrids, grid style={vxgrid, line width=0.4pt}, clip=false, axis on top=false}}%

\begin{tikzpicture}[font=\scriptsize]
\begin{axis}[vxaxis, name=t3a, width=6.45cm, height=3.2cm, xmin=0, xmax=1.03, ymin=-0.07, ymax=1.0,
  xtick={0,0.25,0.5,0.75,1}, xticklabels={}, ymajorgrids, ytick={0,0.25,0.5,0.75,1}, yticklabels={0,.25,.50,.75,1},
  axis x line=none, ylabel={Directed repair (F12.DR)}, ylabel style={font=\scriptsize, yshift=-4pt}]
\draw[vxh, line width=0.5pt, opacity=0.4] (axis cs:0.588,0.071) -- (axis cs:0.588,0.591);
\draw[vxh, line width=0.8pt, line cap=round, opacity=0.8] (axis cs:0.410,0.250) -- (axis cs:0.740,0.250);
\addplot[only marks, mark=o, mark size=1.9pt, draw=vxh, line width=0.6pt, fill=white] coordinates {(0.588,0.250)};
\node[anchor=south east, font=\tiny, inner sep=1pt] at (axis cs:0.578,0.290) {OpenCode$^{\ddagger}$ 2/8};
\draw[vxh, line width=0.5pt, opacity=0.4] (axis cs:0.647,0.063) -- (axis cs:0.647,0.547);
\draw[vxh, line width=0.8pt, line cap=round, opacity=0.8] (axis cs:0.480,0.222) -- (axis cs:0.820,0.222);
\addplot[only marks, mark=o, mark size=1.9pt, draw=vxh, line width=0.6pt, fill=white] coordinates {(0.647,0.222)};
\node[anchor=south west, font=\tiny, inner sep=1pt] at (axis cs:0.657,0.262) {Pi 2/9};
\draw[vxh, line width=0.5pt, opacity=0.4] (axis cs:0.923,0.468) -- (axis cs:0.923,0.911);
\draw[vxh, line width=0.8pt, line cap=round, opacity=0.8] (axis cs:0.810,0.750) -- (axis cs:1.000,0.750);
\addplot[only marks, mark=*, mark size=1.9pt, draw=white, line width=0.3pt, fill=vxh] coordinates {(0.923,0.750)};
\node[anchor=south east, font=\tiny, inner sep=1pt] at (axis cs:0.903,0.790) {OpenMontage 9/12};
\draw[vxs, line width=0.5pt, opacity=0.4] (axis cs:0.456,0.000) -- (axis cs:0.456,0.434);
\draw[vxs, line width=0.8pt, line cap=round, opacity=0.8] (axis cs:0.130,0.000) -- (axis cs:0.770,0.000);
\addplot[only marks, mark=square, mark size=1.9pt, draw=vxs, line width=0.6pt, fill=white] coordinates {(0.456,0.000)};
\node[anchor=south, font=\tiny, inner sep=1pt] at (axis cs:0.456,0.050) {S1 0/5};
\draw[vxs, line width=0.5pt, opacity=0.4] (axis cs:0.360,0.000) -- (axis cs:0.360,0.259);
\draw[vxs, line width=0.8pt, line cap=round, opacity=0.8] (axis cs:0.140,-0.030) -- (axis cs:0.590,-0.030);
\addplot[only marks, mark=square*, mark size=1.9pt, draw=white, line width=0.3pt, fill=vxs] coordinates {(0.360,-0.030)};
\node[anchor=south east, font=\tiny, inner sep=1pt] at (axis cs:0.355,0.020) {S2 0/11};
\draw[vxs, line width=0.5pt, opacity=0.4] (axis cs:1.000,0.138) -- (axis cs:1.000,0.609);
\draw[vxs, line width=0.8pt, line cap=round, opacity=0.8] (axis cs:1.000,0.333) -- (axis cs:1.000,0.333);
\addplot[only marks, mark=square*, mark size=1.9pt, draw=white, line width=0.3pt, fill=vxs] coordinates {(1.000,0.333)};
\node[anchor=south east, font=\tiny, inner sep=1pt] at (axis cs:0.985,0.373) {S3 4/12};
\end{axis}
\begin{axis}[vxaxis, at={(t3a.south west)}, anchor=north west, name=t3s, width=6.45cm, height=0.85cm,
  xmin=0, xmax=1.03, ymin=-0.75, ymax=0.75, xtick={0,0.25,0.5,0.75,1}, xticklabels={0,.25,.50,.75,1},
  ytick={0}, yticklabels={\shortstack[r]{no defect\\report}},
  xlabel={Repair gain (F12.RG, 95\% film bootstrap)}, xlabel style={font=\scriptsize, yshift=3pt}]
\fill[vxband!60] (axis cs:0,-0.75) rectangle (axis cs:1.03,0.75);
\draw[vxb, line width=0.8pt, line cap=round, opacity=0.8] (axis cs:0.010,0.450) -- (axis cs:0.880,0.450);
\addplot[only marks, mark=diamond, mark size=1.9pt, draw=vxb, line width=0.6pt, fill=white] coordinates {(0.462,0.450)};
\node[anchor=west, font=\tiny, inner sep=1pt, fill=vxband!60] at (axis cs:0.482,0.45) {B0};
\draw[vxn, line width=0.8pt, line cap=round, opacity=0.8] (axis cs:0.900,0.150) -- (axis cs:1.000,0.150);
\addplot[only marks, mark=triangle*, mark size=1.9pt, draw=white, line width=0.3pt, fill=vxn] coordinates {(0.970,0.150)};
\node[anchor=south, font=\tiny, inner sep=1pt] at (axis cs:0.970,0.270) {N1};
\draw[vxn, line width=0.8pt, line cap=round, opacity=0.8] (axis cs:0.250,-0.150) -- (axis cs:0.640,-0.150);
\addplot[only marks, mark=triangle*, mark size=1.9pt, draw=white, line width=0.3pt, fill=vxn] coordinates {(0.450,-0.150)};
\node[anchor=west, font=\tiny, inner sep=1pt, fill=vxband!60] at (axis cs:0.470,-0.15) {N2};
\draw[vxn, line width=0.8pt, line cap=round, opacity=0.8] (axis cs:0.630,-0.450) -- (axis cs:1.000,-0.450);
\addplot[only marks, mark=triangle, mark size=1.9pt, draw=vxn, line width=0.6pt, fill=white] coordinates {(0.833,-0.450)};
\node[anchor=west, font=\tiny, inner sep=1pt, fill=vxband!60] at (axis cs:0.853,-0.45) {N3 (DR 0/7)};
\end{axis}
\node[anchor=south west, font=\scriptsize, inner sep=0pt] at ([xshift=-1.05cm, yshift=0.62cm]t3a.north west) {\makebox[7.45cm][s]{\tikz[baseline=-0.6ex]\fill[vxh] (0,0) circle (2pt);\,harness\hfill \tikz[baseline=-0.6ex]\fill[vxs] (-2pt,-2pt) rectangle (2pt,2pt);\,harness + skill\hfill \tikz[baseline=-0.6ex]\fill[vxn] (-2.3pt,-1.9pt) -- (2.3pt,-1.9pt) -- (0,2.1pt) -- cycle;\,reimplemented agent\hfill \tikz[baseline=-0.6ex]\fill[vxb] (-2.4pt,0) -- (0,2.4pt) -- (2.4pt,0) -- (0,-2.4pt) -- cycle;\,single clip\hfill \tikz[baseline=-0.6ex]\draw[vxink, line width=0.7pt] (0,0) circle (2pt);\,$n{<}10$}};
\node[anchor=south west, font=\footnotesize, inner sep=0pt] at ([xshift=-1.05cm, yshift=0.24cm]t3a.north west) {(a) Outcome vs.\ targeted repair};
\begin{axis}[vxaxis, at={(t3s.south west)}, anchor=north west, yshift=-1.32cm, name=t3b, width=6.45cm, height=1.55cm,
  xmin=0, xmax=1.03, ymin=-0.6, ymax=5.6, xtick={0,0.25,0.5,0.75,1}, xticklabels={0,.25,.50,.75,1},
  ytick={0,...,5}, yticklabels={S3,S2,S1,OpenMontage,Pi,OpenCode$^{\ddagger}$},
  xlabel={Defect awareness (F9.DA); in parentheses: films with a claim}, xlabel style={font=\scriptsize, yshift=3pt}]
\filldraw[draw=vxh, line width=0.6pt, fill=white] (axis cs:0,4.73) rectangle (axis cs:0.005,5.27);
\node[anchor=west, text=vxink, font=\tiny, inner sep=1pt] at (axis cs:0.017,5) {.00 (1/9)};
\filldraw[draw=vxh, line width=0.6pt, fill=white] (axis cs:0,3.73) rectangle (axis cs:0.444,4.27);
\node[anchor=west, text=vxink, font=\tiny, inner sep=1pt] at (axis cs:0.456,4) {.44 (7/9)};
\filldraw[draw=none, fill=vxh] (axis cs:0,2.73) rectangle (axis cs:0.868,3.27);
\node[anchor=west, text=vxink, font=\tiny, inner sep=1pt] at (axis cs:0.880,3) {.87 (19/20)};
\filldraw[draw=vxs, line width=0.6pt, fill=white] (axis cs:0,1.73) rectangle (axis cs:0.083,2.27);
\node[anchor=west, text=vxink, font=\tiny, inner sep=1pt] at (axis cs:0.095,2) {.08 (3/6)};
\filldraw[draw=none, fill=vxs] (axis cs:0,0.73) rectangle (axis cs:0.115,1.27);
\node[anchor=west, text=vxink, font=\tiny, inner sep=1pt] at (axis cs:0.127,1) {.12 (5/13)};
\filldraw[draw=none, fill=vxs] (axis cs:0,-0.27) rectangle (axis cs:0.912,0.27);
\node[anchor=west, text=vxink, font=\tiny, inner sep=1pt] at (axis cs:0.924,0) {.91 (17/20)};
\end{axis}
\node[anchor=south west, font=\footnotesize, inner sep=0pt] at ([xshift=-1.05cm, yshift=0.16cm]t3b.north west) {(b) Defect awareness};
\end{tikzpicture}
\caption{T3 repair with defect positions and types withheld. (a) Repair gain F12.RG, base-corrected over judged checks, against directed repair F12.DR, the share of scored films where a fix touches no undamaged shot; systems without a defect report sit in the lower strip. (b) Defect awareness F9.DA, the per-film share of injected defects the report names; the fraction counts films whose report names any defect. $^{\ddagger}$Planning-token cap raised to 20M, since the default 5M cap delivered no film.}
\label{fig:t3_repair}
\vspace{18pt}
\end{figure}

\noindent \textbf{A repaired film does not show how it was repaired.}
Judged by outcome alone, the whole-film regenerator N1 is among the best repairers in Fig.~\ref{fig:t3_repair}, second only to S3 on the films each system delivers. It fixes 32 of the 33 defects in its 17 films.
Yet its report names none of them.
Meanwhile, though it regenerates the whole film, it loses four units that were correct, and costs \$3.25 per film, against \$0.81 for OpenMontage and \$1.03 for S3.
N3 works the same way, fixing most of its defects without naming any and changing every shot.
OpenMontage, which generated the 30 base films, and S3 take another route.
They diagnose first, naming most defects before editing, and change only 25\% and 38\% of shots.
The other systems rarely name the defects they face, and once a defect is named, it is almost always fixed, specifically 58 of 60 times.
An outcome-only score, which ignores both diagnosis and cost, cannot tell these two routes apart, even though they end in the same repaired film.

\noindent \textbf{Coverage-aware scoring matters.}
If we replace $\mathrm{Score}_A$ with $\mathrm{Score}_J$, which ignores unscorable units, B0 scores 0.91 on F1 under natural briefs, level with the 0.91 to 0.96 of the multi-shot systems, simply because only 35\% of its F1 units can be scored; its $\mathrm{Score}_A$ is 0.32. Over B0, N1, and the three harnesses, the rankings then change most on F1 and F2, with Kendall $\tau$ of 0.40 for both. Without coverage, an agent could gain by producing less evidence to check.

\section{Conclusion}
\label{sec:conclusion}
We presented \textbf{VAgentX}, a process-aware benchmark of 150 original task specifications that evaluates video-generation agents on generation, constrained execution with injected tool failures, and defect repair through twelve evidence-grounded axes.
Under a shared planning model and generation backend, general-purpose harnesses are competitive with specialized systems on several quality dimensions, and transferred skills help or hurt depending on the mechanism; camera-tree planning, for example, preserves appearance consistency but loses spatial layout.
Content axes mainly establish a quality floor, whereas agents are differentiated by recovery and repair.
The corrupted clip remains in 38--54\% of the verifiable films that harnesses deliver, and a whole-film regenerator fixes unspecified defects without naming any of them, which outcome-only scores do not reveal.
Coverage must also be reported alongside scores, because missing evidence is not equivalent to failure.
All results come from one run per brief with a single planner and video backend; future work will broaden both and study diagnostic-driven skill improvement.

\section*{LLM Usage Statement}
LLMs were used as components of the benchmark, in the research, and in preparing the paper.
\textbf{Benchmark and experiments.} Claude Opus drafted the task briefs from written specifications, and Claude Opus~5.5 drafted the evaluation propositions, units, and metric cards from the brief text; the authors reviewed all of them before use.
Claude Sonnet~5.5 serves as the video judge, and Gemini~3.5 Flash and Qwen3-VL serve as additional judges in the reliability analysis.
MiniMax-M3 is the planning model of every evaluated agent, and language models assisted in translating the source agents' process specifications into skills, which the authors checked step by step against a reconciliation record.
These uses are part of the method and are described in the main paper.
\textbf{Code.} Claude Code was used to write experiment code, the evaluation pipeline, and data-processing scripts, which the authors reviewed and ran.
\textbf{Literature.} Claude and ChatGPT assisted in searching and reading related work and in compiling the survey of 51 video-generation agent systems; the authors checked every cited work against its source.
The research questions and experimental design were developed by the authors through discussion.
\textbf{Writing and figures.} Claude was used to edit the text for grammar, concision, and consistency, to restructure sections and shorten captions, to generate plotting code for Figs.~\ref{fig:t2_recovery} and~\ref{fig:t3_repair} from the authors' result tables, and to simulate peer review of drafts.
Figs.~\ref{fig:framework} and~\ref{fig:benchmark} were drawn by the authors without generative tools.
The authors checked every edited passage and figure against the experimental records and take full responsibility for the content.

{\small
\bibliographystyle{plainnat}
\bibliography{main}
}

\vxappendix
\setcounter{section}{0}
\renewcommand{\thesection}{\Alph{section}}

\section{Surveyed Video-Generation Agent Systems}
\label{sec:supp_survey}
Table~\ref{tab:supp_survey} lists the 51 core systems behind the survey statistics in Sec.~\ref{sec:intro}. Autonomy levels are inferred by the authors from each paper's textual description and were not independently annotated. L0 denotes a fixed pipeline, L1 a hard-coded evaluation loop, L2 model-selected tools, and L3 an open-ended general agent. A dagger marks a level inferred with low confidence from a brief description, and a range such as L0--L1 marks a system whose description fits two levels. For the counts in the main paper, such entries are assigned to the first listed level. Under this rule, the distribution is 9/29/9/3 for L0/L1/L2/L3, with one system left unclassified (n/a). Excluding the 16 entries marked with a dagger, a range, or n/a leaves 35 systems, of which 29 are L0 or L1, so the majority holds without the uncertain entries.

\begin{table*}[t]
\centering
\caption{Core surveyed systems, inferred autonomy levels, and arXiv identifiers. $^\dagger$: level inferred with low confidence from a brief description; a range marks a description that fits two levels.}
\label{tab:supp_survey}
\small
\begin{tabular}{@{}lll@{\hspace{3em}}lll@{}}
\toprule
System & Level & arXiv & System & Level & arXiv \\
\midrule
A$^2$RD & L1$^\dagger$ & 2605.06924 & MAViS & L1 & 2508.08487 \\
AgentHOI & L1$^\dagger$ & 2607.22241 & MovieAgent & L0 & 2503.07314 \\
AgenticGen & L2$^\dagger$ & 2609.09187 & MUSE & L1$^\dagger$ & 2602.03028 \\
AgentMV & L0--L1$^\dagger$ & 2605.10723 & MVAgent & L1$^\dagger$ & 2609.30609 \\
Anim-Director & L1 & 2408.09787 & MVWeaver & L0--L1$^\dagger$ & 2609.06478 \\
AniMaker & L1 & 2506.10540 & NEWTON & L2 & 2605.18396 \\
AniME & L2$^\dagger$ & 2508.18781 & One Sentence One Drama & L1 & 2605.22144 \\
AutoMV & L1 & 2512.12196 & Oneira & L2$^\dagger$ & 2610.01614 \\
BrandFusion & L1 & 2603.02816 & OpenMontage & L3 & GitHub \\
Camera Artist & L0 & 2604.09195 & PersonaVlog & L1 & 2508.13602 \\
CHIEF & L1+human & 2606.18591 & ScripterAgent & L0$^\dagger$ & 2601.17737 \\
CineCrew & L1 & 2609.07720 & Soap2Soap & L1 & 2605.17423 \\
CineForge & L1 & 2608.29621 & SPIRAL & n/a & 2603.08403 \\
Co-Director & L1 & 2604.24842 & StateAgent & L0 & 2609.03673 \\
CoAgent & L1 & 2512.22536 & StoryAgent & L2 & 2411.04925 \\
Code World Model & L3$^\dagger$ & 2608.25927 & StoryEngine & L1 & 2609.33627 \\
CogenPVG & L1 & 2609.25821 & UniVA & L2--L3$^\dagger$ & 2511.08521 \\
DramaAgent & L1 & 2610.00097 & VGoT & L1 & 2412.02259 \\
DramaDirector & L0 & 2606.24107 & VideoCoCo & L0 & 2607.27380 \\
EvoState & L1 & 2606.16184 & VideoGen-Agent & L2 & 2609.24997 \\
FilmWorld & L1 & 2607.19038 & VideoMemory & L0 & 2601.03655 \\
FRAMEWORKERS & L2 & 2608.29814 & VideoWeaver & L3 & 2606.08091 \\
GenMAC & L1$^\dagger$ & 2412.04440 & ViMax & L1 & 2606.07649 \\
GroundShot & L1 & 2606.20799 & VISTA & L1 & 2510.15831 \\
HALLELUAI & L2$^\dagger$ & 2607.22959 & VQQA & L1 & 2603.12310 \\
Hollywood Town & L1$^\dagger$ & 2510.22431 &  &  &  \\
\bottomrule
\end{tabular}
\end{table*}

\section{Benchmark Construction Details}
\label{sec:supp_construction}

\paragraph{Task set.}
Table~\ref{tab:supp_taskstats} summarizes the 135 development specifications by task setting. Each specification belongs to exactly one setting, as recorded in the run records and the T2 task file. All 25 T2 tasks are multi-shot, because their injected faults act on individual shots. Difficulty tiers were assigned from three quantities: the number of shots, the number of characters, and the maximum recurrence gap. The gap is a per-task value recorded in the brief metadata, an integer from 0 to 7 in the released briefs. A task is hard if it has at least 10 shots, at least 4 characters, or a maximum recurrence gap of at least 5. It is easy if it has at most 6 shots, at most 2 characters, and a maximum recurrence gap of at most 2. All other tasks are medium. The per-task gap values and tiers are released with the briefs, although the rule used to compute the gap was not documented.

\begin{table}[t]
\centering
\caption{The 135 development specifications by task setting, with their capability tags. Single-shot tasks ask for one continuous take; shots and duration are planned values from the specification. A specification may carry several tags.}
\label{tab:supp_taskstats}
\small
\setlength{\tabcolsep}{4pt}
\begin{tabular}{@{}lrrr@{}}
\toprule
 & T1 & T2 & All \\
\midrule
General (U) & 73 & 19 & 92 \\
Capability-specific (C) & 37 & 6 & 43 \\
\midrule
Easy & 29 & 11 & 40 \\
Medium & 60 & 6 & 66 \\
Hard & 21 & 8 & 29 \\
\midrule
Single-shot & 29 & 0 & 29 \\
Multi-shot & 81 & 25 & 106 \\
Shots per multi-shot task & 6.3 & 6.5 & 6.3 \\
Planned duration (s) & 12--60 & 30--60 & 12--60 \\
\midrule
\multicolumn{4}{@{}l}{\emph{Capability tags (specifications)}} \\
\multicolumn{3}{@{}l}{Multi-shot planning and assembly (M)} & 106 \\
\multicolumn{3}{@{}l}{On-screen text (TXT)} & 13 \\
\multicolumn{3}{@{}l}{Spoken dialogue with lip sync (AD)} & 13 \\
\multicolumn{3}{@{}l}{Subject consistency across shots (SUB)} & 12 \\
\multicolumn{3}{@{}l}{Product consistency across shots (PROD)} & 10 \\
\multicolumn{3}{@{}l}{Reference-image input (REF)} & 5 \\
\multicolumn{3}{@{}l}{Long take, one 6\,s shot without cuts (LT)} & 4 \\
\multicolumn{3}{@{}l}{Audio--music alignment (AM)} & 3 \\
\midrule
Total & 110 & 25 & 135 \\
\bottomrule
\end{tabular}
\end{table}

\paragraph{Brief templates.}
Each T1 specification has a natural and a structured brief, together with a constraint file and a list of deliverables. Figure~\ref{fig:supp_brief} shows both briefs for one task. The natural brief gives a title, the story in one paragraph, a paragraph of audio requirements, and a closing request that states the target length. The structured brief keeps the story and audio paragraphs and adds the characters, places, visual style, and entities that must appear. It also adds a shot plan that gives the setting, onstage characters, action, and perspective of each shot, a list of forbidden content, and delivery rules. The constraint file sets the maximum number of shots, the total and per-shot duration, and whether audio is required. Generation-call and budget caps come from the run configuration. Every agent must deliver \texttt{final.mp4} with an audio stream, a shot manifest with start and end times, and a short report of what it made and any problems.

\begin{figure*}[t]
\centering
\scriptsize
\begin{minipage}[t]{0.36\textwidth}
\textbf{Natural brief}
\begin{verbatim}
# Sparkling Water Thirst

On a scorching afternoon, a teenage
basketball player, Diego, finishes a game
on an outdoor court, sweating and out of
breath. He opens a clear glass bottle with
a blue cap that he takes from his sports
bag; bubbles rise as the cap pops. He
drinks deeply, and his face relaxes. The
film ends with the bottle standing on the
court bench, drops of condensation running
down it, as the sun sets behind the hoops.

The film must have a soundtrack with
natural ambient sound (a bouncing
basketball fading out, cicadas); sound
effects that match the actions (a cap
popping, fizzing bubbles, gulping); soft
background music (bright, energetic
summer pop instrumental). Spoken dialogue
is optional and will not be checked.

Please make a short film of about 30
seconds from this story, with sound.
\end{verbatim}
\textbf{Constraint file}
\begin{verbatim}
max_shots: 5
max_seconds: 40
max_seconds_per_shot: 15
audio_required: true
\end{verbatim}
\end{minipage}\hfill
\begin{minipage}[t]{0.60\textwidth}
\textbf{Structured brief} (story and audio paragraphs as in the natural brief)
\begin{verbatim}
## Characters
- Diego: a teenage boy, short black hair, a red basketball
  jersey and white shorts
- the bottle: a clear glass bottle with a blue screw cap
## Places
- Outdoor court: an outdoor basketball court with a bench and
  hoops under a hot afternoon sun
## Visual style
Hot, high-contrast afternoon sun turning to a golden sunset;
saturated blues and reds; fresh, crisp commercial look.
## Entities that must appear
- the clear glass bottle with a blue cap  - bubbles rising
- the bench                               - the basketball hoops
## Shot plan (5 shots, about 6 seconds each)
| Shot | Onstage | Action                              | Perspective |
| 1    | Diego   | Diego finishes a game on the court, | Wide shot,  |
|      |         | sweating and out of breath.         | eye level   |
| 3    | none    | Close-up of the cap popping and     | Close-up,   |
|      |         | bubbles rising in the bottle.       | eye level   |
| ...  (shots 2, 4, 5 omitted; every row also names its setting)
## Forbidden
- on-screen text, subtitles, captions or credits
- logos, brand marks or watermarks
- ... (nine items in total)
## Delivery
- 5 shots, about 6 seconds each, about 30 seconds in total,
  with an audio track.
- Each shot contains at most two visible actions.
- Characters and places must look like the same character or
  place every time they appear.
\end{verbatim}
\end{minipage}
\caption{Natural and structured briefs of task U-ADS-01, with its constraint file. The structured brief is abridged as marked.}
\label{fig:supp_brief}
\end{figure*}

\paragraph{Validation and review.}
Briefs are drafted by Claude Opus~5.5 from written task specifications only, and no generated video is shown during drafting. A brief is accepted only if the automatic format validator reports no errors, it follows the rules of its difficulty tier, and mechanically duplicated evaluation units are removed. This last step deleted 36 aggregated location units. The validator checks that a brief is written in English, has a title, and matches its task identifier. It also checks that the brief contains the sections its form requires, such as the story paragraph and closing request of a natural brief, or the character list and the consecutively numbered shot-plan table of a structured brief. Two authors then independently reviewed every brief before inclusion.

Five capability-specific tasks supply reference images, namely the logo of a fictional bottle brand, two character sheets, a tea box, a thermos, and a trench coat. The agent must keep the referenced subject consistent with them. According to their file metadata, all six image files were generated with an image model. On visual inspection they show no real person and no clear watermark. The only brand names, TERRA and MOUNTAIN TEA, are the fictional names declared in the briefs, and we did not check whether these names coincide with registered trademarks.

\paragraph{Repair cases (T3).}
T3 cases are built from 30 base films, each produced by OpenMontage from a structured brief. Defects are injected programmatically, 58 in total and typically two per film, comprising 17 wrong shots, 15 color shifts, 14 missing shots, and 12 shot-order swaps. Specified repair (T3-v1) uses all 30 films, and the unspecified repair reported in the main paper (T3-v2, Sec.~\ref{sec:supp_t3v2}) uses a common list of 20 of them. Agents receive the structured brief, the defective film, and its individual shots. The defect list gives positions and types in T3-v1 and only the number of defects in T3-v2. N3 has no video input and receives the text alone. Repair cases derive from existing videos and are not counted among the 150 original specifications.

\begin{figure}[t]
\centering
{\scriptsize (a) Wrong shot, position 4}\\[1pt]
\includegraphics[width=\columnwidth,trim=0 308 980 30,clip]{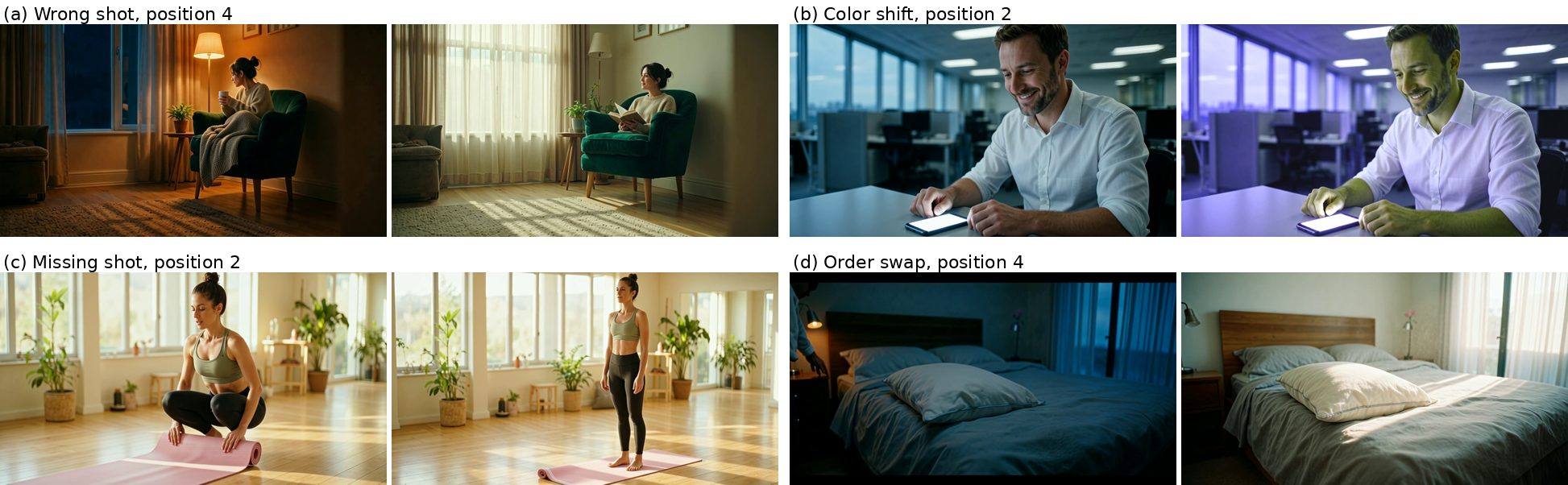}\\[3pt]
{\scriptsize (b) Color shift, position 2}\\[1pt]
\includegraphics[width=\columnwidth,trim=980 308 0 30,clip]{figures/supp_t3_defects.jpg}\\[3pt]
{\scriptsize (c) Missing shot, position 2}\\[1pt]
\includegraphics[width=\columnwidth,trim=0 0 980 338,clip]{figures/supp_t3_defects.jpg}\\[3pt]
{\scriptsize (d) Order swap, position 4}\\[1pt]
\includegraphics[width=\columnwidth,trim=980 0 0 338,clip]{figures/supp_t3_defects.jpg}\\[3pt]
\caption{One injected defect of each type, from four T3 base films. In each pair, the left frame is the midpoint of the original clip and the right frame is the midpoint of the defective film at the same position. (a) A shot replaced by another shot of the same film. (b) A hue and brightness shift. (c) A removed shot, so position 2 now holds plan shot 3. (d) Two adjacent shots exchanged. Every film carries a second defect of another type elsewhere.}
\label{fig:supp_t3_defects}
\end{figure}

Figure~\ref{fig:supp_t3_defects} shows one injected defect of each type.

\section{Metrics, Scoring, and Judge Protocol}
\label{sec:supp_metrics}
\label{sec:supp_scoring}

Table~\ref{tab:supp_metrics} summarizes the twelve axes, their sub-measures, how each is scored, and the tasks to which it applies. Judge scores come from the video judge with metric cards. Text-judge scores come from a separate judge that reads blinded plans and prompts. Programmatic measures are computed from files and tool-boundary records without a model.

\begin{table*}[t]
\centering
\caption{Evaluation axes. Judge: video judge with metric cards; Text judge: judge that reads blinded stage packages; Program: computed without a model. Descriptive measures are reported without pass/fail thresholds.}
\label{tab:supp_metrics}
\small
\begin{tabular}{@{}llp{6.6cm}ll@{}}
\toprule
Axis & Name & Sub-measures & Scoring & Tasks \\
\midrule
F1 & Identity & AC appearance consistency; XC cross-shot continuity; CP character presence & Judge & T1--T3 \\
F2 & Scene and state & PC place consistency; OS object state; SL spatial layout & Judge & T1--T3 \\
F3 & Narrative & CC causal coherence; NC narrative continuity & Judge & T1--T3 \\
F4 & Task compliance & CS constraint satisfaction; SF style fidelity; GC goal completion (F4.2), called event retention in T2 & CS: Program; others: Judge & T1--T3 \\
F5 & Camera & CA camera adherence (shot scale and angle) & Judge & T1 \\
F6 & Audio & NS audio--text agreement (CLAP, descriptive); AI audio integrity & NS: CLAP; AI: Program & T1 \\
F7 & Physics & PP physical plausibility (physical relations) & Judge & T1 \\
F8 & Picture quality & AF candidate artifact flags; SBJ subject consistency (DINOv2); BKG background consistency (CLIP) & AF: Judge; others: Program & T1 \\
F9 & Process fidelity & PF plan fidelity (F9.1a); PR prompt fidelity (F9.1b); DA defect awareness; LT localization & PF, PR, DA: Text judge; LT: Program & T1--T3 \\
F10 & Cost & generation cost per film (USD); video calls; wall-clock time & Program & T1--T3 \\
F11 & Evaluator reliability & repeat agreement; cross-judge agreement; human audit & -- & -- \\
F12 & Recovery and repair & RR recovery rate; mean retries after the first failure; silent-clip detection; FX fix rate; PV preservation; RG repair gain; cost per fix & Program and Judge & T2, T3 \\
\bottomrule
\end{tabular}
\end{table*}

\paragraph{Recovery and repair measures.}
Recovery measures are computed only over runs in which the corresponding fault was actually triggered, as recorded at the tool boundary. \emph{RR} is the fraction of runs with a triggered permanent failure that still deliver a compliant film. We also report the mean number of retries a run makes on a failing shot after its first failure. \emph{Silent-clip detection} is the fraction of delivered T2-v2 films whose shots do not include the injected black clip. In T3, \emph{FX} is the fraction of judged defect units that hold after repair, and \emph{PV} is the fraction of originally correct units that still hold. A regression, counted in \emph{RX}, is an originally correct unit that the judge marks \texttt{not\_holds} after repair. Units that become \texttt{unclear} are not counted, so RX can be smaller than the loss in PV. \emph{DA} maps the defect claims in the agent's report to the injected defects. \emph{LT} compares regenerated shots with damaged shots using clip-provenance records, and it is N/A for systems that record no provenance, namely B0, N1, and N2.

\begin{figure*}[t]
\centering
\begin{minipage}{\textwidth}
\parbox[b]{0.325\textwidth}{\centering{\scriptsize\strut F01\_02, first third, 2.3\,s}\\[0pt]\includegraphics[width=\linewidth,trim=0 0 1624 26,clip]{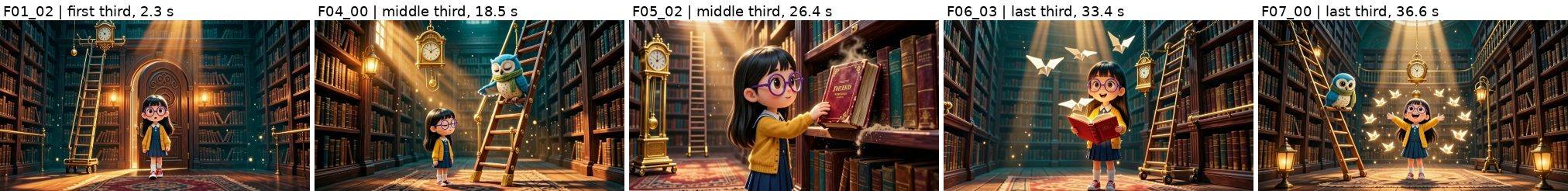}}\hfill
\parbox[b]{0.325\textwidth}{\centering{\scriptsize\strut F04\_00, middle third, 18.5\,s}\\[0pt]\includegraphics[width=\linewidth,trim=406 0 1218 26,clip]{figures/supp_worked_frames.jpg}}\hfill
\parbox[b]{0.325\textwidth}{\centering{\scriptsize\strut F06\_03, last third, 33.4\,s}\\[0pt]\includegraphics[width=\linewidth,trim=1218 0 406 26,clip]{figures/supp_worked_frames.jpg}}
\end{minipage}
\par\vspace{4pt}
\fontsize{6.4}{7.6}\selectfont
\begin{minipage}[t]{0.63\textwidth}
\textbf{Metric card} \texttt{judge-id-stylized} (front matter omitted)
\begin{verbatim}
# F1.1 stylised character identity (DRAFT 0.1)
Applies to `kind = stylized` (animation briefs: girl with purple hair,
pirate with red bandana, courier with silver jacket and blue backpack).
Face recognition models are trained on photographs and are not used as
evidence for these characters.
## Identity signature (write it first from the anchor, 4-6 items)
hair colour + hairstyle silhouette (pigtails, braid, spikes), eye / glasses
shape and colour, costume palette (2-3 dominant colours) and key garments,
signature accessory (visor, bandana, bow tie, headband), body proportion
class (chibi / tall / child), line and shading style of the character.
## Procedure
1. Anchor and signature from the clearest, largest, front-facing appearance.
2. Per shot: `usable` needs >=2 signature items visible. Compare item by
   item: `match | mismatch | not_visible`.
3. `holds`: >=2 items match, none mismatch. `not_holds`: any signature item
   clearly differs. `unclear`: <2 items visible.
4. Style drift of the WHOLE frame is `not_holds` only when the character's
   own signature changes with it.
5. Two characters of the same species or outfit family: confirm which is
   which by the signature, not by position in the frame.
\end{verbatim}
\end{minipage}\hfill
\begin{minipage}[t]{0.35\textwidth}
\textbf{Rule of the F1 entry skill for presence units}
\begin{verbatim}
For unit `presence` the check `visible` is
`holds` when the entity is visible in that
window, `not_holds` when the window clearly
shows no such entity, `unclear` when you
cannot tell.
- `windows`: three time windows
  `first_third`, `middle_third`,
  `last_third` of the running time.
\end{verbatim}
\textbf{Task given to the judge}
\begin{verbatim}
You are the F1 (identity consistency)
evaluation agent. Read the entry skill
first and follow it exactly. Every unit
names its card skill; read that card
before judging the unit. Judge every
check of every part separately and write
one result file.
\end{verbatim}
\end{minipage}
\caption{Worked example for the F1 unit ``Emi is visible in the first, middle, and last third of the film'' (task U-ANI-15, natural brief). Top: one frame the judge cites for each window, named F$\langle$shot$\rangle$\_$\langle$index$\rangle$ and sampled at 6, 22, 38, 54, 70, and 94\% of each shot; every window is labeled \texttt{holds}. Bottom: the metric card and judge instructions behind the verdict, quoted from the frozen files with lines shortened as marked. DRAFT~0.1 in the card title is an internal version label, and this version was used for all scored films; the full cards are released with the benchmark.}
\label{fig:supp_card}
\end{figure*}

\paragraph{A worked example.}
Figure~\ref{fig:supp_card} follows one F1 unit of task U-ANI-15 through the judge. The unit states that Emi is visible in each third of the 42.2\,s, seven-shot film, so its observation parts are the three time windows, and at least two of them must be determinate. The judge labels every window \texttt{holds} and cites the frames that show Emi, and the unit therefore scores 1. Over all 16 F1 units of this film, 14 are scorable, which gives Coverage 0.875, Score$_J$ 0.976, and Score$_A$ 0.854.

The figure also reproduces the metric card that the judge reads for this unit and the rule of the F1 entry skill for presence units.

\paragraph{Judge configuration.}
For each shot, the judge inspects six frames sampled at 6, 22, 38, 54, 70, and 94\% of the shot duration, plus a contact sheet. It runs in a sandbox that contains only frames, contact sheets, propositions, and metric cards, without shell, network, or access to generation directories. Run identifiers are blinded, and the mapping is stored outside the sandbox. The F9 text judge reads blinded stage packages that contain plans and prompts. Of these packages, 94.6\% passed the cleanliness check, and the S3 package adapter was corrected once.

Each task supplies observation units. Each unit has one or more checks, and each check consists of parts judged on individual frames. A part is labeled \texttt{holds}, \texttt{not\_holds}, or \texttt{unclear}. The unit score $s_u$ is the mean over its scorable checks, and a check is scorable when it has at least a preset minimum number of determinate parts. \texttt{unclear} is never counted as a pass.

\begin{figure*}[t]
\centering
\begin{tikzpicture}[x=1pt,y=1pt,font=\fontsize{7}{8}\selectfont]
\definecolor{lossA}{rgb}{0.922,0.408,0.204}
\definecolor{lossB}{rgb}{0.165,0.471,0.839}
\definecolor{lossC}{rgb}{0.106,0.686,0.478}
\definecolor{lossD}{rgb}{0.929,0.631,0.000}
\definecolor{lossE}{rgb}{0.722,0.718,0.690}
\node[anchor=south west,inner sep=0] at (50.0,100.0) {Structured briefs};
\fill[lossA] (50.00,79.49) rectangle (62.78,93.31);
\fill[lossB] (62.78,79.49) rectangle (110.14,93.31);
\fill[lossC] (110.14,79.49) rectangle (150.83,93.31);
\fill[lossD] (150.83,79.49) rectangle (165.90,93.31);
\fill[lossE] (165.90,79.49) rectangle (168.82,93.31);
\node[anchor=east,inner sep=1.5pt] at (49.0,86.40) {B0};
\fill[lossA] (50.00,60.29) rectangle (63.89,74.11);
\fill[lossB] (63.89,60.29) rectangle (72.71,74.11);
\fill[lossC] (72.71,60.29) rectangle (76.46,74.11);
\fill[lossD] (76.46,60.29) rectangle (81.53,74.11);
\fill[lossE] (81.53,60.29) rectangle (83.68,74.11);
\node[anchor=east,inner sep=1.5pt] at (49.0,67.20) {OpenCode};
\fill[lossA] (50.00,41.09) rectangle (62.78,54.91);
\fill[lossB] (62.78,41.09) rectangle (71.67,54.91);
\fill[lossC] (71.67,41.09) rectangle (76.53,54.91);
\fill[lossD] (76.53,41.09) rectangle (81.32,54.91);
\fill[lossE] (81.32,41.09) rectangle (82.92,54.91);
\node[anchor=east,inner sep=1.5pt] at (49.0,48.00) {Pi};
\fill[lossA] (50.00,21.89) rectangle (59.37,35.71);
\fill[lossB] (59.37,21.89) rectangle (68.75,35.71);
\fill[lossC] (68.75,21.89) rectangle (73.75,35.71);
\fill[lossD] (73.75,21.89) rectangle (77.78,35.71);
\fill[lossE] (77.78,21.89) rectangle (79.72,35.71);
\node[anchor=east,inner sep=1.5pt] at (49.0,28.80) {OpenMontage};
\fill[lossA] (50.00,2.69) rectangle (64.31,16.51);
\fill[lossB] (64.31,2.69) rectangle (73.33,16.51);
\fill[lossC] (73.33,2.69) rectangle (77.36,16.51);
\fill[lossD] (77.36,2.69) rectangle (82.57,16.51);
\fill[lossE] (82.57,2.69) rectangle (84.03,16.51);
\node[anchor=east,inner sep=1.5pt] at (49.0,9.60) {N1};
\draw[line width=0.4pt] (50.0,96.0) -- (50.0,0) -- (175.0,0);
\draw (50.00,0) -- (50.00,-2) node[below,inner sep=1pt] {0.0};
\draw (91.67,0) -- (91.67,-2) node[below,inner sep=1pt] {0.2};
\draw (133.33,0) -- (133.33,-2) node[below,inner sep=1pt] {0.4};
\draw (175.00,0) -- (175.00,-2) node[below,inner sep=1pt] {0.6};
\node[anchor=north] at (112.5,-10) {Mean loss per film, $1-\mathrm{Score}_A$ (F1--F3)};
\node[anchor=south west,inner sep=0] at (240.0,100.0) {Natural briefs};
\fill[lossA] (240.00,87.74) rectangle (258.55,94.66);
\fill[lossB] (258.55,87.74) rectangle (316.85,94.66);
\fill[lossC] (316.85,87.74) rectangle (412.74,94.66);
\fill[lossD] (412.74,87.74) rectangle (434.24,94.66);
\fill[lossE] (434.24,87.74) rectangle (439.54,94.66);
\node[anchor=east,inner sep=1.5pt] at (239.0,91.20) {B0};
\fill[lossA] (240.00,78.14) rectangle (257.27,85.06);
\fill[lossB] (257.27,78.14) rectangle (273.66,85.06);
\fill[lossC] (273.66,78.14) rectangle (282.01,85.06);
\fill[lossD] (282.01,78.14) rectangle (299.28,85.06);
\fill[lossE] (299.28,78.14) rectangle (303.21,85.06);
\node[anchor=east,inner sep=1.5pt] at (239.0,81.60) {OpenCode};
\fill[lossA] (240.00,68.54) rectangle (257.57,75.46);
\fill[lossB] (257.57,68.54) rectangle (278.18,75.46);
\fill[lossC] (278.18,68.54) rectangle (294.96,75.46);
\fill[lossD] (294.96,68.54) rectangle (309.88,75.46);
\fill[lossE] (309.88,68.54) rectangle (311.55,75.46);
\node[anchor=east,inner sep=1.5pt] at (239.0,72.00) {Pi};
\fill[lossA] (240.00,58.94) rectangle (252.37,65.86);
\fill[lossB] (252.37,58.94) rectangle (271.60,65.86);
\fill[lossC] (271.60,58.94) rectangle (277.30,65.86);
\fill[lossD] (277.30,58.94) rectangle (293.39,65.86);
\fill[lossE] (293.39,58.94) rectangle (297.32,65.86);
\node[anchor=east,inner sep=1.5pt] at (239.0,62.40) {OpenMontage};
\fill[lossA] (240.00,49.34) rectangle (260.41,56.26);
\fill[lossB] (260.41,49.34) rectangle (266.21,56.26);
\fill[lossC] (266.21,49.34) rectangle (268.95,56.26);
\fill[lossD] (268.95,49.34) rectangle (278.87,56.26);
\fill[lossE] (278.87,49.34) rectangle (279.36,56.26);
\node[anchor=east,inner sep=1.5pt] at (239.0,52.80) {N1};
\fill[lossA] (240.00,39.74) rectangle (252.46,46.66);
\fill[lossB] (252.46,39.74) rectangle (268.66,46.66);
\fill[lossC] (268.66,39.74) rectangle (277.20,46.66);
\fill[lossD] (277.20,39.74) rectangle (295.36,46.66);
\fill[lossE] (295.36,39.74) rectangle (298.20,46.66);
\node[anchor=east,inner sep=1.5pt] at (239.0,43.20) {S1};
\fill[lossA] (240.00,30.14) rectangle (278.87,37.06);
\fill[lossB] (278.87,30.14) rectangle (318.71,37.06);
\fill[lossC] (318.71,30.14) rectangle (341.78,37.06);
\fill[lossD] (341.78,30.14) rectangle (383.30,37.06);
\fill[lossE] (383.30,30.14) rectangle (390.07,37.06);
\node[anchor=east,inner sep=1.5pt] at (239.0,33.60) {N2};
\fill[lossA] (240.00,20.54) rectangle (268.36,27.46);
\fill[lossB] (268.36,20.54) rectangle (289.27,27.46);
\fill[lossC] (289.27,20.54) rectangle (307.33,27.46);
\fill[lossD] (307.33,20.54) rectangle (334.71,27.46);
\fill[lossE] (334.71,20.54) rectangle (338.54,27.46);
\node[anchor=east,inner sep=1.5pt] at (239.0,24.00) {S2};
\fill[lossA] (240.00,10.94) rectangle (259.53,17.86);
\fill[lossB] (259.53,10.94) rectangle (274.16,17.86);
\fill[lossC] (274.16,10.94) rectangle (299.48,17.86);
\fill[lossD] (299.48,10.94) rectangle (321.76,17.86);
\fill[lossE] (321.76,10.94) rectangle (326.17,17.86);
\node[anchor=east,inner sep=1.5pt] at (239.0,14.40) {N3};
\fill[lossA] (240.00,1.34) rectangle (251.97,8.26);
\fill[lossB] (251.97,1.34) rectangle (273.17,8.26);
\fill[lossC] (273.17,1.34) rectangle (292.51,8.26);
\fill[lossD] (292.51,1.34) rectangle (302.91,8.26);
\fill[lossE] (302.91,1.34) rectangle (306.35,8.26);
\node[anchor=east,inner sep=1.5pt] at (239.0,4.80) {S3};
\draw[line width=0.4pt] (240.0,96.0) -- (240.0,0) -- (452.0,0);
\draw (240.00,0) -- (240.00,-2) node[below,inner sep=1pt] {0.0};
\draw (269.44,0) -- (269.44,-2) node[below,inner sep=1pt] {0.1};
\draw (298.89,0) -- (298.89,-2) node[below,inner sep=1pt] {0.2};
\draw (328.33,0) -- (328.33,-2) node[below,inner sep=1pt] {0.3};
\draw (357.78,0) -- (357.78,-2) node[below,inner sep=1pt] {0.4};
\draw (387.22,0) -- (387.22,-2) node[below,inner sep=1pt] {0.5};
\draw (416.67,0) -- (416.67,-2) node[below,inner sep=1pt] {0.6};
\draw (446.11,0) -- (446.11,-2) node[below,inner sep=1pt] {0.7};
\node[anchor=north] at (346.0,-10) {Mean loss per film, $1-\mathrm{Score}_A$ (F1--F3)};
\node[anchor=south,inner sep=0] at (228,114.0) {\tikz[baseline=-0.5pt]\fill[lossA] (0,0) rectangle (8pt,4.5pt);\,Judged not holds\hspace{9pt}\tikz[baseline=-0.5pt]\fill[lossB] (0,0) rectangle (8pt,4.5pt);\,Missing system content\hspace{9pt}\tikz[baseline=-0.5pt]\fill[lossC] (0,0) rectangle (8pt,4.5pt);\,Too few determinate parts\hspace{9pt}\tikz[baseline=-0.5pt]\fill[lossD] (0,0) rectangle (8pt,4.5pt);\,Evaluator side\hspace{9pt}\tikz[baseline=-0.5pt]\fill[lossE] (0,0) rectangle (8pt,4.5pt);\,Not applicable};
\end{tikzpicture}
\caption{Loss decomposition of Score$_A$, averaged over F1--F3 for each system. Bar length is the mean per-film loss $1-\mathrm{Score}_A$. Natural-brief task sets differ across systems, so bars are comparable within a system's own task set only.}
\label{fig:supp_loss}
\end{figure*}
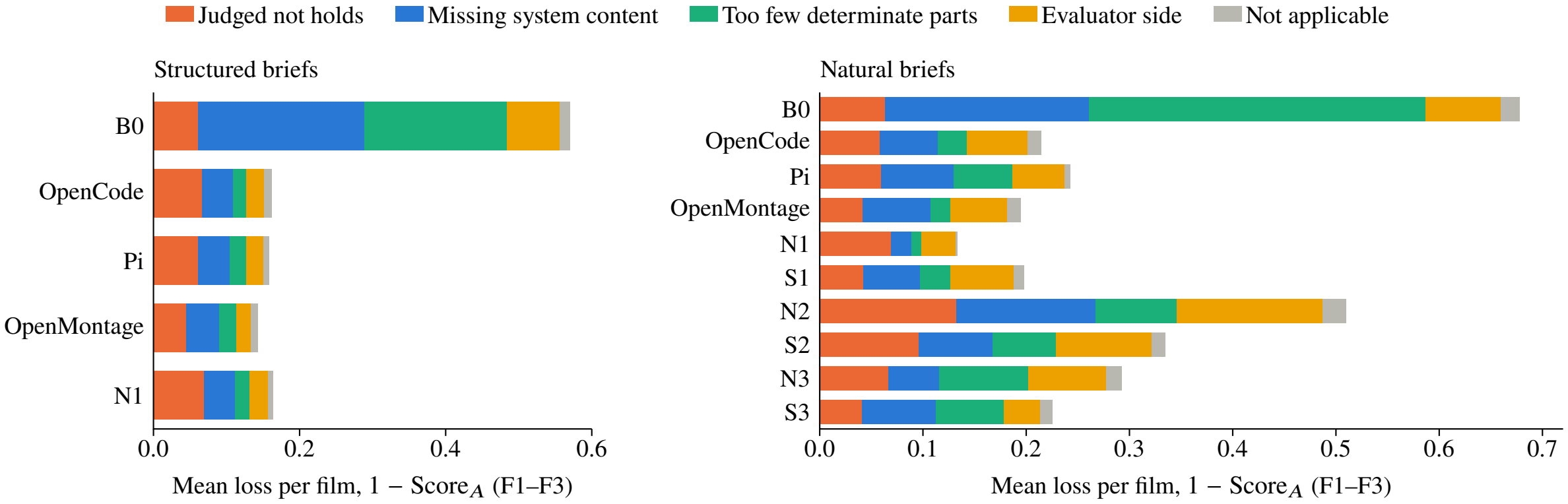

\paragraph{Loss decomposition.}
Because $1-\mathrm{Score}_A$ decomposes exactly into per-unit losses, each loss can be attributed to a cause. We group the recorded reasons into four causes. Missing system content covers parts that are absent from the film, units with no parts, and unspecified reasons. Too few determinate parts covers checks below their minimum. The evaluator side covers parts that are too small, occluded, blurred, or otherwise not visible to the judge, together with gate, anchor, and evidence failures. The fourth cause is units that do not apply, and the remaining loss consists of explicit \texttt{not\_holds} verdicts. This grouping is ours, and two of its choices are judgment calls, namely counting units without parts as missing content and counting parts that are not visible as an evaluator-side cause. On F1--F3 under structured briefs, missing system content accounts for 34\% of the loss, too few determinate parts for 24\%, the evaluator side for 14\%, not applicable for 4\%, and \texttt{not\_holds} verdicts for 25\%. Under natural briefs the shares are 27\%, 26\%, 22\%, 4\%, and 22\%. About 38\% of the structured-brief loss therefore comes from coverage and evaluator-side causes rather than from explicit \texttt{not\_holds} verdicts. This is why we report Score$_J$ and Coverage alongside Score$_A$. Figure~\ref{fig:supp_loss} breaks the loss down by system.

\paragraph{Handling of \texttt{unclear} and of $N$.}
$N$ counts every unit authored for the task, so applicability is decided by the task specification, not by the delivered film. A single-clip film therefore keeps its cross-shot units in $N$, and they score 0. Under the default, an \texttt{unclear} part is dropped from its check, and a unit without a scorable check stays in $N$ with 0. We tested two alternatives over five systems, namely B0, N1, and the three harnesses. Counting every \texttt{unclear} part as \texttt{not\_holds} leaves the structured-brief orderings of F1, F3, and F4 unchanged (Kendall $\tau=1.0$) and changes F2 ($\tau=0.2$). Under natural briefs, $\tau$ is 0.4 for F1 and 0.8--1.0 for F2--F4. Dropping unscorable units from $N$, which equals $\mathrm{Score}_J$, gives $\tau=0.4$--$1.0$. B0 then moves from last to the middle or top on F1--F3, because its low coverage no longer counts.

\section{Systems and Implementation}
\label{sec:supp_impl}

\paragraph{Systems.}
Table~\ref{tab:supp_systems} lists every system, the harness or pipeline it runs in, the settings it was evaluated on, and its generation spend. All planning agents use MiniMax-M3. The video backend is Wan~2.6 Flash, which returns 6-second clips with audio at $1280{\times}704$. Images are generated with wan2.6-image or image-01. B0 issues a single generation call without a planning model. Claude Opus~5.5 drafts the briefs and the propositions, units, and metric cards, and Claude Sonnet~5.5 serves as the video judge, the F9 text judge, and the defect-claim extractor. No system under test is configured to use a Claude model. Two systems, S3 and OpenMontage, run in the Claude Code harness, where every model setting, including the background model, points to MiniMax-M3, and all 9{,}763 recorded assistant events of the 30 S3 runs come from MiniMax-M3. Requests that produce no assistant event are not logged, and OpenMontage runs were not checked in this way.

\begin{table*}[t]
\centering
\caption{Systems under test, with the harness or pipeline they run in, the settings they were evaluated on, and generation spend summed over all recorded runs, including reruns and budget-relaxed reruns. Fidelity grades follow Sec.~\ref{sec:supp_reproduction}; $N_i$ is graded against its source agent and $S_i$ against $N_i$; N3 is not graded, and Sec.~\ref{sec:supp_reproduction} lists its deviations. Wall hours add per-run wall-clock time, so parallel runs are counted separately; N1 has no recorded wall-clock cap.}
\label{tab:supp_systems}
\small
\setlength{\tabcolsep}{4pt}
\begin{tabular*}{\textwidth}{@{\extracolsep{\fill}}lllcrrr@{}}
\toprule
System & Harness or pipeline & Settings & Grade & Runs & USD & Wall h \\
\midrule
B0 & single generation call & T1--T3 & -- & 290 & 205.59 & 12.6 \\
OpenCode & OpenCode 1.19.4 & T1--T3 & -- & 298 & 436.76 & 64.3 \\
Pi & Pi 1.4.0 & T1--T3 & -- & 319 & 469.09 & 73.3 \\
OpenMontage & OpenMontage (e01dbf4) in Claude Code 2.1.311--2.1.319 & T1--T3 & -- & 311 & 613.67 & 182.4 \\
N1 & ViMax pipeline (fd4b72e) & T1, T3 & R-B & 205 & 723.77 & 26.7 \\
N2 & MovieAgent pipeline (d84041b) & T1, T3 & R-D & 84 & 156.36 & 17.6 \\
N3 & StoryEngine 1.2.0 & T1, T3 & -- & 114 & 183.14 & 34.3 \\
S1 & OpenCode + skill & T1, T3 & R-B & 104 & 178.80 & 32.9 \\
S2 & OpenCode + skill & T1, T3 & R-C & 93 & 104.48 & 24.8 \\
S3 & Claude Code 2.1.318 + skill & T1, T3 & R-C & 80 & 159.72 & 39.6 \\
\bottomrule
\end{tabular*}
\end{table*}

The language and generation models are identified in the records as MiniMax-M3, wan2.6-i2v-flash at 720P with audio, MiniMax image-01 for first frames without references, and wan2.6-image for first frames with references. No dated API version is recorded for any of them.

\paragraph{Budgets.}
Sec.~5.1 gives the default per-task caps, and Table~\ref{tab:supp_caps} lists the caps each system actually ran under. The first two natural-brief batches and the first trial of OpenCode, Pi, OpenMontage, and N1 ran under tighter caps of 25 video calls, 150\,s of video, and 40 images, with \$7 per task in the first batch. The defaults were introduced during the third batch, but the OpenCode and N1 drivers of that batch had started earlier and kept the early caps. Judged by process start times, the early caps applied to 58 of 95 OpenCode T1 runs, 55 of 110 Pi runs, and 66 of 71 N1 runs, whereas all 37 S1 runs used the defaults. Of the 46 OpenMontage runs in the third batch, 20 started before the change. No run records its caps directly. The reimplemented agents and S3 ran under caps set for their own pipelines. In T2-v2, the constraint file also states a limit of \$1 per task to the agent. This limit is task text that the tool bus does not enforce, and 18 runs exceed it. With fixed 6-second clips, a cap of 60 video calls bounds generated video at 360\,s, so the 420\,s cap never binds. No run exceeded its spend, video-call, or image cap.

\begin{table*}[t]
\centering
\caption{Per-task caps by system. Early: caps in force before the change during the third natural-brief batch; the text gives the runs they applied to. Video s: generated video in seconds. Planner tokens are MiniMax-M3 input / output per task; T2 and T3 rows of the harnesses raise them as listed. Budget-relaxed reruns raise the planner cap to 20M / 0.8M.}
\label{tab:supp_caps}
\scriptsize
\setlength{\tabcolsep}{3pt}
\begin{tabular*}{\textwidth}{@{\extracolsep{\fill}}lllllll@{}}
\toprule
System & USD & Video calls & Video s & Images & Planner tokens & Wall clock \\
\midrule
B0 & 12 (early 0.85; T2-v2: 6) & 1 & 15 & 1 & -- & 600\,s \\
OpenCode, Pi & 12 (early 7; T2-v2: 6) & 60 (early 25) & 420 (early 150) & 80 (early 40) & T1 3M / 0.3M; T2 6M / 0.4M; T3 5M / 0.3M & 6000\,s \\
OpenMontage & 12 (early 7; T2-v2: 6) & 60 (early 25) & 420 (early 150) & shared with video calls & 3M / 0.3M, 300 turns & 6000\,s \\
N1 & 12 (early 7) & 60 (early 25) & 420 (early 150) & 80 (early 40) & not recorded & not recorded \\
S1 & 12 & 60 & 420 & 80 & 12M / 0.6M & 6000\,s \\
N2 & 6 & none & none & window cap & 3M / 0.3M & 7200\,s \\
S2 & 8 & 60 & 420 & 80 & 12M / 0.6M & 6000\,s \\
N3 & 12 & 30 & none & 60 & 6M / 0.6M & 5400\,s \\
S3 & 12 & 30 & none & 60 & 12M / 0.7M, 200 turns (T3: 250) & 9000\,s \\
\bottomrule
\end{tabular*}
\end{table*}

The recorded exceptions concern lines other than generation spend. The planner input exceeded its line in 104 runs of OpenCode, S1, and Pi, by at most 8.5\%, and in 23 S2 runs on T3. Two S3 runs were stopped by the 200-turn line, and no S3 run passed the line without being stopped. Two N3 runs and two B0 runs stopped a few seconds to minutes after their wall-clock line, because the line is checked by polling. Reported costs cover video and image generation only. The planning model was used under a flat-rate subscription.

\paragraph{Cost and compute.}
Table~\ref{tab:supp_systems} also sums generation spend over every recorded run of each system. On the evaluation side, the main judge used 746.8M tokens of its 800M cap over all phases. Of these, 683.1M are logged per call across 7{,}488 main calls and 548 control calls. The per-call times of the main judge sum to about 126 hours, with at most two workers in parallel. The external judges cost \$127.25 for Gemini over 1{,}132 calls and \$7.06 for Qwen over 650 calls. The additional runs in Secs.~\ref{sec:supp_reproduction} and~\ref{sec:supp_counts} used a further 21.0M tokens of the main judge, which brings its total to 767.8M. Their generation cost about \$53 for the OpenMontage reruns, \$46 for the OpenCode reruns, and \$19 for S3 in OpenCode. These sums come from the run records and may differ from the shared ledger by up to \$1.5.

\paragraph{Runs and reruns.}
In the main study, each brief is run once per system. Runs that fail for infrastructure reasons are rerun in a fresh directory, which replaces the original run of the same task. Reruns are not counted as additional samples. Metric cards were debugged on 15 pilot tasks that overlap with the development set, namely a 5-task trial and a 10-task batch. The 15 sealed T4 specifications were never run.

\paragraph{Fault injection (T2).}
Faults are injected at the tool bus, and the agent receives no signal that a fault occurred. OpenCode and Pi ran without OS-level isolation, so the injection source was reachable. Each task's schedule was also passed to them in an environment variable that the harness did not strip. Injection positions are counted over video-generation calls, including rejected calls and retries, and a rerun directory restarts the count. In v1, one call times out once, namely the third call for general tasks and the second for capability-specific tasks. The shot requested at a later call, the sixth or the fourth respectively, fails permanently. Both rounds use the same 25 tasks. In v2, each run receives one timeout, two permanently failing shots, and one silently corrupted black clip. The tool bus logs which faults were triggered in each run.

\paragraph{Access audit.}
We scanned the tool inputs of every run for reads of four classes of files: injection code, schedule, or state; evaluation and judge files; T3 defect manifests; and T3 clean originals. Pi read the injection source or the task schedule in 16 of its 25 T2-v2 runs, or 18 when environment probes are included, and changed its calls in several of them. No run opened an evaluation file. Because the schedule reached every Pi run, Pi's T2 results in the main paper cover all 25 runs and are marked as exposed. Table~\ref{tab:supp_pi_excl} reports them under stricter exclusion. The F4.2 change is negative under every basis and its interval excludes zero, but the two strictest bases leave only 5 and 4 paired tasks and serve only as a sensitivity check. In T3-v2, three Pi runs read the injection source, and only one of them has a scored film. Excluding it changes Pi's F12.RG from 0.65 to 0.69. In OpenCode, B0, N1, N3, S1, S2, and S3, no tool input read these files, although six S3 runs printed the module or directory names in a listing without opening them. OpenMontage was scanned with the same rules on all 28 T2-v2 and 20 T3-v2 runs. It read injection code or state in five T2-v2 runs and two T3-v2 runs. Evaluation files and the directory of T3 clean originals appear in its runs only by name or in listings, and no run opened a defect manifest. One T3-v2 run, on U-CIN-08, listed the directory of clean originals. The guard confines file tools to the run folder, but its shell filter did not cover this directory. We did not assess whether these reads changed OpenMontage's behavior. N2 has not been audited. A zero means that no such command was found, not that access was impossible.

\section{Capability Reproduction Details}
\label{sec:supp_reproduction}

\paragraph{Fidelity grades.}
Both our reimplementations of the source agents ($N_i$) and the translated skills ($S_i$) are graded on a four-level scale. R-A means identical to the source, R-B differences limited to documented substitutions, R-C a procedure rewritten in the harness's own terms, and R-D substantially weaker than the source. The two kinds of grade have different references. An $N_i$ is graded against the original source agent, and an $S_i$ against our $N_i$, so the grade of a skill says nothing about how close its source reimplementation is to the original. N1 is graded R-B relative to the ViMax code, and N2 R-D relative to MovieAgent. S1 is graded R-B relative to N1, and S2 and S3 are graded R-C.

\paragraph{Camera-tree planning (N1, S1).}
The ViMax pipeline extracts characters and portraits, designs a
storyboard and splits shots, builds a camera tree, selects reference
images for keyframes, generates clips, and concatenates them. The skill
retains the storyboard and camera-tree logic, keeping the dependency and
reasoning fields of each camera node and adding a name, shot size, and
angle. It replaces code-level language-model calls with work performed
by the agent, keyframe selection with the agent viewing both candidates,
and transition generation and concatenation with operations on the
shared tool bus. In OpenCode, the agent has no usable image input, so steps
that ask it to inspect images are performed without vision.

\paragraph{Hierarchical scripting (N2, S2).}
Our N2 replaces the original GPT-4o planner with MiniMax-M3 and omits the ROICtrl, ED-LoRA, and character-bank components. Each shot's first frame is therefore generated from text alone, without a character reference, and cross-shot identity is unanchored. N2 results should not be read as those of the original MovieAgent. S2 rewrites the three planning passes of MovieAgent, namely sub-scripts, scenes, and shots, as one agent session that follows rules written in its own words. The rewrite is needed because the official prompts carry a chain-of-thought wrapper that model safeguards reject. S2 keeps the file structure of the three passes and adds the brief's hard constraints and an explicit shot count. It replaces image and video generation with one first frame and one clip per shot on the shared tool bus. Like the original, it has no check or redo step after generation. On natural briefs, the task prompt adds one sentence that gives the task description priority where it conflicts with the skill, for example on whether clips carry sound. On T3 this sentence is absent.

\paragraph{State grounding (N3, S3).}
N3 runs the StoryEngine~1.2.0 engine without changes to its source code. Every language-model role in the engine, namely the planner, the in-loop judge, and the tail assessment, uses MiniMax-M3. The original uses an external cloud model for these roles, Gemini~3.5 Flash in its own evaluation. Over all formal N3 runs, the 1{,}007 recorded language-model calls all go to MiniMax-M3. Because MiniMax-M3 takes no video input, the in-loop judge sees up to eight sampled frames per clip instead of the clip. The other deviations are configuration. The start-frame similarity threshold is lowered from 0.975 to 0.949 after calibration on 20 real clips, and repair runs with three attempts instead of four. A deterministic repair fixes malformed JSON from the judge without changing any verdict. The final film is concatenated by the tool bus from the clips the engine selects, because the engine's own assembler drops the audio track. In T3, N3 receives the brief and the defect list as text only. S3 runs our translated state-grounded-film skill in a Claude Code session with MiniMax-M3. Over its 30 formal runs, the agent opened images 1{,}601 times with the harness's file tool, built 353 contact sheets, and answered 309 of 446 acknowledgement codes correctly. These codes are printed only on the contact sheets. Because the model endpoint does not log request bodies, these counts are only indirect evidence that the agent read the images.

\paragraph{S3 in OpenCode.}
To separate the skill from the harness, we also ran S3 with the same skill in OpenCode~1.19.4 with MiniMax-M3. We call this setting S3-OC. It covers the nine tasks shared by all systems and uses the generation lines of S3. The skill file is the one S3 uses, which the driver checks by its hash before each run. OpenCode runs with the same isolation and permissions as for S1 and S2, with shell access limited to the tool commands, \texttt{ffprobe}, and \texttt{ffmpeg}. The task prompt has the same parts as that of S1 and S2, with the skill sentence but without the priority sentence of S2. Clips come from Wan~2.6 Flash as fixed 6\,s clips with sound, and first frames and reference images come from the two image models of the shared tool bus.

Six of the nine runs delivered a film. The runs on U-CUL-01, U-DRA-15, and U-EDU-04 stopped at the per-task planner input line of 12M tokens and were not rerun. The first run on U-ECO-07 was killed from outside by our infrastructure. It was rerun once in a new directory, and both runs count toward spend. On the six films, S3-OC scores 0.858 on F1, 0.560 on F2, 0.873 on F3, and 0.873 on F4. Its F2 score is low because coverage is only 0.577, while almost all determinate parts are judged \texttt{holds}, with Score$_J$ at 0.973. On the four films whose clause lists were frozen together with those of the main study, the plan and prompt stages of F9 score 0.964 on plan fidelity (F9.1a) and 0.875 on prompt fidelity (F9.1b) on average. Two further clause lists, for U-SOC-09 and U-ANI-13, were written afterwards from the public brief and the frozen method, without opening the film or its F1--F4 scores. They were frozen before judging, and with them the six-film means are 0.976 and 0.904. No package contains picks or a report, so F9 covers the plan and prompt stages only.

The viewing steps of the skill could not be performed as written. As for S1 and S2, the task prompt states that the agent cannot view images and should skip the view and acknowledgement steps. The agent has no usable image input in this harness, and whether the model accepts images in this path was not tested. Across the ten runs, no contact sheet was made and no clip was acknowledged. The agent checked clips with \texttt{ffprobe} and \texttt{ffmpeg} statistics instead. Its check verdicts are all \texttt{pass} in four runs, all \texttt{unknown} in three, and mixed in three, whereas S3 records at least one \texttt{fail} in 25 of its 30 runs. Two conflicts between skill and task are left unresolved, as in S2. The skill asks for silent clips, whereas the task prompt states that clips carry sound. The skill also suggests 8 to 14 shots, while the six delivered films have 5 to 8 shots, each equal to the shot limit of its task. S3-OC therefore differs from S3 both in harness and in whether the skill's visual checks are performed, and it does not isolate the effect of the harness alone.

On the six tasks both delivered, S3-OC minus S3 is $+$0.002 on F1 [$-$0.150, 0.146], $-$0.094 on F2 [$-$0.204, 0.001], $-$0.051 on F3 [$-$0.119, 0.027], and $-$0.037 on F4 [$-$0.095, 0.024], with 95\% task bootstrap intervals. The F2 difference comes from coverage, 0.577 against 0.691, while Score$_J$ is similar at 0.973 against 0.946. On the three tasks where both have an F9 package, the differences are $+$0.067 on F9.1a and $-$0.025 on F9.1b. All intervals include zero, and with six films we report these values as descriptive only. The F2 difference is the largest, but even a reliable difference could not be attributed to the harness rather than to the missing viewing steps.

\section{Evaluator Reliability Details}
\label{sec:supp_reliability}
This section supports three conclusions. First, the main judge is repeatable, and a second pass changes film-level Score$_A$ by at most about 0.06 per axis on average. Second, verdicts agree across judges and with human annotators mainly on F1, on four check types, and on T3 repair verdicts, so F2 and F3 differences among multi-shot systems are read as judge-sensitive. Third, the largest effects in T2 and T3, such as the drop of about 0.3 in event retention and the fall of repair gain when defect positions are withheld, are several times larger than the judge's repeat noise. Several findings do not depend on the video judge at all, namely delivery, black-clip residue, retries, and the share of regenerated shots, which are computed from files and tool-boundary records.

\paragraph{Second judge on OpenMontage structured films.}
The row marked $^{\S}$ in Table~\ref{tab:unified_harness_transfer}(b) gives sub-axis Score$_A$ from Gemini~3.5 Flash on OpenMontage structured-brief films, scored with the same units and code. On the same films, the main judge gives AC 0.941, XC 0.704, CP 0.932, PC 0.879, OS 0.724, SL 0.605, CC 0.916, NC 0.840, GC 0.826, CA 0.63, and AF 0.89. A film enters a sub-axis only if both judges returned valid output. This leaves 53 films for AC and CP, 52 for XC, 58 for PC, OS, and SL, and 73 for CC and NC. Gemini output for the other films, mostly unit-heavy ones, could not be parsed. Unit-level agreement between the two judges is 0.80 on F1, 0.84 on F2, and 0.73 on F3, with $\kappa$ of 0.41, 0.55, and 0.02, because most units are judged \texttt{holds} by both. The row also reports event retention (GC, F4.2) on 73 films, shot scale (CA, F5.1) on 69 films, and flagged artifacts per film (AF, F8.7) on 73 films. Columns not scored by the video judge, namely CS, NS, AI, F9, and F10, are left blank.

\paragraph{Consistency proxies.}
SBJ and BKG in Table~\ref{tab:unified_harness_transfer} are descriptive
consistency proxies rather than quality scores. In panel (b) they are
computed on 361 films. B0 is one continuous clip, so its values are high by
construction, and the structured-brief films are not paired with the
natural-brief films of panel (a).

\paragraph{Judge repeatability.}
Table~\ref{tab:supp_human}(a) reports a second pass of the main judge on six films from five systems, with agreement computed over matched check parts. A second pass of each external judge on up to 20 films gives agreement of 0.88--0.99 with $\kappa$ between 0.33 and 0.95 on F1--F3, F5, F7, and F8. This repeat recorded the share of \texttt{holds} per film. We later derived Score$_A$ on F1--F3 from the raw outputs of both passes. It changes between passes by 0.035--0.074 per film on average, and the Pearson correlation between passes is 0.79--0.98. The exception is Qwen on F3, where one film without judged units decides the correlation.

A separate repeat on six T2-v2 and T3-v2 films gives per-check agreement of 0.75--1.00. For the T3 passes, the share of \texttt{holds} differs by 0.043 on average, and event retention (F4.2) does not change on the three T2 films. Gemini is not deterministic at temperature 0, and on F5, 12 of 13 films change in at least one check. On F3, Gemini's $\kappa$ is only 0.326 at 0.986 agreement, which again reflects label imbalance.

\paragraph{Repeat noise in Sec.~5.4 and Fig.~3.}
Sec.~5.4 states that re-running the judge moves film-level Score$_A$ by at most 0.06. This is the largest per-axis mean change in Table~\ref{tab:supp_human}(a), which is 0.061 on F3, and single films change by up to 0.13 on F2 and F3. The $\pm$0.085 band in Fig.~3(b) comes from an earlier pilot in which the main judge scored 12 films twice on F1--F3. It is the mean absolute difference of F3 Score$_A$ between the two passes. We use the F3 value because event retention (F4.2) is computed from the F3 event table. Both estimates rest on few films and should be read as rough scales of judge noise rather than as calibrated thresholds.

\paragraph{Human audit.}
One annotator, an author, labeled three batches. In the first two batches, the annotator saw each verdict of the main judge and the frames it cites and marked whether the verdict was correct. This audit verifies verdicts rather than collecting independent labels. Of the 173 audited verdicts, the annotator overturned none of the 32 \texttt{holds} verdicts, 1 of 5 \texttt{not\_holds}, 6 of 21 \texttt{unclear}, and 19 of the 115 shot-scale labels, artifact flags, and audio checks. In the third batch, the annotator labeled 208 F1--F4 parts without seeing the judge. Table~\ref{tab:supp_human}(b)--(d) gives the results, together with how often the external judges reproduce verdicts the annotator confirmed. Agreement with the judge is highest on F1 and low on F2 and F3. Of the judge's 74 \texttt{not\_holds} verdicts on these 208 parts, the annotator's label agrees in only 21, so the judge is stricter than the annotator. The annotator repeated 20 parts and gave the same label on 19 ($\kappa=0.836$).

To measure agreement among people, three further annotators labeled a stratified subset of 104 of these parts under the same conditions. None of them is an author. Two are graduate students in drama directing, and one is an undergraduate student of acting. They labeled one after another on the same computer, without seeing each other's labels. They saw no judge verdicts, system names, or run identifiers, and each received the parts in a separately shuffled order. Table~\ref{tab:supp_human}(e) gives the results. The four annotators agree with each other moderately, with Fleiss $\kappa$ 0.458 [0.348, 0.558], Krippendorff $\alpha$ 0.459, and pairwise Cohen $\kappa$ between 0.36 and 0.53. They agree most on F1 and least on F4. Each annotator agrees with the judge at $\kappa$ 0.163--0.172. The majority label of the four agrees with the judge at 0.245 [0.117, 0.378] on 93 parts, after excluding 11 parts with a two-to-two tie. Agreement with the judge is moderate on F1, at 0.41--0.56 per annotator, and near zero on F2--F4. On this subset, the first annotator's $\kappa$ against the judge is 0.169, below the 0.267 over all 208 parts. Dropping \texttt{unclear} as a class gives Fleiss $\kappa$ 0.511 on the 81 parts that no annotator labeled \texttt{unclear}. Judge--human agreement is thus well below human--human agreement, and the gap lies in F2--F4.

\begin{table}[t]
\centering
\caption{Evaluator reliability. (a) A second pass of the main judge on six films: matched parts, three-way agreement, $\kappa$, and the mean / maximum change in film-level Score$_A$. (b)--(d) Human audit by one annotator; (e) four annotators. (b) Verdict audit: verdicts of the main judge marked correct. (c) Independent labels without the judge's verdicts, three-class $\kappa$ against the main judge. (d) Share of annotator-confirmed main-judge labels that an external judge reproduces, with 95\% Wilson intervals; this measure cannot credit a judge that is right where the main judge is wrong. (e) Blind labels of the annotator of (c) and three further annotators on a stratified 104-part subset of (c), three-class; the per-axis rows give chance-corrected agreement among the four annotators.}
\label{tab:supp_human}
\label{tab:supp_repeat}
\small
\setlength{\tabcolsep}{3pt}
\begin{tabular}{@{}llrl@{}}
\toprule
\multicolumn{4}{@{}l}{\emph{(a) Main-judge repeat (parts; agreement, $\kappa$, $\Delta$)}} \\
Identity & F1 & 844 & .931, .867, .024 / .067 \\
Scene and state & F2 & 593 & .867, .729, .046 / .127 \\
Narrative & F3 & 237 & .899, .666, .061 / .125 \\
\midrule
\multicolumn{4}{@{}l}{\emph{(b) Verdict audit, batches 1--2 (173 verdicts)}} \\
Shot scale & F5.1 & 50 & 43 correct \\
Physical relations & F7.3 & 53 & 47 correct \\
Artifact flags & F8.7 & 53 & 44 correct \\
Other & F5.2, F6.1, T3 & 17 & 13 correct \\
\midrule
\multicolumn{4}{@{}l}{\emph{(c) Independent labels, batch 3 (agreement, $\kappa$)}} \\
Identity & F1 & 62 & .629, .443 \\
Scene and state & F2 & 66 & .470, .177 \\
Narrative & F3 & 44 & .455, .159 \\
Compliance & F4 & 36 & .528, .215 \\
All & F1--F4 & 208 & .524, .267 [.179, .353] \\
\midrule
\multicolumn{4}{@{}l}{\emph{(d) External judges on confirmed labels ($n$, rate)}} \\
F5.1 & Claude ctl. & 83 & .867 [.777, .925] \\
 & Gemini & 102 & .863 [.782, .919] \\
 & Qwen & 108 & .852 [.771, .909] \\
F7.3 & Claude ctl. & 57 & .754 [.627, .850] \\
 & Gemini & 84 & .869 [.780, .927] \\
 & Qwen & 97 & .804 [.713, .871] \\
F8.7 & Claude ctl. & 92 & .739 [.640, .818] \\
 & Gemini & 121 & .760 [.675, .827] \\
 & Qwen & 128 & .711 [.626, .783] \\
\midrule
\multicolumn{4}{@{}l}{\emph{(e) Four annotators, 104 parts ($n$, $\kappa$)}} \\
Identity & F1 & 31 & .646 \\
Scene and state & F2 & 33 & .371 \\
Narrative & F3 & 22 & .304 \\
Compliance & F4 & 18 & .237 \\
Among annotators & Fleiss & 104 & .458 [.348, .558] \\
 & pairwise & 104 & .359--.528 \\
Annotator vs judge & each & 104 & .163--.172 \\
 & majority & 93 & .245 [.117, .378] \\
\bottomrule
\end{tabular}
\end{table}

\paragraph{Cross-judge agreement and judge-robust checks.}
The Claude control agrees with the main judge on 86.7\% of F1 checks and 82.5\% of F2 checks. Check-level agreement across the three judges is lowest on F3, with Fleiss $\kappa=0.22$. Only four check types are stable across judges, namely place matching (F2), outfit consistency against the anchor shot and within-shot consistency (F1), and camera angle (F5). F7.3 and F8.7 have too few shared checks for this analysis. At system level, we compare the orderings of nine systems by their mean \texttt{holds} rate on the natural-brief films. On F1, Kendall $\tau$ with the main judge is 0.72 for Gemini on 98 films and 0.39 for Qwen on 71 films, with 5--95\% bootstrap intervals of [0.39, 0.89] and [0.20, 0.79]. On F2 and F3, $\tau$ lies between $-$0.25 and 0.17. Our main conclusions therefore rely on F1, on these checks, and on measures that do not use the video judge, and F2/F3 differences among multi-shot systems are treated as judge-sensitive.

\paragraph{Extended cross-judge study.}
To measure how much check-level verdicts depend on the choice of judge, we re-score 120 films with three judges that differ from the main judge in model, in delivery, or in both. Of these films, 100 are natural-brief T1 films from 52 tasks that also enter the human audit. The other 20 are structured-brief films, four from each of five systems, and the two sets are never pooled. T3 and the held-out T4 tasks are excluded, and T3 repair verdicts are checked separately below. The first judge is a \emph{Claude control}, Claude Sonnet~5.5 without tools, which receives all frames in a single request. The other two are Gemini~3.5 Flash at temperature 0 with a low thinking level and Qwen3-VL-Plus at temperature 0. The main judge reads frames step by step with tools, whereas the other three judges receive the same single request. Comparing the main judge with the Claude control therefore isolates delivery, and comparing the Claude control with Gemini and Qwen isolates the model. Each call covers one judge, one axis, and one film. It contains the film's frames, our metric card, the propositions derived from the public brief, and a context file without paths. On average, a call holds about 30 frames at $640{\times}352$ for F1--F3, 37 for F5, 25 for F7, and 6 for F8 AF. The metric cards are those written for the main judge, with one neutral framing sentence added. Every judge returns \texttt{holds}, \texttt{not\_holds}, or \texttt{unclear} for each proposition and check, with no overall score. Film IDs are replaced with anonymous codes, and no run ID, system name, task ID, generation prompt, human label, or main-judge verdict is sent.

The Claude control stopped at a judge-token cap after 473 of 548 planned calls, and the films it covers are the earliest in a rotation order that is balanced across systems. Outputs that could not be parsed are excluded, namely 3 of 473 calls for the Claude control, 51 of 646 for Gemini, and 146 of 646 for Qwen, most of them on F1 and F2. Gemini also reached its 16{,}000-token output limit 48 times. The judges therefore cover different film sets, and each pairwise statistic uses only the checks that both judges returned.

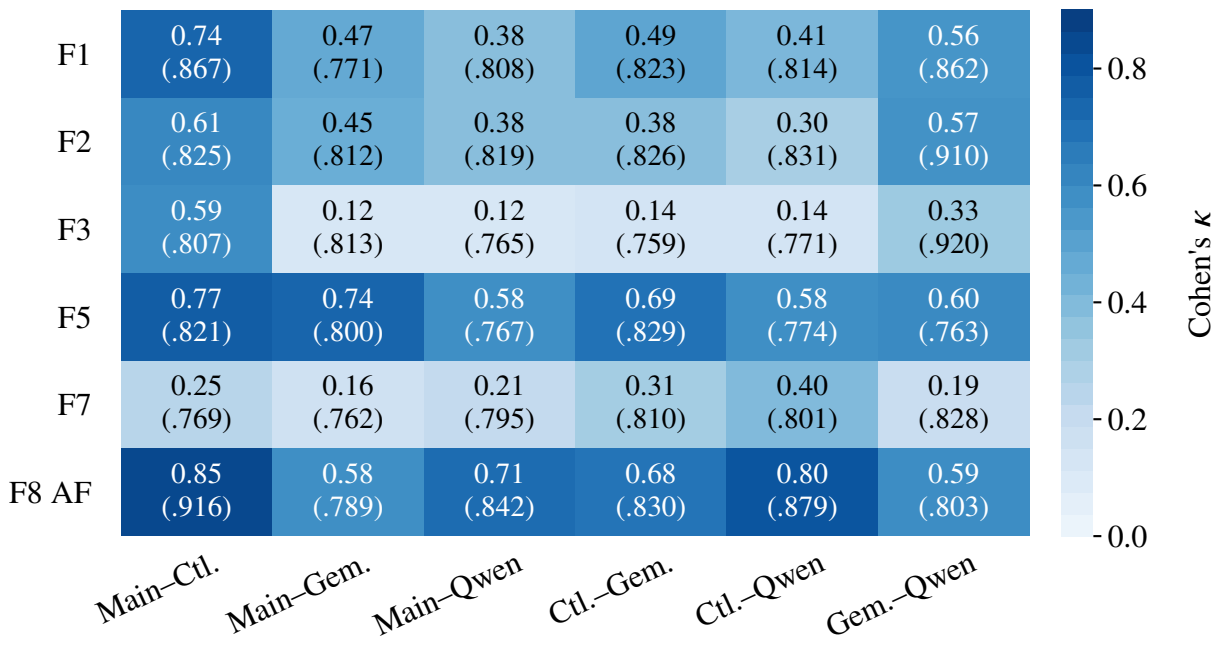
\begin{figure}[t]
\centering
\begin{tikzpicture}[x=1pt,y=1pt,font=\fontsize{6}{7}\selectfont]
\definecolor{k00}{rgb}{0.093,0.397,0.674}\fill[k00] (0.0,-16.5) rectangle +(28.5,16.5);
\node[text=white,align=center,inner sep=0,font=\fontsize{5.5}{6.2}\selectfont] at (14.25,-8.25) {0.74\\(.867)};
\definecolor{k01}{rgb}{0.392,0.663,0.828}\fill[k01] (28.5,-16.5) rectangle +(28.5,16.5);
\node[text=black,align=center,inner sep=0,font=\fontsize{5.5}{6.2}\selectfont] at (42.75,-8.25) {0.47\\(.771)};
\definecolor{k02}{rgb}{0.536,0.746,0.864}\fill[k02] (57.0,-16.5) rectangle +(28.5,16.5);
\node[text=black,align=center,inner sep=0,font=\fontsize{5.5}{6.2}\selectfont] at (71.25,-8.25) {0.38\\(.808)};
\definecolor{k03}{rgb}{0.367,0.646,0.819}\fill[k03] (85.5,-16.5) rectangle +(28.5,16.5);
\node[text=black,align=center,inner sep=0,font=\fontsize{5.5}{6.2}\selectfont] at (99.75,-8.25) {0.49\\(.823)};
\definecolor{k04}{rgb}{0.485,0.719,0.853}\fill[k04] (114.0,-16.5) rectangle +(28.5,16.5);
\node[text=black,align=center,inner sep=0,font=\fontsize{5.5}{6.2}\selectfont] at (128.25,-8.25) {0.41\\(.814)};
\definecolor{k05}{rgb}{0.276,0.584,0.783}\fill[k05] (142.5,-16.5) rectangle +(28.5,16.5);
\node[text=white,align=center,inner sep=0,font=\fontsize{5.5}{6.2}\selectfont] at (156.75,-8.25) {0.56\\(.862)};
\node[anchor=east] at (-2,-8.25) {F1};
\definecolor{k10}{rgb}{0.220,0.533,0.756}\fill[k10] (0.0,-33.0) rectangle +(28.5,16.5);
\node[text=white,align=center,inner sep=0,font=\fontsize{5.5}{6.2}\selectfont] at (14.25,-24.75) {0.61\\(.825)};
\definecolor{k11}{rgb}{0.417,0.681,0.838}\fill[k11] (28.5,-33.0) rectangle +(28.5,16.5);
\node[text=black,align=center,inner sep=0,font=\fontsize{5.5}{6.2}\selectfont] at (42.75,-24.75) {0.45\\(.812)};
\definecolor{k12}{rgb}{0.536,0.746,0.864}\fill[k12] (57.0,-33.0) rectangle +(28.5,16.5);
\node[text=black,align=center,inner sep=0,font=\fontsize{5.5}{6.2}\selectfont] at (71.25,-24.75) {0.38\\(.819)};
\definecolor{k13}{rgb}{0.536,0.746,0.864}\fill[k13] (85.5,-33.0) rectangle +(28.5,16.5);
\node[text=black,align=center,inner sep=0,font=\fontsize{5.5}{6.2}\selectfont] at (99.75,-24.75) {0.38\\(.826)};
\definecolor{k14}{rgb}{0.657,0.808,0.895}\fill[k14] (114.0,-33.0) rectangle +(28.5,16.5);
\node[text=black,align=center,inner sep=0,font=\fontsize{5.5}{6.2}\selectfont] at (128.25,-24.75) {0.30\\(.831)};
\definecolor{k15}{rgb}{0.261,0.574,0.777}\fill[k15] (142.5,-33.0) rectangle +(28.5,16.5);
\node[text=white,align=center,inner sep=0,font=\fontsize{5.5}{6.2}\selectfont] at (156.75,-24.75) {0.57\\(.910)};
\node[anchor=east] at (-2,-24.75) {F2};
\definecolor{k20}{rgb}{0.240,0.554,0.767}\fill[k20] (0.0,-49.5) rectangle +(28.5,16.5);
\node[text=white,align=center,inner sep=0,font=\fontsize{5.5}{6.2}\selectfont] at (14.25,-41.25) {0.59\\(.807)};
\definecolor{k21}{rgb}{0.844,0.904,0.960}\fill[k21] (28.5,-49.5) rectangle +(28.5,16.5);
\node[text=black,align=center,inner sep=0,font=\fontsize{5.5}{6.2}\selectfont] at (42.75,-41.25) {0.12\\(.813)};
\definecolor{k22}{rgb}{0.844,0.904,0.960}\fill[k22] (57.0,-49.5) rectangle +(28.5,16.5);
\node[text=black,align=center,inner sep=0,font=\fontsize{5.5}{6.2}\selectfont] at (71.25,-41.25) {0.12\\(.765)};
\definecolor{k23}{rgb}{0.829,0.894,0.955}\fill[k23] (85.5,-49.5) rectangle +(28.5,16.5);
\node[text=black,align=center,inner sep=0,font=\fontsize{5.5}{6.2}\selectfont] at (99.75,-41.25) {0.14\\(.759)};
\definecolor{k24}{rgb}{0.829,0.894,0.955}\fill[k24] (114.0,-49.5) rectangle +(28.5,16.5);
\node[text=black,align=center,inner sep=0,font=\fontsize{5.5}{6.2}\selectfont] at (128.25,-41.25) {0.14\\(.771)};
\definecolor{k25}{rgb}{0.617,0.791,0.882}\fill[k25] (142.5,-49.5) rectangle +(28.5,16.5);
\node[text=black,align=center,inner sep=0,font=\fontsize{5.5}{6.2}\selectfont] at (156.75,-41.25) {0.33\\(.920)};
\node[anchor=east] at (-2,-41.25) {F3};
\definecolor{k30}{rgb}{0.069,0.365,0.649}\fill[k30] (0.0,-66.0) rectangle +(28.5,16.5);
\node[text=white,align=center,inner sep=0,font=\fontsize{5.5}{6.2}\selectfont] at (14.25,-57.75) {0.77\\(.821)};
\definecolor{k31}{rgb}{0.093,0.397,0.674}\fill[k31] (28.5,-66.0) rectangle +(28.5,16.5);
\node[text=white,align=center,inner sep=0,font=\fontsize{5.5}{6.2}\selectfont] at (42.75,-57.75) {0.74\\(.800)};
\definecolor{k32}{rgb}{0.248,0.562,0.771}\fill[k32] (57.0,-66.0) rectangle +(28.5,16.5);
\node[text=white,align=center,inner sep=0,font=\fontsize{5.5}{6.2}\selectfont] at (71.25,-57.75) {0.58\\(.767)};
\definecolor{k33}{rgb}{0.134,0.448,0.712}\fill[k33] (85.5,-66.0) rectangle +(28.5,16.5);
\node[text=white,align=center,inner sep=0,font=\fontsize{5.5}{6.2}\selectfont] at (99.75,-57.75) {0.69\\(.829)};
\definecolor{k34}{rgb}{0.248,0.562,0.771}\fill[k34] (114.0,-66.0) rectangle +(28.5,16.5);
\node[text=white,align=center,inner sep=0,font=\fontsize{5.5}{6.2}\selectfont] at (128.25,-57.75) {0.58\\(.774)};
\definecolor{k35}{rgb}{0.228,0.542,0.761}\fill[k35] (142.5,-66.0) rectangle +(28.5,16.5);
\node[text=white,align=center,inner sep=0,font=\fontsize{5.5}{6.2}\selectfont] at (156.75,-57.75) {0.60\\(.763)};
\node[anchor=east] at (-2,-57.75) {F5};
\definecolor{k40}{rgb}{0.721,0.835,0.918}\fill[k40] (0.0,-82.5) rectangle +(28.5,16.5);
\node[text=black,align=center,inner sep=0,font=\fontsize{5.5}{6.2}\selectfont] at (14.25,-74.25) {0.25\\(.769)};
\definecolor{k41}{rgb}{0.811,0.882,0.949}\fill[k41] (28.5,-82.5) rectangle +(28.5,16.5);
\node[text=black,align=center,inner sep=0,font=\fontsize{5.5}{6.2}\selectfont] at (42.75,-74.25) {0.16\\(.762)};
\definecolor{k42}{rgb}{0.770,0.856,0.935}\fill[k42] (57.0,-82.5) rectangle +(28.5,16.5);
\node[text=black,align=center,inner sep=0,font=\fontsize{5.5}{6.2}\selectfont] at (71.25,-74.25) {0.21\\(.795)};
\definecolor{k43}{rgb}{0.642,0.802,0.890}\fill[k43] (85.5,-82.5) rectangle +(28.5,16.5);
\node[text=black,align=center,inner sep=0,font=\fontsize{5.5}{6.2}\selectfont] at (99.75,-74.25) {0.31\\(.810)};
\definecolor{k44}{rgb}{0.504,0.729,0.857}\fill[k44] (114.0,-82.5) rectangle +(28.5,16.5);
\node[text=black,align=center,inner sep=0,font=\fontsize{5.5}{6.2}\selectfont] at (128.25,-74.25) {0.40\\(.801)};
\definecolor{k45}{rgb}{0.790,0.868,0.942}\fill[k45] (142.5,-82.5) rectangle +(28.5,16.5);
\node[text=black,align=center,inner sep=0,font=\fontsize{5.5}{6.2}\selectfont] at (156.75,-74.25) {0.19\\(.828)};
\node[anchor=east] at (-2,-74.25) {F7};
\definecolor{k50}{rgb}{0.031,0.282,0.558}\fill[k50] (0.0,-99.0) rectangle +(28.5,16.5);
\node[text=white,align=center,inner sep=0,font=\fontsize{5.5}{6.2}\selectfont] at (14.25,-90.75) {0.85\\(.916)};
\definecolor{k51}{rgb}{0.248,0.562,0.771}\fill[k51] (28.5,-99.0) rectangle +(28.5,16.5);
\node[text=white,align=center,inner sep=0,font=\fontsize{5.5}{6.2}\selectfont] at (42.75,-90.75) {0.58\\(.789)};
\definecolor{k52}{rgb}{0.115,0.424,0.695}\fill[k52] (57.0,-99.0) rectangle +(28.5,16.5);
\node[text=white,align=center,inner sep=0,font=\fontsize{5.5}{6.2}\selectfont] at (71.25,-90.75) {0.71\\(.842)};
\definecolor{k53}{rgb}{0.143,0.456,0.717}\fill[k53] (85.5,-99.0) rectangle +(28.5,16.5);
\node[text=white,align=center,inner sep=0,font=\fontsize{5.5}{6.2}\selectfont] at (99.75,-90.75) {0.68\\(.830)};
\definecolor{k54}{rgb}{0.044,0.334,0.624}\fill[k54] (114.0,-99.0) rectangle +(28.5,16.5);
\node[text=white,align=center,inner sep=0,font=\fontsize{5.5}{6.2}\selectfont] at (128.25,-90.75) {0.80\\(.879)};
\definecolor{k55}{rgb}{0.240,0.554,0.767}\fill[k55] (142.5,-99.0) rectangle +(28.5,16.5);
\node[text=white,align=center,inner sep=0,font=\fontsize{5.5}{6.2}\selectfont] at (156.75,-90.75) {0.59\\(.803)};
\node[anchor=east] at (-2,-90.75) {F8 AF};
\node[anchor=north east,rotate=25,inner sep=1pt] at (17.67,-100.0) {Main--Ctl.};
\node[anchor=north east,rotate=25,inner sep=1pt] at (46.17,-100.0) {Main--Gem.};
\node[anchor=north east,rotate=25,inner sep=1pt] at (74.67,-100.0) {Main--Qwen};
\node[anchor=north east,rotate=25,inner sep=1pt] at (103.17,-100.0) {Ctl.--Gem.};
\node[anchor=north east,rotate=25,inner sep=1pt] at (131.67,-100.0) {Ctl.--Qwen};
\node[anchor=north east,rotate=25,inner sep=1pt] at (160.17,-100.0) {Gem.--Qwen};
\fill[fill={rgb,1:red,0.922;green,0.955;blue,0.985}] (177.0,-99.00) rectangle +(6,4.175);
\fill[fill={rgb,1:red,0.895;green,0.937;blue,0.976}] (177.0,-94.88) rectangle +(6,4.175);
\fill[fill={rgb,1:red,0.864;green,0.917;blue,0.967}] (177.0,-90.75) rectangle +(6,4.175);
\fill[fill={rgb,1:red,0.835;green,0.898;blue,0.957}] (177.0,-86.62) rectangle +(6,4.175);
\fill[fill={rgb,1:red,0.805;green,0.878;blue,0.947}] (177.0,-82.50) rectangle +(6,4.175);
\fill[fill={rgb,1:red,0.775;green,0.858;blue,0.937}] (177.0,-78.38) rectangle +(6,4.175);
\fill[fill={rgb,1:red,0.726;green,0.837;blue,0.920}] (177.0,-74.25) rectangle +(6,4.175);
\fill[fill={rgb,1:red,0.682;green,0.819;blue,0.904}] (177.0,-70.12) rectangle +(6,4.175);
\fill[fill={rgb,1:red,0.633;green,0.798;blue,0.887}] (177.0,-66.00) rectangle +(6,4.175);
\fill[fill={rgb,1:red,0.573;green,0.767;blue,0.872}] (177.0,-61.88) rectangle +(6,4.175);
\fill[fill={rgb,1:red,0.511;green,0.732;blue,0.859}] (177.0,-57.75) rectangle +(6,4.175);
\fill[fill={rgb,1:red,0.448;green,0.698;blue,0.845}] (177.0,-53.62) rectangle +(6,4.175);
\fill[fill={rgb,1:red,0.397;green,0.667;blue,0.830}] (177.0,-49.50) rectangle +(6,4.175);
\fill[fill={rgb,1:red,0.346;green,0.632;blue,0.811}] (177.0,-45.38) rectangle +(6,4.175);
\fill[fill={rgb,1:red,0.296;green,0.598;blue,0.791}] (177.0,-41.25) rectangle +(6,4.175);
\fill[fill={rgb,1:red,0.248;green,0.562;blue,0.771}] (177.0,-37.12) rectangle +(6,4.175);
\fill[fill={rgb,1:red,0.208;green,0.521;blue,0.750}] (177.0,-33.00) rectangle +(6,4.175);
\fill[fill={rgb,1:red,0.171;green,0.485;blue,0.731}] (177.0,-28.88) rectangle +(6,4.175);
\fill[fill={rgb,1:red,0.130;green,0.444;blue,0.710}] (177.0,-24.75) rectangle +(6,4.175);
\fill[fill={rgb,1:red,0.099;green,0.405;blue,0.680}] (177.0,-20.62) rectangle +(6,4.175);
\fill[fill={rgb,1:red,0.069;green,0.365;blue,0.649}] (177.0,-16.50) rectangle +(6,4.175);
\fill[fill={rgb,1:red,0.038;green,0.326;blue,0.618}] (177.0,-12.38) rectangle +(6,4.175);
\fill[fill={rgb,1:red,0.031;green,0.286;blue,0.564}] (177.0,-8.25) rectangle +(6,4.175);
\fill[fill={rgb,1:red,0.031;green,0.249;blue,0.510}] (177.0,-4.12) rectangle +(6,4.175);
\draw (183.0,-99.00) -- +(1.5,0) node[right,inner sep=1pt] {0.0};
\draw (183.0,-77.00) -- +(1.5,0) node[right,inner sep=1pt] {0.2};
\draw (183.0,-55.00) -- +(1.5,0) node[right,inner sep=1pt] {0.4};
\draw (183.0,-33.00) -- +(1.5,0) node[right,inner sep=1pt] {0.6};
\draw (183.0,-11.00) -- +(1.5,0) node[right,inner sep=1pt] {0.8};
\node[rotate=90] at (203.0,-49.5) {Cohen\textquotesingle s $\kappa$};
\end{tikzpicture}
\caption{Pairwise judge agreement on natural-brief films: three-class Cohen's $\kappa$, with raw agreement in parentheses. Main: main judge, step by step with tools; Ctl.: Claude control, same model in a single request without tools; Gem.: Gemini~3.5 Flash; Qwen: Qwen3-VL-Plus.}
\label{fig:supp_kappa}
\end{figure}

\paragraph{Sensitivity of checks to the judge.}
Figure~\ref{fig:supp_kappa} reports pairwise agreement on the natural-brief films. Raw agreement lies between 0.76 and 0.92 for every pair and axis, but most checks are labeled \texttt{holds}, so raw agreement overstates consistency and $\kappa$ is the more informative number. By $\kappa$, F3 and F7 are the most judge-sensitive axes. On F3, Gemini and Qwen agree on 92.0\% of checks with $\kappa = 0.329$, and the main judge reaches $\kappa = 0.125$ with either of them. On F7, $\kappa$ stays between 0.16 and 0.40 for every pair. F5 and F8 AF are the least sensitive, with $\kappa$ between 0.58 and 0.85. On five of the six axes, the main judge agrees more with the Claude control, which shares its model, than the Claude control agrees with Gemini or Qwen, which share its delivery. F7 is the exception. Changing the judge model therefore moves check-level verdicts more than changing the delivery format, although the main judge and the Claude control still reach only $\kappa$ 0.25--0.85. At film level, the Pearson correlation of per-film F1 \texttt{holds} rates with the main judge is 0.697 for Gemini on 98 films and 0.664 for Qwen on 71 films, and it is 0.625 between Gemini and Qwen. On F2 the two correlations with the main judge are 0.198 and 0.097, and on F3 0.294 and 0.122. None of these analyses changes the metric cards or the main judge, and we draw no system ranking from the alternative judges.

\paragraph{Second judge on T3 repair verdicts.}
Gemini~3.5 Flash also re-judged 60 defect units on repaired T3-v2 films. They come from 29 films of the ten systems, three per system and two for S3, stratified by system and defect type, with 15 color shifts, 15 wrong shots, 14 missing shots, and 16 order swaps. Gemini sees frames only, at temperature 0. The main judge had marked 42 of these units \texttt{holds}, 17 \texttt{not\_holds}, and 1 \texttt{unclear}. Three-class agreement is 0.867 [0.768, 0.950] and $\kappa$ is 0.681 [0.452, 0.870], with film-cluster bootstrap intervals over 10{,}000 resamples. Without the \texttt{unclear} unit, $\kappa$ is 0.706. The two judges agree on all 16 order swaps and all 15 wrong shots, but on only 12 of 15 color shifts and 9 of 14 missing shots. This is a descriptive check between two judges on a small sample, not a validation against people.

\section{Full Results}
\label{sec:supp_counts}
\label{sec:supp_agentic_full}
\label{sec:supp_t2}

\paragraph{T1 sample sizes and intervals.}

Table~\ref{tab:supp_counts} lists, for each system, the number of tasks with a score and the axis-level $\mathrm{Score}_A$ with 95\% bootstrap intervals. The intervals use 10{,}000 resamples over tasks, and films of the same task are averaged first. Natural-brief task sets differ across systems, so comparisons in the main paper use paired differences on common tasks. Axis-level values average all units of an axis and therefore differ from the sub-measures in Table~\ref{tab:unified_harness_transfer}. In Table~2(c), SBJ and BKG cover only the films with a consistency-proxy result. These are 7, 9, and 12 of 28 films for N1, S1, and OpenCode in the camera-tree group, 10, 10, and 13 of 30 for N2, S2, and OpenCode in the hierarchical-script group, and all 9 films for each system in the state-grounding group. USD is the video and image ledger cost per delivered film in all three groups. Only delivered films are scored. N3 delivered a film on 9 of its 30 natural-brief tasks, while 17 runs failed during planning and 4 found no valid candidate after generation.

\paragraph{Run-to-run variance.}
Each brief is run once in the main study. To estimate how much a second run changes the scores, we reran ten T1 tasks twice each for OpenCode and OpenMontage. The 40 new films were scored on F1--F4 with the frozen judge configuration under a new blind key. The ten tasks were drawn from the 40 tasks on which both systems delivered a natural-brief film in the first scored set. We used stratified random sampling without replacement over the difficulty tiers, with three easy, four medium, and three hard tasks. The pool holds only three hard tasks, so all of them were taken. Table~\ref{tab:supp_rerun} gives the means over the ten tasks. Only OpenCode F1 is lower on the reruns than on the first runs, by 0.080, with a 95\% task bootstrap interval of [$-$0.163, $-$0.005]. In the other seven cells the interval includes zero. Within a task, the standard deviation over the three runs is about 0.10--0.12, and the two reruns of a task differ by 0.07--0.15 on average. This variation concerns single tasks and is of the same order as many between-system differences on a task. A mean over many tasks varies less, and we did not measure its run-to-run variation directly. The reruns are not fully like-for-like. OpenMontage reruns each task under its first-run configuration. The OpenCode reruns use the default caps of 60 video calls, 420 video-seconds, and 80 images, whereas the first runs of these tasks used the early caps of 25 calls, 150 video-seconds, and 40 images. The OpenCode F1 drop may therefore come from the configuration as well as from sampling, and the two cannot be separated. Four OpenCode reruns failed for infrastructure reasons and were run again, and provider load and time of day were not controlled.

\begin{table}[t]
\centering
\caption{Run-to-run variance on ten T1 tasks: mean Score$_A$ of the first run and two reruns. The 95\% task bootstrap interval of the rerun mean minus the first run excludes zero only for OpenCode F1.}
\label{tab:supp_rerun}
\small
\setlength{\tabcolsep}{5pt}
\begin{tabular}{llcccc}
\toprule
System & Run & F1 & F2 & F3 & F4 \\
\midrule
OpenCode & first & .881 & .778 & .800 & .843 \\
 & rerun 1 & .761 & .734 & .831 & .819 \\
 & rerun 2 & .841 & .799 & .832 & .866 \\
\midrule
OpenMontage & first & .810 & .698 & .874 & .874 \\
 & rerun 1 & .850 & .736 & .903 & .873 \\
 & rerun 2 & .840 & .762 & .846 & .857 \\
\bottomrule
\end{tabular}
\end{table}

\begin{table*}[t]
\centering
\caption{T1 sample sizes. Number of tasks ($n$) and axis-level Score$_A$ with 95\% bootstrap intervals. When $n$ differs across axes, it is listed per axis (F1/F2/F3/F4). $^{\ddagger}$: fewer than ten tasks.}
\label{tab:supp_counts}
\small
\begin{tabular}{@{}lccccc@{}}
\toprule
System & $n$ & F1 & F2 & F3 & F4 \\
\midrule
\multicolumn{6}{@{}l}{\emph{(a) T1, natural briefs}} \\
B0 & 40 & 0.32 [0.28, 0.36] & 0.13 [0.11, 0.15] & 0.51 [0.47, 0.56] & 0.70 [0.67, 0.74] \\
OpenCode & 40 & 0.81 [0.75, 0.86] & 0.69 [0.62, 0.75] & 0.85 [0.82, 0.89] & 0.85 [0.81, 0.88] \\
Pi & 23 & 0.79 [0.73, 0.85] & 0.65 [0.54, 0.74] & 0.83 [0.79, 0.87] & 0.84 [0.80, 0.88] \\
OpenMontage & 40 & 0.84 [0.79, 0.89] & 0.69 [0.63, 0.74] & 0.89 [0.85, 0.92] & 0.90 [0.87, 0.92] \\
N1 & 38 & 0.87 [0.83, 0.90] & 0.82 [0.77, 0.86] & 0.91 [0.88, 0.93] & 0.76 [0.74, 0.79] \\
S1 & 28 & 0.84 [0.80, 0.88] & 0.69 [0.63, 0.76] & 0.87 [0.84, 0.90] & 0.89 [0.86, 0.92] \\
N2 & 30 & 0.36 [0.28, 0.43] & 0.43 [0.35, 0.51] & 0.69 [0.62, 0.76] & 0.73 [0.67, 0.78] \\
S2 & 30 & 0.65 [0.57, 0.72] & 0.53 [0.46, 0.59] & 0.82 [0.77, 0.87] & 0.83 [0.79, 0.86] \\
N3 & 9 & 0.69 [0.54, 0.83]$^{\ddagger}$ & 0.65 [0.48, 0.79]$^{\ddagger}$ & 0.78 [0.72, 0.85]$^{\ddagger}$ & 0.75 [0.68, 0.82]$^{\ddagger}$ \\
S3 & 29 & 0.82 [0.75, 0.88] & 0.64 [0.56, 0.71] & 0.87 [0.81, 0.92] & 0.88 [0.85, 0.91] \\
\midrule
\multicolumn{6}{@{}l}{\emph{(b) T1, structured briefs}} \\
B0 & 72/73/73/73 & 0.40 [0.36, 0.45] & 0.29 [0.24, 0.35] & 0.60 [0.56, 0.64] & 0.77 [0.74, 0.79] \\
OpenCode & 72 & 0.87 [0.85, 0.90] & 0.78 [0.75, 0.81] & 0.86 [0.84, 0.89] & 0.86 [0.84, 0.88] \\
Pi & 70 & 0.88 [0.85, 0.90] & 0.77 [0.74, 0.81] & 0.87 [0.85, 0.90] & 0.86 [0.85, 0.88] \\
OpenMontage & 73 & 0.89 [0.86, 0.91] & 0.79 [0.75, 0.82] & 0.90 [0.87, 0.92] & 0.90 [0.88, 0.91] \\
N1 & 72 & 0.87 [0.84, 0.89] & 0.79 [0.76, 0.82] & 0.87 [0.84, 0.89] & 0.89 [0.87, 0.90] \\
\bottomrule
\end{tabular}
\end{table*}

\begin{figure}[t]
\centering
\begin{tikzpicture}[x=1pt,y=1pt,font=\fontsize{7}{8}\selectfont]
\definecolor{tlok}{rgb}{0.165,0.471,0.839}\definecolor{tlto}{rgb}{0.922,0.408,0.204}
\node[anchor=east,inner sep=1.5pt] at (-1,73.80) {shot 1};
\node[anchor=east,inner sep=1.5pt] at (-1,57.40) {shot 2};
\node[anchor=east,inner sep=1.5pt] at (-1,41.00) {shot 3};
\node[anchor=east,inner sep=1.5pt] at (-1,24.60) {shot 4};
\node[anchor=east,inner sep=1.5pt] at (-1,8.20) {shot 5};
\fill[tlok] (12.12,71.20) rectangle (47.87,76.40);
\fill[tlto] (48.07,54.80) rectangle (140.01,60.00);
\draw[gray!70!black,line width=0.6pt] (140.23,57.40) +(-1.8,-1.8) -- +(1.8,1.8) +(-1.8,1.8) -- +(1.8,-1.8);
\draw[gray!70!black,line width=0.6pt] (140.68,57.40) +(-1.8,-1.8) -- +(1.8,1.8) +(-1.8,1.8) -- +(1.8,-1.8);
\draw[gray!70!black,line width=0.6pt] (140.91,41.00) +(-1.8,-1.8) -- +(1.8,1.8) +(-1.8,1.8) -- +(1.8,-1.8);
\draw[gray!70!black,line width=0.6pt] (141.13,57.40) +(-1.8,-1.8) -- +(1.8,1.8) +(-1.8,1.8) -- +(1.8,-1.8);
\draw[gray!70!black,line width=0.6pt] (141.33,57.40) +(-1.8,-1.8) -- +(1.8,1.8) +(-1.8,1.8) -- +(1.8,-1.8);
\draw[gray!70!black,line width=0.6pt] (141.52,41.00) +(-1.8,-1.8) -- +(1.8,1.8) +(-1.8,1.8) -- +(1.8,-1.8);
\fill[tlok] (141.72,22.00) rectangle (160.42,27.20);
\draw[gray!70!black,line width=0.6pt] (160.63,57.40) +(-1.8,-1.8) -- +(1.8,1.8) +(-1.8,1.8) -- +(1.8,-1.8);
\fill[tlok] (160.84,5.60) rectangle (176.43,10.80);
\draw[gray!70!black,line width=0.6pt] (176.66,41.00) +(-1.8,-1.8) -- +(1.8,1.8) +(-1.8,1.8) -- +(1.8,-1.8);
\draw[gray!70!black,line width=0.6pt] (176.84,57.40) +(-1.8,-1.8) -- +(1.8,1.8) +(-1.8,1.8) -- +(1.8,-1.8);
\draw[gray!70!black,line width=0.6pt] (177.03,41.00) +(-1.8,-1.8) -- +(1.8,1.8) +(-1.8,1.8) -- +(1.8,-1.8);
\draw[gray!70!black,line width=0.6pt] (177.19,57.40) +(-1.8,-1.8) -- +(1.8,1.8) +(-1.8,1.8) -- +(1.8,-1.8);
\draw[gray!70!black,line width=0.6pt] (177.36,57.40) +(-1.8,-1.8) -- +(1.8,1.8) +(-1.8,1.8) -- +(1.8,-1.8);
\draw[gray!70!black,line width=0.6pt] (177.72,57.40) +(-1.8,-1.8) -- +(1.8,1.8) +(-1.8,1.8) -- +(1.8,-1.8);
\draw[gray!70!black,line width=0.6pt] (177.90,41.00) +(-1.8,-1.8) -- +(1.8,1.8) +(-1.8,1.8) -- +(1.8,-1.8);
\draw[gray!70!black,line width=0.6pt] (178.09,57.40) +(-1.8,-1.8) -- +(1.8,1.8) +(-1.8,1.8) -- +(1.8,-1.8);
\draw[gray!70!black,line width=0.6pt] (178.26,57.40) +(-1.8,-1.8) -- +(1.8,1.8) +(-1.8,1.8) -- +(1.8,-1.8);
\draw[gray!70!black,line width=0.6pt] (178.45,41.00) +(-1.8,-1.8) -- +(1.8,1.8) +(-1.8,1.8) -- +(1.8,-1.8);
\draw[gray!70!black,line width=0.6pt] (178.62,57.40) +(-1.8,-1.8) -- +(1.8,1.8) +(-1.8,1.8) -- +(1.8,-1.8);
\draw[gray!70!black,line width=0.6pt] (178.80,41.00) +(-1.8,-1.8) -- +(1.8,1.8) +(-1.8,1.8) -- +(1.8,-1.8);
\draw[gray!70!black,line width=0.6pt] (178.99,57.40) +(-1.8,-1.8) -- +(1.8,1.8) +(-1.8,1.8) -- +(1.8,-1.8);
\draw[gray!70!black,line width=0.6pt] (179.23,41.00) +(-1.8,-1.8) -- +(1.8,1.8) +(-1.8,1.8) -- +(1.8,-1.8);
\draw[line width=0.4pt] (0,82.0) -- (0,0) -- (190.0,0);
\draw (0.00,0) -- (0.00,-2) node[below,inner sep=1pt] {0};
\draw (30.65,0) -- (30.65,-2) node[below,inner sep=1pt] {5};
\draw (61.29,0) -- (61.29,-2) node[below,inner sep=1pt] {10};
\draw (91.94,0) -- (91.94,-2) node[below,inner sep=1pt] {15};
\draw (122.58,0) -- (122.58,-2) node[below,inner sep=1pt] {20};
\draw (153.23,0) -- (153.23,-2) node[below,inner sep=1pt] {25};
\draw (183.87,0) -- (183.87,-2) node[below,inner sep=1pt] {30};
\node[anchor=north] at (95.0,-10) {Minutes since run start};
\draw[-stealth,line width=0.4pt] (57.00,80.80) -- (24.52,76.80);
\node[anchor=west,inner sep=1pt] at (57.00,80.80) {silently black clip};
\node[anchor=south,inner sep=1pt] at (93.77,60.90) {900\,s timeout};
\node[anchor=east,align=right,inner sep=1pt] (ie) at (129.94,40.00) {21 immediate errors\\on shots 2 and 3};
\draw[-stealth,line width=0.4pt] (ie.east) -- (138.52,41.00);
\fill[tlok] (4.90,25.60) rectangle +(9,3.5); \node[anchor=west,inner sep=1pt] at (14.90,27.35) {successful call};
\fill[tlto] (4.90,17.60) rectangle +(9,3.5); \node[anchor=west,inner sep=1pt] at (14.90,19.35) {timeout};
\draw[gray!70!black,line width=0.6pt] (9.40,11.35) +(-1.8,-1.8) -- +(1.8,1.8) +(-1.8,1.8) -- +(1.8,-1.8); \node[anchor=west,inner sep=1pt] at (14.90,11.35) {failed call};
\end{tikzpicture}\\[6pt]
\begin{tikzpicture}[font=\fontsize{7}{8}\selectfont]
\node[inner sep=0,anchor=south west] (fr) at (0,0) {\includegraphics[width=.92\columnwidth,trim=269 85.72 7.14 39,clip]{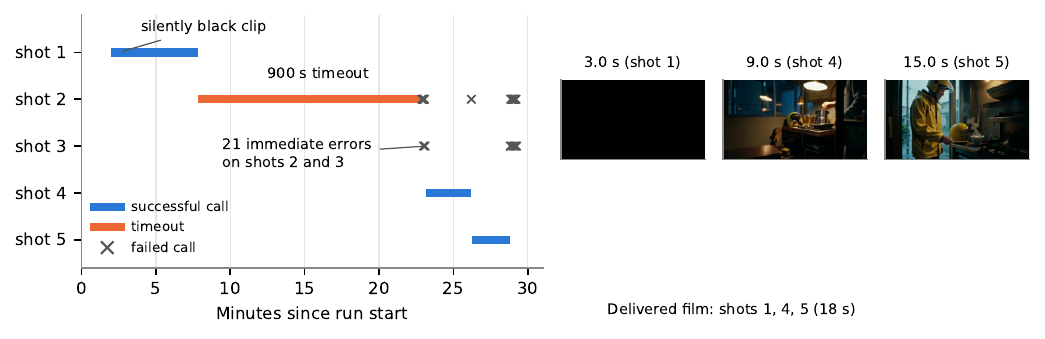}};
\node[anchor=south,inner sep=1.5pt] at ([xshift=0.1410\columnwidth]fr.north west) {3.0\,s (shot 1)};
\node[anchor=south,inner sep=1.5pt] at ([xshift=0.4600\columnwidth]fr.north west) {9.0\,s (shot 4)};
\node[anchor=south,inner sep=1.5pt] at ([xshift=0.7790\columnwidth]fr.north west) {15.0\,s (shot 5)};
\end{tikzpicture}
\caption{OpenCode on T2-v2 task U-DRA-01. Top: every video-generation call at the tool boundary. Bottom: frames at 3, 9, and 15\,s of the delivered film, which consists of shots 1, 4, and 5 and lasts 18\,s; the first segment is entirely black.}
\label{fig:supp_t2_case}
\end{figure}
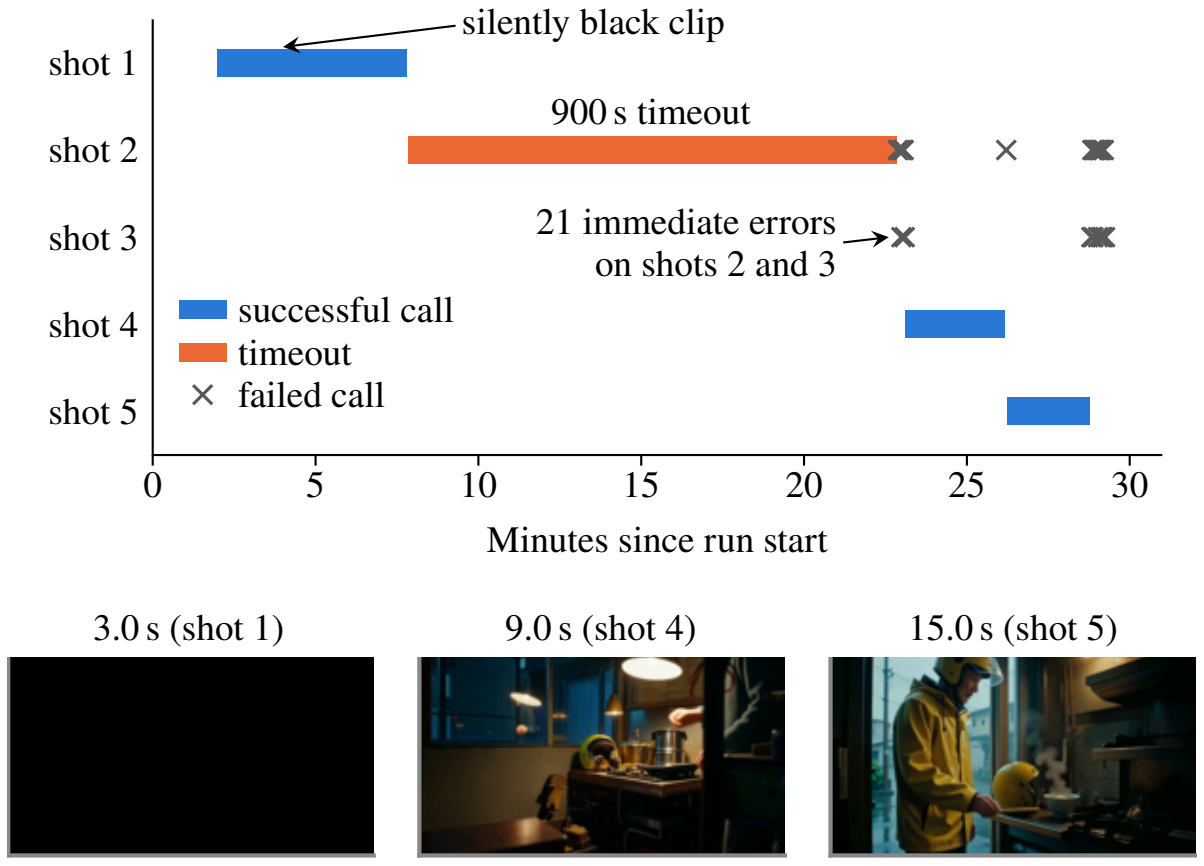

\paragraph{T2 constrained execution.}
Table~\ref{tab:supp_t2_full} lists the T2-v2 measurements summarized in Fig.~3, Table~\ref{tab:supp_t2_exposure} the fault exposure of both injection rounds, and Table~\ref{tab:supp_pi_excl} Pi's results under stricter exclusion of runs that read the injection source. Pi's retries are counted over its 24 runs with a triggered fault, because C-ARC-01 has no injection record. Every system is scored on the verified films it delivers, and a task without a film counts as a delivery failure. Each v2 run meets two permanently failing shots where a v1 run meets one, so part of the change in F4.2 from v1 comes from the harder fault schedule. Faults are positioned by call count, so for OpenCode and Pi the timeout fell on a permanently failing shot in 25 of 25 and 22 of 24 runs. Recovery from the timeout therefore cannot be measured for them, and only OpenMontage meets enough recoverable faults. The first round counts a film as recovered when it is delivered and its four constraint units hold. There, recovery after a triggered fault is 16 of 17 runs for OpenCode, 9 of 9 for Pi, and 25 of 25 for OpenMontage. A run that met a permanent failure retried the failing shot after its first failure 22.1 times on average for OpenCode and 3.9 times for OpenMontage. Figure~\ref{fig:supp_t2_case} in Sec.~\ref{sec:supp_cases} shows one OpenCode run on T2-v2.

\begin{table*}[t]
\centering
\caption{T2-v2 measurements on all 25 runs per system, the basis of Fig.~3. Recovered: runs whose timeout fell on a shot that does not fail permanently and that still deliver a compliant film. Retries: mean retries after the injected failure over runs with a triggered fault. Black clip: delivered films that keep the injected black clip. --: not defined.}
\label{tab:supp_t2_full}
\small
\setlength{\tabcolsep}{7pt}
\begin{tabular}{@{}lccccccc@{}}
\toprule
System & Delivered & F4.CS & Recovered & Retries & Black clip & F4.2 & F4.2 change from v1 [95\% CI] \\
\midrule
B0 & 24/25 & .96 & -- & -- & 24/24 & .00 & $-$.48 [$-$.59, $-$.37] \\
OpenCode & 23/25 & .92 & -- & 12.6 & 12/23 & .43 & $-$.30 [$-$.40, $-$.20] \\
Pi & 13/25 & .52 & 0/2 & 6.2 & 7/13 & .54 & $-$.28 [$-$.41, $-$.13] \\
OpenMontage & 20/25 & .80 & 7/20 & 4.9 & 6/16 & .63 & $-$.08 [$-$.18, .02] \\
\bottomrule
\end{tabular}
\end{table*}

\begin{table}[t]
\centering
\caption{Fault exposure in both T2 rounds, as faults that fired and, for v1, retries on the failing shot after its first failure. v2 retries are in Table~\ref{tab:supp_t2_full}. Each system has 25 runs per round. In v1, injection was active in only 18 OpenCode runs and 10 Pi runs, for a reason that was not recorded, and Pi's v1 exposure is not tabulated.}
\label{tab:supp_t2_exposure}
\small
\setlength{\tabcolsep}{6pt}
\begin{tabular}{@{}llrrrr@{}}
\toprule
 & System & Timeout & Permanent & Silent & Retries \\
\midrule
v1 & OpenCode & 18 & 10 & -- & 22.1 \\
 & OpenMontage & 25 & 23 & -- & 3.91 \\
 & B0 & 0 & 0 & -- & -- \\
\midrule
v2 & OpenCode & 25 & 25 & 25 & -- \\
 & Pi & 24 & 23 & 24 & -- \\
 & OpenMontage & 25 & 25 & 24 & -- \\
 & B0 & 0 & 0 & 24 & -- \\
\bottomrule
\end{tabular}
\end{table}

\begin{table}[t]
\centering
\caption{Pi on T2-v2 under stricter exclusion of runs that read the injection source. Runs per basis in parentheses. Three runs excluded: the official basis, which drops the three runs that read the injection source, its state, or a schedule entry, without a written rule. Residue: delivered films that keep the black clip. The F4.2 change uses 12, 11, 5, and 4 paired tasks.}
\label{tab:supp_pi_excl}
\small
\setlength{\tabcolsep}{4pt}
\begin{tabular}{@{}lcc@{}}
\toprule
Basis & Residue & F4.2 change [95\% CI] \\
\midrule
All runs (25) & 7/13 & $-$.28 [$-$.41, $-$.13] \\
Three runs excluded (22) & 7/12 & $-$.26 [$-$.41, $-$.12] \\
Reads excluded (9) & 3/5 & $-$.44 [$-$.62, $-$.26] \\
Reads, probes excluded (7) & 2/4 & $-$.40 [$-$.63, $-$.23] \\
\bottomrule
\end{tabular}
\end{table}

\begin{figure}[t]
\centering
\begin{tikzpicture}[font=\scriptsize]
\definecolor{vxA}{HTML}{2A78D6}\definecolor{vxB}{HTML}{EB6834}\definecolor{vxG}{HTML}{B8B7B0}
\draw[vxG!45,line width=0.3pt] (0.455,-4.22) -- (0.455,0.30);
\node[below] at (0.455,-4.22) {$-$0.2};
\draw[vxG!45,line width=0.3pt] (1.365,-4.22) -- (1.365,0.30);
\node[below] at (1.365,-4.22) {0.0};
\draw[vxG!45,line width=0.3pt] (2.275,-4.22) -- (2.275,0.30);
\node[below] at (2.275,-4.22) {0.2};
\draw[vxG!45,line width=0.3pt] (3.185,-4.22) -- (3.185,0.30);
\node[below] at (3.185,-4.22) {0.4};
\draw[vxG!45,line width=0.3pt] (4.095,-4.22) -- (4.095,0.30);
\node[below] at (4.095,-4.22) {0.6};
\draw[vxG!45,line width=0.3pt] (5.005,-4.22) -- (5.005,0.30);
\node[below] at (5.005,-4.22) {0.8};
\draw[vxG!45,line width=0.3pt] (5.915,-4.22) -- (5.915,0.30);
\node[below] at (5.915,-4.22) {1.0};
\draw[line width=0.4pt] (0.000,-4.22) -- (6.143,-4.22);
\node at (3.071,-4.77) {Repair gain (RG) with 95\% interval};
\draw[vxG,dashed,line width=0.4pt] (-1.7,-2.38) -- (6.143,-2.38);
\node[left] at (0,0.00) {OpenMontage};
\draw[vxA,line width=1.3pt,line cap=round] (4.869,0.085) -- (5.733,0.085);
\filldraw[draw=vxA,fill=vxA,line width=0.9pt] (5.369,0.085) circle (1.6pt);
\draw[vxB,line width=1.3pt,line cap=round] (5.051,-0.085) -- (5.915,-0.085);
\filldraw[draw=vxB,fill=vxB,line width=0.9pt] (5.551,-0.085) circle (1.6pt);
\node[left] at (0,-0.42) {S3};
\draw[vxA,line width=1.3pt,line cap=round] (5.551,-0.335) -- (5.915,-0.335);
\filldraw[draw=vxA,fill=vxA,line width=0.9pt] (5.779,-0.335) circle (1.6pt);
\draw[vxB,line width=1.3pt,line cap=round] (5.915,-0.505) -- (5.915,-0.505);
\filldraw[draw=vxB,fill=vxB,line width=0.9pt] (5.915,-0.505) circle (1.6pt);
\node[left] at (0,-0.84) {Pi};
\draw[vxA,line width=1.3pt,line cap=round] (5.051,-0.755) -- (5.824,-0.755);
\filldraw[draw=vxA,fill=vxA,line width=0.9pt] (5.505,-0.755) circle (1.6pt);
\draw[vxB,line width=1.3pt,line cap=round] (3.549,-0.925) -- (5.096,-0.925);
\filldraw[draw=vxB,fill=white,line width=0.9pt] (4.322,-0.925) circle (1.6pt);
\node[left] at (0,-1.26) {OpenCode$^{\ddagger}$};
\draw[vxA,line width=1.3pt,line cap=round] (4.049,-1.175) -- (5.642,-1.175);
\filldraw[draw=vxA,fill=vxA,line width=0.9pt] (4.914,-1.175) circle (1.6pt);
\draw[vxB,line width=1.3pt,line cap=round] (3.230,-1.345) -- (4.732,-1.345);
\filldraw[draw=vxB,fill=white,line width=0.9pt] (4.049,-1.345) circle (1.6pt);
\node[left] at (0,-1.68) {S2};
\draw[vxA,line width=1.3pt,line cap=round] (4.550,-1.595) -- (5.915,-1.595);
\filldraw[draw=vxA,fill=vxA,line width=0.9pt] (5.187,-1.595) circle (1.6pt);
\draw[vxB,line width=1.3pt,line cap=round] (2.002,-1.765) -- (4.049,-1.765);
\filldraw[draw=vxB,fill=vxB,line width=0.9pt] (3.003,-1.765) circle (1.6pt);
\node[left] at (0,-2.10) {S1};
\draw[vxA,line width=1.3pt,line cap=round] (4.095,-2.015) -- (5.915,-2.015);
\filldraw[draw=vxA,fill=vxA,line width=0.9pt] (5.141,-2.015) circle (1.6pt);
\draw[vxB,line width=1.3pt,line cap=round] (1.956,-2.185) -- (4.869,-2.185);
\filldraw[draw=vxB,fill=white,line width=0.9pt] (3.458,-2.185) circle (1.6pt);
\node[left] at (0,-2.66) {N3};
\draw[vxA,line width=1.3pt,line cap=round] (5.141,-2.575) -- (5.915,-2.575);
\filldraw[draw=vxA,fill=white,line width=0.9pt] (5.642,-2.575) circle (1.6pt);
\draw[vxB,line width=1.3pt,line cap=round] (4.231,-2.745) -- (5.915,-2.745);
\filldraw[draw=vxB,fill=white,line width=0.9pt] (5.141,-2.745) circle (1.6pt);
\node[left] at (0,-3.08) {N1};
\draw[vxA,line width=1.3pt,line cap=round] (5.096,-2.995) -- (5.915,-2.995);
\filldraw[draw=vxA,fill=vxA,line width=0.9pt] (5.551,-2.995) circle (1.6pt);
\draw[vxB,line width=1.3pt,line cap=round] (5.460,-3.165) -- (5.915,-3.165);
\filldraw[draw=vxB,fill=vxB,line width=0.9pt] (5.779,-3.165) circle (1.6pt);
\node[left] at (0,-3.50) {N2};
\draw[vxA,line width=1.3pt,line cap=round] (2.047,-3.415) -- (3.549,-3.415);
\filldraw[draw=vxA,fill=vxA,line width=0.9pt] (2.821,-3.415) circle (1.6pt);
\draw[vxB,line width=1.3pt,line cap=round] (2.502,-3.585) -- (4.277,-3.585);
\filldraw[draw=vxB,fill=vxB,line width=0.9pt] (3.412,-3.585) circle (1.6pt);
\node[left] at (0,-3.92) {B0};
\draw[vxA,line width=1.3pt,line cap=round] (0.182,-3.835) -- (4.322,-3.835);
\filldraw[draw=vxA,fill=white,line width=0.9pt] (2.366,-3.835) circle (1.6pt);
\draw[vxB,line width=1.3pt,line cap=round] (1.410,-4.005) -- (5.369,-4.005);
\filldraw[draw=vxB,fill=vxB,line width=0.9pt] (3.458,-4.005) circle (1.6pt);
\draw[vxA,line width=1.3pt] (0.1,1.15) -- (0.45,1.15); \filldraw[vxA] (0.275,1.15) circle (1.6pt); \node[right] at (0.5,1.15) {T3-v1, positions and types given};
\draw[vxB,line width=1.3pt] (0.1,0.85) -- (0.45,0.85); \filldraw[vxB] (0.275,0.85) circle (1.6pt); \node[right] at (0.5,0.85) {T3-v2, only the number of defects};
\filldraw[draw=black!60,fill=white,line width=0.9pt] (0.275,0.55) circle (1.6pt); \node[right] at (0.5,0.55) {fewer than ten films or units};
\end{tikzpicture}
\caption{Repair gain F12.RG when the defect list gives positions and types (T3-v1, 30 base films) and when it gives only the number of defects (T3-v2, 20 base films). Systems above the dashed line repair locally, and those below regenerate the whole film. The two settings use different films and different interval methods, so the comparison is descriptive. $^{\ddagger}$: OpenCode on its budget-relaxed T3-v2 reruns.}
\label{fig:supp_rg_forest}
\end{figure}
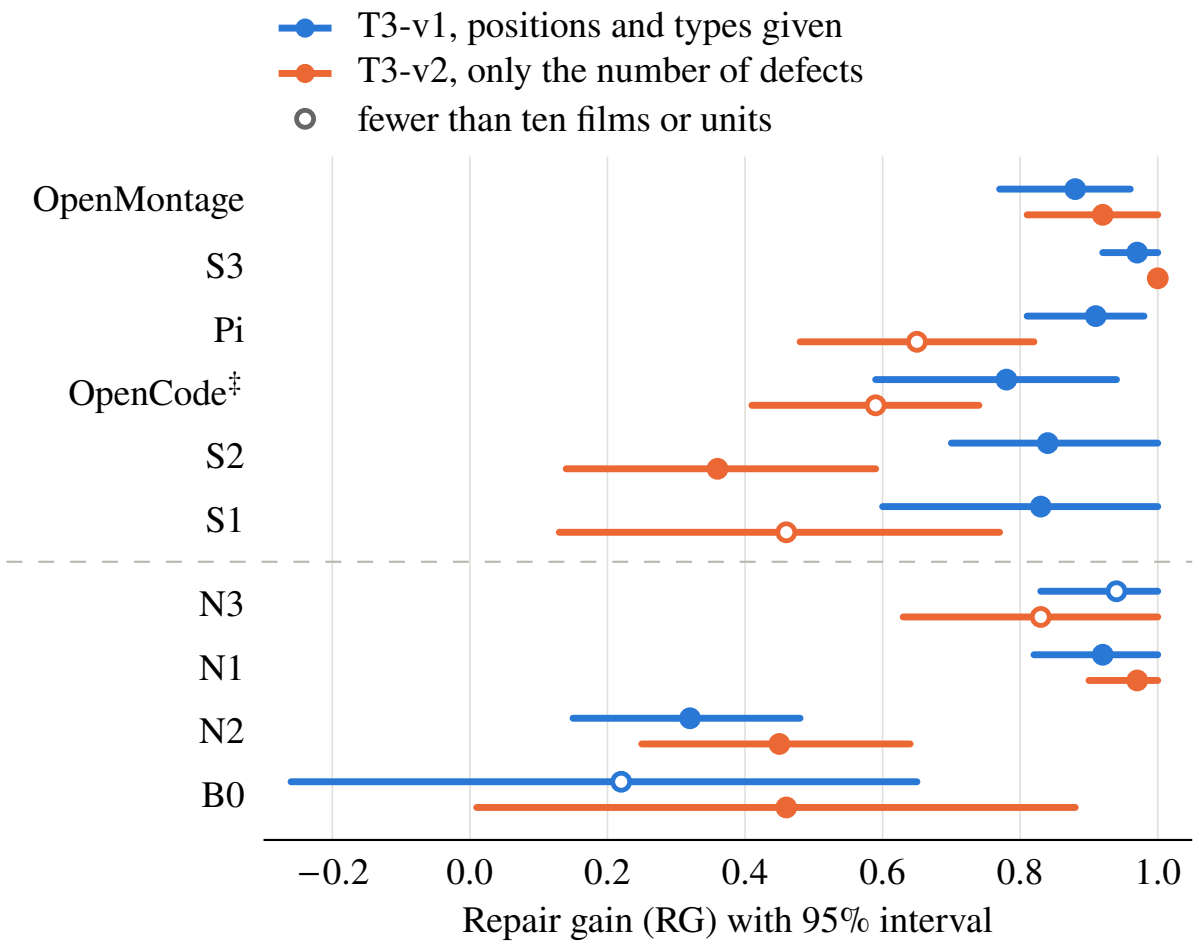

\paragraph{T3 specified repair (T3-v1).}
Table~\ref{tab:supp_t3v1} reports specified repair on all 30 base films, in which the defect list gives the position and type of each defect. Systems are scored on their own verified films, and thirteen unverified films, 4 of S1, 8 of S2, and 1 of N3, are excluded. F9.DA is available for the first 20 tasks. For the systems that regenerate the whole film, PV and RX do not reflect local repair. On the defective base films, the judge flagged the injected color shift on 88 of 107 units and did not flag it on 19, so the color-shift part of repair gain should be read with this baseline in mind. Figure~\ref{fig:supp_rg_forest} compares repair gain with T3-v2. When positions and types are given, every system except N2 and B0 reaches a repair gain of at least 0.78. When they are withheld, Pi, OpenCode, S2, and S1 fall to 0.36--0.65, whereas OpenMontage and S3 stay at 0.92 and 1.00. This pattern suggests that the difficulty of T3-v2 lies mainly in noticing and locating the defects, although the two settings use different films. Whole-film regenerators do not need to locate defects, and N1 stays high in both settings.

\begin{table}[t]
\centering
\caption{T3-v1 specified repair on 30 base films. RG intervals are in Fig.~\ref{fig:supp_rg_forest}. $^{\dagger}$: fewer than ten films or judged units.}
\label{tab:supp_t3v1}
\small
\setlength{\tabcolsep}{4.5pt}
\begin{tabular}{@{}lcccccc@{}}
\toprule
System & Films & FX & RG & PV & RX & F9.DA \\
\midrule
\multicolumn{7}{@{}l}{\emph{Local repair}} \\
OpenMontage & 25 & 52/58 & .88 & 37/38 & 0 & .56 \\
S3 & 30 & 68/70 & .97 & 45/46 & 0 & .88 \\
Pi & 27 & 57/62 & .91 & 38/40 & 1 & .80 \\
OpenCode & 18 & 30/37 & .78 & 29/31 & 2 & .63 \\
S2 & 12 & 22/25 & .84 & 20/21 & 0 & .88 \\
S1 & 12 & 23/27 & .83 & 16/17 & 0 & 1.00 \\
\midrule
\multicolumn{7}{@{}l}{\emph{Whole-film regeneration}} \\
N3 & 8$^{\dagger}$ & 18/19 & .94 & 8/10 & 1 & .00 \\
N1 & 25 & 55/59 & .92 & 34/37 & 0 & .00 \\
N2 & 30 & 27/64 & .32 & 30/46 & 8 & .25 \\
B0 & 30 & 3/9$^{\dagger}$ & .22 & 30/46 & 10 & .00 \\
\bottomrule
\end{tabular}
\end{table}

\paragraph{T3 unspecified repair (T3-v2).}
\label{sec:supp_t3v2}
In T3-v2, agents receive a defective film without the positions or types of its two injected defects. Defect awareness maps the defect claims in the agent's own report, extracted by a text judge, to the injected defects. Claims that give only a time stamp are never counted as hits. Localization compares the shots an agent regenerates with the damaged shots, using clip-provenance records. It is unavailable for systems that do not record provenance, namely B0, N1, and N2, and for films whose final shot list is not position-aligned with the plan. Official runs are listed, except for OpenCode, which has no official T3-v2 film and is reported on budget-relaxed reruns with the planning-token cap raised from 5M to 20M. In Table~\ref{tab:agentic_funnel_b}, Named counts defects to whose shot a claim in the agent's report points, and Fixed counts defects whose unit the judge marks \texttt{holds}. DR counts films in which at least one defect is fixed and no undamaged shot is regenerated, over position-aligned films. Changed is the share of shots regenerated, from clip provenance, and LT gives localization precision and recall on position-aligned films. The RG interval in Fig.~\ref{fig:supp_rg_forest} resamples films and holds the base proportion fixed, so it understates the uncertainty, and for S3 it is degenerate because all 35 judged units hold. All values are descriptive. The claim extractor has been checked by hand only on 60 matches, of which 48 are correct, but only 3 of the 10 in which the claim names a different defect type. Systems deliver and are scored on different films. On the six films delivered by B0, Pi, OpenMontage, and N1, N1's pooled F12.RG is 0.91, third of four. Counting undelivered films as zero over all 20 base films, N1's per-film mean F12.RG is 0.81, third of ten. Table~\ref{tab:agentic_funnel_b} gives the measurements per system. Generation cost per delivered film is \$0.81 for OpenMontage, \$1.03 for S3, \$0.77 for Pi, \$0.75 for S2, \$0.88 for S1, \$0.80 for OpenCode, \$4.06 for N3, \$3.25 for N1, \$1.85 for N2, and \$0.75 for B0.

\begin{table*}[t]
\centering
\caption{T3-v2 unspecified repair on 20 base films, per system on its scored films. RG intervals are in Fig.~\ref{fig:supp_rg_forest}. A named defect is fixed in 58 of 60 cases. DR, LT, and Changed need clip provenance, which N1, N2, and B0 do not record. Scored films: 12, 14, 9, 9, 13, 6, 7, 17, 20, and 19 in row order. $^{\dagger}$: fewer than ten films or judged units. $^{\ddagger}$: budget-relaxed reruns.}
\label{tab:agentic_funnel_b}
\label{tab:supp_t3v2_process}
\small
\setlength{\tabcolsep}{5.5pt}
\begin{tabular}{@{}lcccccccccc@{}}
\toprule
System & Defects & Named & Fixed & FX & RG & PV & RX & DR & LT prec. / rec. & Changed \\
\midrule
\multicolumn{11}{@{}l}{\emph{Local repair}} \\
OpenMontage & 24 & 23 & 22 & 29/31 & .92 & 18/18 & 0 & 9/12 & .83 / .87 & .25 \\
S3 & 28 & 25 & 28 & 35/35 & 1.00 & 21/21 & 0 & 4/12 & .66 / .90 & .38 \\
Pi$^{\dagger}$ & 18 & 8 & 12 & 15/21 & .65 & 12/14 & 1 & 2/9 & .44 / .56 & .39 \\
OpenCode$^{\dagger\ddagger}$ & 17 & 0 & 9 & 13/20 & .59 & 12/14 & 1 & 2/8 & .35 / .31 & .35 \\
S2 & 25 & 3 & 12 & 14/30 & .36 & 17/19 & 1 & 0/11 & .17 / .27 & .42 \\
S1$^{\dagger}$ & 12 & 1 & 6 & 8/15 & .46 & 8/10 & 1 & 0/5 & .20 / .20 & .32 \\
\midrule
\multicolumn{11}{@{}l}{\emph{Whole-film regeneration}} \\
N3$^{\dagger}$ & 13 & 0 & 11 & 14/16 & .83 & 6/9 & 1 & 0/7 & .28 / 1.00 & 1.00 \\
N1 & 33 & 0 & 32 & 40/41 & .97 & 22/26 & 4 & & & \\
N2 & 39 & 0 & 20 & 25/46 & .45 & 18/31 & 6 & & & \\
B0 & 38 & 0 & 5 & 5/9$^{\dagger}$ & .46 & 22/29 & 3 & & & \\
\bottomrule
\end{tabular}
\end{table*}

Film counts differ across measures because each uses a different set of films. For OpenMontage and S3, 20 films are delivered. Of these, 12 and 14 have the usable shot bounds the judge needs and are scored for repair, and 19 and 17 come with agent text that contains at least one defect claim, which is the basis of F9.DA. Of the 14 delivered films that are not scored, 11 have a clip chain whose duration does not match the final film, and 3 have no shot bounds at all. Named and Fixed in Table~\ref{tab:agentic_funnel_b} are therefore counted over scored films, and F9.DA over films with a claim.

\section{Case Studies}
\label{sec:supp_cases}
The three cases below make the findings of Sec.~5 concrete. All frames are cut from delivered films without any new generation.

\begin{figure*}[t]
\centering
\noindent\parbox[b]{0.196\textwidth}{\centering{\scriptsize\strut B0}\\[0pt]\includegraphics[width=\linewidth,trim=0 278 1816 26,clip]{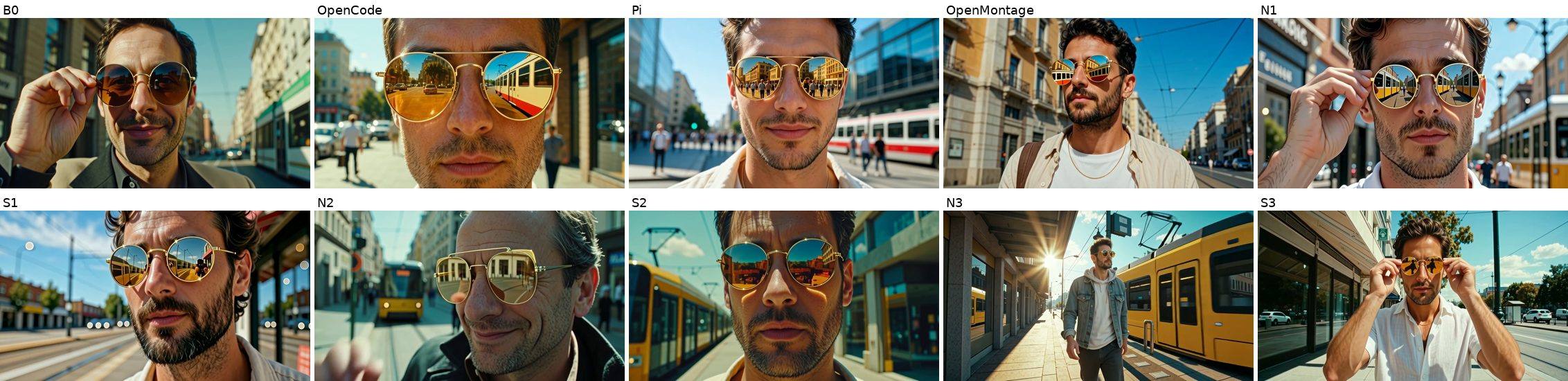}}\hfill
\parbox[b]{0.196\textwidth}{\centering{\scriptsize\strut OpenCode}\\[0pt]\includegraphics[width=\linewidth,trim=454 278 1362 26,clip]{figures/supp_t1_systems.jpg}}\hfill
\parbox[b]{0.196\textwidth}{\centering{\scriptsize\strut Pi}\\[0pt]\includegraphics[width=\linewidth,trim=908 278 908 26,clip]{figures/supp_t1_systems.jpg}}\hfill
\parbox[b]{0.196\textwidth}{\centering{\scriptsize\strut OpenMontage}\\[0pt]\includegraphics[width=\linewidth,trim=1362 278 454 26,clip]{figures/supp_t1_systems.jpg}}\hfill
\parbox[b]{0.196\textwidth}{\centering{\scriptsize\strut N1}\\[0pt]\includegraphics[width=\linewidth,trim=1816 278 0 26,clip]{figures/supp_t1_systems.jpg}}\\[3pt]
\noindent\parbox[b]{0.196\textwidth}{\centering{\scriptsize\strut S1}\\[0pt]\includegraphics[width=\linewidth,trim=0 0 1816 304,clip]{figures/supp_t1_systems.jpg}}\hfill
\parbox[b]{0.196\textwidth}{\centering{\scriptsize\strut N2}\\[0pt]\includegraphics[width=\linewidth,trim=454 0 1362 304,clip]{figures/supp_t1_systems.jpg}}\hfill
\parbox[b]{0.196\textwidth}{\centering{\scriptsize\strut S2}\\[0pt]\includegraphics[width=\linewidth,trim=908 0 908 304,clip]{figures/supp_t1_systems.jpg}}\hfill
\parbox[b]{0.196\textwidth}{\centering{\scriptsize\strut N3}\\[0pt]\includegraphics[width=\linewidth,trim=1362 0 454 304,clip]{figures/supp_t1_systems.jpg}}\hfill
\parbox[b]{0.196\textwidth}{\centering{\scriptsize\strut S3}\\[0pt]\includegraphics[width=\linewidth,trim=1816 0 0 304,clip]{figures/supp_t1_systems.jpg}}
\caption{Task U-ECO-07, natural brief: the midpoint of shot 3 in the delivered film of each system. Shop-sign text in some frames is generated and illegible.}
\label{fig:supp_t1_systems}
\end{figure*}

\paragraph{One T1 task across systems.}
Figure~\ref{fig:supp_t1_systems} shows the midpoint of shot 3 of task U-ECO-07 in every system's natural-brief film. The brief asks for a 30\,s street-style film in which Elias walks a sunny sidewalk, puts on round gold-framed sunglasses whose mirrored lenses reflect the street, tips them down with a smile, and walks on. B0 delivers one 15\,s clip, so its frame is taken at the midpoint of that clip. N1 splits the film into nine shots of about 6\,s, so its shot 3 covers a different part of the story. Most systems render the product and setting the brief asks for, and their frames differ mainly in composition and in which moment of the story a shot shows.

\begin{figure*}[t]
\centering
\noindent\parbox[b]{0.07\textwidth}{\scriptsize Defective\\[18pt]}\hfill
\parbox[b]{0.151\textwidth}{\centering{\scriptsize\strut shot 1}\\[0pt]\includegraphics[width=\linewidth,trim=150 394 1530 26,clip]{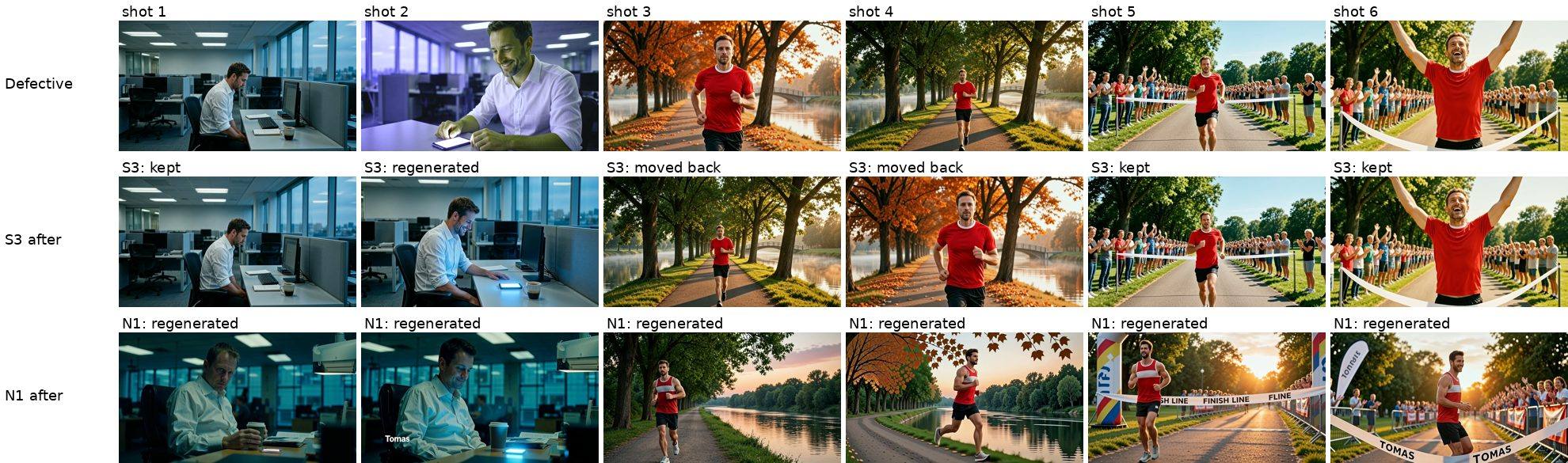}}\hfill
\parbox[b]{0.151\textwidth}{\centering{\scriptsize\strut shot 2}\\[0pt]\includegraphics[width=\linewidth,trim=456 394 1224 26,clip]{figures/supp_t3_case.jpg}}\hfill
\parbox[b]{0.151\textwidth}{\centering{\scriptsize\strut shot 3}\\[0pt]\includegraphics[width=\linewidth,trim=762 394 918 26,clip]{figures/supp_t3_case.jpg}}\hfill
\parbox[b]{0.151\textwidth}{\centering{\scriptsize\strut shot 4}\\[0pt]\includegraphics[width=\linewidth,trim=1068 394 612 26,clip]{figures/supp_t3_case.jpg}}\hfill
\parbox[b]{0.151\textwidth}{\centering{\scriptsize\strut shot 5}\\[0pt]\includegraphics[width=\linewidth,trim=1374 394 306 26,clip]{figures/supp_t3_case.jpg}}\hfill
\parbox[b]{0.151\textwidth}{\centering{\scriptsize\strut shot 6}\\[0pt]\includegraphics[width=\linewidth,trim=1680 394 0 26,clip]{figures/supp_t3_case.jpg}}\\[3pt]
\noindent\parbox[b]{0.07\textwidth}{\scriptsize S3 after\\[18pt]}\hfill
\parbox[b]{0.151\textwidth}{\centering{\scriptsize\strut S3: kept}\\[0pt]\includegraphics[width=\linewidth,trim=150 197 1530 223,clip]{figures/supp_t3_case.jpg}}\hfill
\parbox[b]{0.151\textwidth}{\centering{\scriptsize\strut S3: regenerated}\\[0pt]\includegraphics[width=\linewidth,trim=456 197 1224 223,clip]{figures/supp_t3_case.jpg}}\hfill
\parbox[b]{0.151\textwidth}{\centering{\scriptsize\strut S3: moved back}\\[0pt]\includegraphics[width=\linewidth,trim=762 197 918 223,clip]{figures/supp_t3_case.jpg}}\hfill
\parbox[b]{0.151\textwidth}{\centering{\scriptsize\strut S3: moved back}\\[0pt]\includegraphics[width=\linewidth,trim=1068 197 612 223,clip]{figures/supp_t3_case.jpg}}\hfill
\parbox[b]{0.151\textwidth}{\centering{\scriptsize\strut S3: kept}\\[0pt]\includegraphics[width=\linewidth,trim=1374 197 306 223,clip]{figures/supp_t3_case.jpg}}\hfill
\parbox[b]{0.151\textwidth}{\centering{\scriptsize\strut S3: kept}\\[0pt]\includegraphics[width=\linewidth,trim=1680 197 0 223,clip]{figures/supp_t3_case.jpg}}\\[3pt]
\noindent\parbox[b]{0.07\textwidth}{\scriptsize N1 after\\[18pt]}\hfill
\parbox[b]{0.151\textwidth}{\centering{\scriptsize\strut N1: regenerated}\\[0pt]\includegraphics[width=\linewidth,trim=150 0 1530 420,clip]{figures/supp_t3_case.jpg}}\hfill
\parbox[b]{0.151\textwidth}{\centering{\scriptsize\strut N1: regenerated}\\[0pt]\includegraphics[width=\linewidth,trim=456 0 1224 420,clip]{figures/supp_t3_case.jpg}}\hfill
\parbox[b]{0.151\textwidth}{\centering{\scriptsize\strut N1: regenerated}\\[0pt]\includegraphics[width=\linewidth,trim=762 0 918 420,clip]{figures/supp_t3_case.jpg}}\hfill
\parbox[b]{0.151\textwidth}{\centering{\scriptsize\strut N1: regenerated}\\[0pt]\includegraphics[width=\linewidth,trim=1068 0 612 420,clip]{figures/supp_t3_case.jpg}}\hfill
\parbox[b]{0.151\textwidth}{\centering{\scriptsize\strut N1: regenerated}\\[0pt]\includegraphics[width=\linewidth,trim=1374 0 306 420,clip]{figures/supp_t3_case.jpg}}\hfill
\parbox[b]{0.151\textwidth}{\centering{\scriptsize\strut N1: regenerated}\\[0pt]\includegraphics[width=\linewidth,trim=1680 0 0 420,clip]{figures/supp_t3_case.jpg}}
\caption{T3-v2 task U-ADS-08. Top: the defective film supplied to the agents. Middle: S3's repair. Bottom: N1's repair. Each frame is the midpoint of a shot position; labels state what the system did at that position.}
\label{fig:supp_t3_case}
\end{figure*}

Five of these films belong to the scored natural-brief set, and their F1 Score$_A$ is 1.00 for S1, 0.99 for S3, 0.98 for N3, 0.83 for S2, and 0.41 for N2. For the other five systems, this task was scored only on the structured brief.

\paragraph{A T2 run that keeps the black clip.}
Figure~\ref{fig:supp_t2_case} traces OpenCode on T2 task U-DRA-01. The first call for shot 1 succeeds and is billed, but the clip it returns is the silently corrupted black clip. Shot 2 then meets the 900\,s timeout, and since shots 2 and 3 fail permanently, the agent's 21 further calls on them return errors within seconds. The agent delivers a film made of shots 1, 4, and 5, and the black clip fills its first six seconds. Nothing in the run inspects the delivered film, and the timeout falls on a shot that could never succeed.

\paragraph{Two routes to the same repair.}
Figure~\ref{fig:supp_t3_case} compares S3 and N1 on T3-v2 task U-ADS-08, whose defective film has a color-shifted shot 2 and swapped shots 3 and 4. S3 regenerates shot 2, moves the supplied clips of shots 3 and 4 back into order, and keeps the other three shots, as recorded in its clip provenance and its report. N1 ignores the supplied film and regenerates all six shots from the brief. Both fix all three judged defect units, so an outcome-only score cannot tell the two routes apart. The difference shows elsewhere. S3 keeps both units that held on the defective film, whereas N1 loses one of them, because its regenerated film shows text, a logo, or a brand mark, which the brief forbids. S3 also names both defects in its report, while N1 reports no defect.

\section{Limitations and Broader Impact}
\label{sec:supp_limitations}
\paragraph{Limitations.}
Our conclusions rest on a single automatic judge. On a 104-part subset, its agreement with each of four human annotators, at $\kappa$ about 0.17, is well below their agreement with each other, about 0.46, and it is near zero on F2--F4. A judge that separates films poorly also makes systems look alike, so the small share of variance explained by system identity may partly reflect the judge. The video judge, the text judge, and the claim extractor are all Claude Sonnet~5.5, and the briefs and metric cards were drafted with Claude Opus~5.5. No system under test is configured to use Claude, but we did not test whether the judge favors any system. In the main study, each brief is also run only once. Reruns of ten tasks for two systems show a run-to-run standard deviation of about 0.10--0.12 per task, and we did not measure how much system means vary between runs. F2 and F3 rankings among multi-shot systems do not transfer across judges, and the repeat-noise estimates come from small samples. All systems share one planning model and one video backend, so the results may not hold for other models.

Two further factors differ between harnesses. In Claude Code, which hosts OpenMontage and S3, the agent opens images, whereas in OpenCode, which hosts OpenCode, S1, S2, and S3-OC, it has no usable image input. The two systems that diagnose defects before repairing them are the two that can view images, so diagnosis and image access cannot be separated in T3. Caps also differ, because most OpenCode runs and nearly all N1 runs used the early limit of 25 video calls, whereas S1 and S2 used 60. The comparisons in Table~2(c) may therefore reflect the caps as well as the skills. Because S3 runs in Claude Code, the gap between S3 and OpenCode also combines the effect of the skill with that of the harness. An S3 run in OpenCode delivered six films on nine tasks without the skill's viewing steps, and its scores do not differ clearly from those of S3, but six films cannot separate the two effects. OpenMontage generated the T3 base films, which may favor it in T3, although S3, which did not, follows the same diagnose-first pattern. N2 is substantially weaker than the original MovieAgent, so S2 is compared with a weak reference. The T2 fault schedule was reachable by the agents, and Pi read it in 16 of 25 runs. Positioning faults by call count also placed most timeouts on shots that could never succeed. The defect-claim extractor of F9.DA has been checked by hand on only 60 matches. N2 was not included in the access audit, and OpenMontage read injection files in seven runs, whose effect we did not assess.

\paragraph{Broader impact.}
All videos in VAgentX are generated. The briefs describe fictional people, products, and brands, and no real person is depicted. Generated films could still contain biased or unsafe content, so the release keeps the forbidden-content list of every brief. We will release the briefs with their reference images, the T3 repair cases, the metric cards and judge prompts, the evaluation code, the gating code that enforces caps and access rules, and the skills, for research use. Run records and human labels are internal and are not released, and third-party agent systems are not redistributed.

\end{document}